\documentclass[10pt,twocolumn,letterpaper]{article}

\usepackage{cvpr}              % To produce the CAMERA-READY version
\definecolor{cvprblue}{rgb}{0.21,0.49,0.74}
\usepackage[pagebackref,breaklinks,colorlinks,allcolors=cvprblue]{hyperref}
\usepackage{xcolor}           % \definecolor{..}{HTML}{..}, \color (pgfplots loads it, but explicit is safer)
\usepackage{pgfplots}         % loads tikz; provides \pgfplotstableread, legend to name, \pgfplotslegendfromname
\pgfplotsset{compat=1.18}     % or whatever your installed version is (check the log)
\usepgfplotslibrary{groupplots}  % for groupplot, \nextgroupplot, group c1r1
\usetikzlibrary{calc}         % for the ($(group c1r1.south) + (0,-1.15cm)$) coordinates
\usepackage{xcolor}    % \definecolor with gray/RGB, \textcolor
\usepackage{makecell}   % \makecell{..\\..}
\usepackage{multirow}   % \multirow{4}{*}{..}
\usepackage{colortbl}  % \rowcolor
\usepackage{booktabs}  % \toprule, \cmidrule, \specialrule, \lightrulewidth
\usepackage{pifont}
\usepackage{graphicx}  % \resizebox
\definecolor{oursbg}{RGB}{232,240,254}
\definecolor{oursbg}{RGB}{232,240,254}

\newcommand{\qualexample}[5]{%
  \begin{tcolorbox}[
    colback=white,
    colframe=black!30,
    boxrule=0.4pt,
    arc=1pt,
    left=3pt,
    right=3pt,
    top=3pt,
    bottom=3pt,
    before skip=4pt,
    after skip=4pt,
    title={#1},
    fonttitle=\scriptsize\bfseries,
    coltitle=black,
    colbacktitle=black!7
  ]
    \scriptsize
    \noindent\textbf{Question:} #2\par
    \smallskip
    \noindent\textbf{\store{} w/o \adapter{}:} #3\par
    \smallskip
    \noindent
    \colorbox{oursbg}{%
      \parbox{\dimexpr\linewidth-2\fboxsep\relax}{%
        \textbf{\store{} with \adapter{}:} #4%
      }%
    }\par
    \smallskip
    \noindent\textbf{Reference:} #5
  \end{tcolorbox}%
}

\newcommand{\qualexamplesoftvskv}[5]{%
    \begin{tcolorbox}[
    colback=white,
    colframe=black!30,
    boxrule=0.4pt,
    arc=1pt,
    left=3pt,
    right=3pt,
    top=3pt,
    bottom=3pt,
    before skip=4pt,
    after skip=4pt,
    title={#1},
    fonttitle=\scriptsize\bfseries,
    coltitle=black,
    colbacktitle=black!7
  ]
    \scriptsize
    \noindent\textbf{Question:} #2\par
    \smallskip
    \noindent\textbf{KV-Cache} #3\par
    \smallskip
    \noindent
    \colorbox{oursbg}{%
      \parbox{\dimexpr\linewidth-2\fboxsep\relax}{%
        \textbf{Soft Prompt:} #4%
      }%
    }\par
    \smallskip
    \noindent\textbf{Reference:} #5
  \end{tcolorbox}%
}
\usepackage[most]{tcolorbox}
\usepackage{xcolor}
\def\confName{CVPR}
\def\confYear{2027}

\usepackage{xcolor}       % skip if already loaded
\usepackage{fontawesome5}

\DeclareRobustCommand{\fire}{\textcolor{orange}{\faFire}}
\DeclareRobustCommand{\snow}{\textcolor{cyan}{\faSnowflake}}
\newcommand{\stores}{stores}  % replace "stores" with your actual term
\title{Info-Store:  Multimodal Information Stores for Long Context Compression}

\author{Anastasios Tsetsilas$^{\ast}$ \qquad Soroush Seifi$^{\ast}$ \qquad Rahaf Aljundi\\
Institution\\
Institution address\\
}
\author{Anastasios Tsetsilas\thanks{Providing contracted services at Toyota Motor Europe.} \qquad Soroush Seifi\footnotemark[1] \qquad Rahaf Aljundi\\
Toyota Motor Europe\\
}

\newcommand{\store}{{info-store}}
\newcommand{\storecapital}{\textit{Info-store}}
\newcommand{\adapter}{\textit{adapter}}
\newcommand{\adaptercapital}{\textit{Adapter}}

\newcommand{\ourmethodname}{\textit{info-store (ours)\xspace}}
\newcommand{\methodname}{\textit{info-store\xspace}}
\begin{document}
\maketitle
\begin{abstract}
 Long multimodal context compression enables the reuse of compact multimodal document representations across multiple queries, avoiding repeated full-context processing. However, existing methods, including trainable memories, often suffer substantial performance degradation compared to full-context processing.
We propose \methodname{}, a framework that decouples document knowledge retention from extraction. Document-specific soft-prompt memories are distilled through question-free self-study to preserve information independently of anticipated queries, while a lightweight adapter, pretrained once per domain on proxy data, provides question-answering capabilities, format compliance, and memory composition.
We first evaluate \methodname{} on text-only benchmarks, then show its effectiveness on multimodal documents containing text, charts, tables, and images. Across textual and multimodal benchmarks and three models, \methodname{} outperforms training-free and training-based compression methods at compression rates up to $\sim 40\times$. For documents exceeding the model's context window, \methodname{} maintains robust performance and widens its advantage over competing methods.
Our results demonstrate the potential of decoupling information retention from extraction for effective and generalizable multimodal long-context compression.
%Long context compression is crucial for the efficient deployment of MLLMs, in a wide range of applications, yet  current works, including trainable memory methods, lag behind the full-context performance.
%We propose \textit{info-store}, a document-specific soft-prompt memory distilled via a question-free self-study scheme to maximize information retention. A small adapter, pretrained once per domain on proxy data, supplies the question-answering behavior, format compliance and compositionality. We further extend our method to visual contexts through dedicated synthetic data generation and initialization modifications, achieving stronger performances compared to all context compression baselines.
%Across textual and visual benchmarks and three models, \textit{info-store} outperforms significantly the strongest competitor, Cartridges, achieving superior performance even at high compression rates  $~40\times$,  and with far less self-study data. When input exceeds the model's context window, \methodname{} continues to provide steady performance and stronger gains over baselines. \store{} can be composed and queried jointly thanks to the \adapter{}, effectively extending question answering to document collections. Decoupling document knowledge retention from extraction   thus yields compact, reusable and modular memories for long-context LLM reasoning.
\end{abstract}    
\section{Introduction}

Large language models (LLMs) and multimodal large language models (MLLMs) have become central to a wide range of applications, from conversational assistants~\cite{yuan2025personalized} and medical question answering~\cite{singhal2023large} to coding agents~\cite{jimenez2024swe} and multimodal document understanding~\cite{mathew2021docvqa,ma2024mmlongbenchdoc}. A key strength of these models is their ability to leverage information provided in context, enabling more accurate and informed responses without updating their parameters~\cite{brown2020language,ram2023context,agarwal2024many}. Such contexts can include lengthy textual or multimodal information. However, relying on long contexts is costly, as self-attention scales quadratically with sequence length and the key--value (KV) cache grows with every token, creating a large memory footprint at inference time~\cite{vaswani2017attention, pope2023efficiently}. Moreover, the relevant information may exceed the model's context window altogether~\cite{press2021train, peng2024yarn}, and even when it fits, models often fail to use it effectively~\cite{liu2024lost, hsieh2024ruler}.

%old
%Large language models (LLMs) have become the backbone of a wide range of applications, from chatbots and personalized assistants~\cite{yuan2025personalized} to medical question answering \cite{singhal2023large} and coding agents \cite{jimenez2024swe}. A key property of LLMs is their ability to condition on information supplied in the input as context: providing demonstrations or relevant documents in context enables more accurate and better-informed responses without updating the model's parameters~\cite{brown2020language, ram2023context, agarwal2024many}.

A growing body of work aims to reduce these costs by compressing the KV cache, primarily through evicting less important tokens~\cite{zhang2023h2o, ge2024model, li2024snapkv, kim2026kvzip}. However, these methods often rely on heuristics, may be tied to specific model architectures, and typically underperform full-context processing. An alternative direction learns compact representations of the context offline, rather than compressing the KV cache at inference time, for instance by distilling the context into the model's parameters~\cite{snell2022learning}.

Most notably, Cartridges~\cite{eyuboglu2026cartridges} distills long contexts into compact, trainable KV caches through a self-study procedure in which the model generates and answers questions about a document. While effective, this question-driven approach couples document knowledge retention with question-answering behavior, making the information captured by the memory dependent on the coverage of generated questions. Consequently, substantial self-study data may be required to capture diverse aspects of a document, while information not addressed by the generated questions may remain underrepresented.
%old
%Most notably, Cartridges~\cite{eyuboglu2026cartridges} distills a long context (e.g., a document) into a small trainable KV cache. This is performed via a self-study procedure in which the model asks questions about a given document or specific context, then provides corresponding answers. 
 %These question-answer (QA) pairs serve two purposes at once: they allow the LLM to memorize document-specific information, while aligning it for answering questions with the trained KV caches. 
%Moreover, knowledge extraction in such self-study depends on the coverage of the questions the model chooses to ask, it thus requires a large number of synthetic question–answer pairs to cover the document, and parts of it may still remain uncovered.  

To address this limitation, we propose \methodname{}, a framework that decouples document knowledge retention from extraction. Rather than relying on document-specific question-answer pairs, we introduce a question-free self-study procedure designed to capture document information at multiple granularities. The resulting synthetic data is distilled into a compact, document-specific soft prompt~\cite{lester2021power,li2021prefix}, termed an \emph{information store} (\store{}), which serves as a task-agnostic memory over a frozen model~\cite{dorovatas2026modular}.

Since \store{}s are optimized for knowledge retention rather than question answering, we introduce a lightweight soft prompt (the \adapter{}) that handles knowledge extraction and output formatting. The \adapter{} is pretrained once per domain on proxy data and can subsequently be combined with any \store{} from that domain. This separation also makes info-stores composable: the stores of several documents can be concatenated, and a query about any of them is answered from the relevant store.

\begin{figure*}[t]
 \centering
 \includegraphics[width=\textwidth]{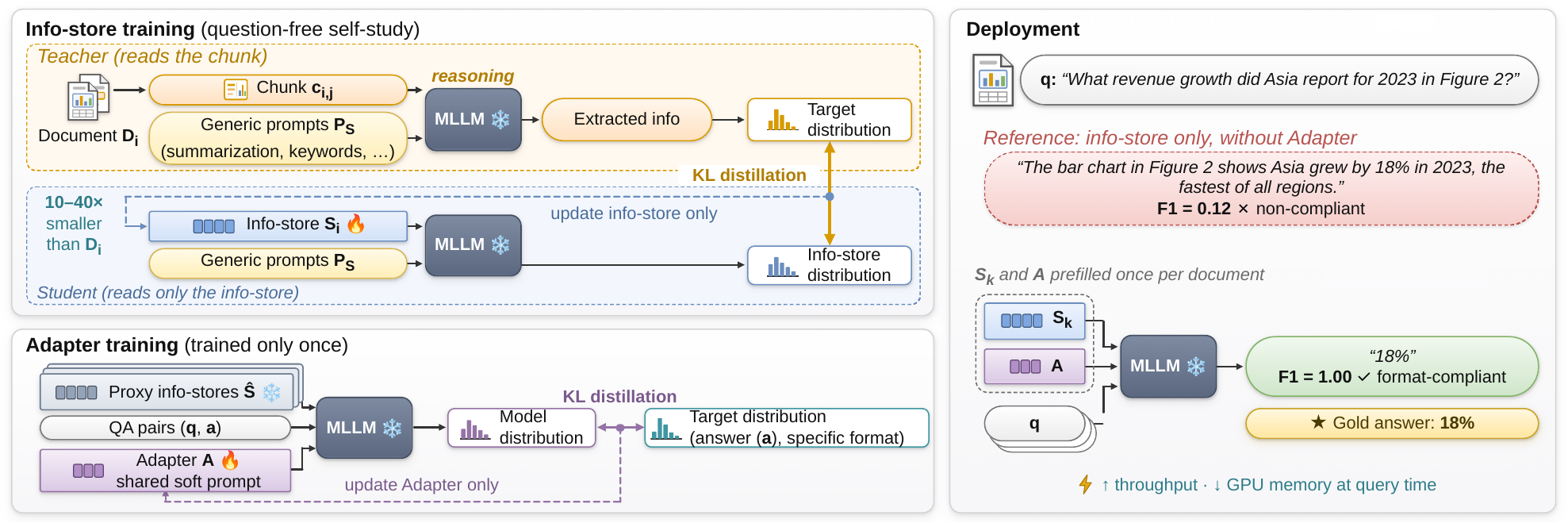}
\caption{\textbf{Overview of \methodname{}.}
(1) Each textual or visual document is distilled into a compact information store via KL distillation from a frozen MLLM processing raw chunks, using generic prompts.
(2) A shared \adapter{} is trained once on frozen proxy stores $\hat{\mathcal{S}}$ and QA pairs to enable question answering and format compliance.
(3) At deployment, the original document is discarded, and the prefix $S_k \oplus A$ is prefilled once and reused across queries. Without the \adapter{}, responses may not follow the required format.
\fire{}~trained; \snow{}~frozen.}
\vspace{-8pt}
 \label{fig:pipeline}
\end{figure*}

Unlike learned KV caches spanning multiple transformer layers, both the \store{}s and the \adapter{} operate exclusively in the input embedding space, reducing trainable memory parameters and dependence on model-specific architectures. Figure~\ref{fig:pipeline} illustrates the proposed framework.
%old
%In this work, we propose a question-free self-study  approach that covers the document uniformly  at multiple granularities to maximize the captured information. 
%These are used to train a small  soft prompt~\cite{lester2021power, li2021prefix}, as an \emph{information store},  forming a task-agnostic modular memory over a frozen model~\cite{dorovatas2026modular}. 

%Since information stores are trained with free form text, they are not aligned directly for question answering  in specific  formats, a requirement in certain applications.
%To alleviate this, we isolate the role of accessing knowledge in the information store and formatting the response, and delegate this role to a small \emph{adapter}, a tiny soft prompt pre-trained on proxy QAs representative of a certain application's needs.

%Unlike trained KV caches, which span every layer of the model requiring larger parameter count and memory footprint, information stores and the adapter live only in the input embedding space.

%We term our method \methodname{} and refer to Figure.~\ref{fig:pipeline} for an illustration of our approach.

We first evaluate \methodname{} on three text-only benchmarks (LoCoMo, LongHealth, and NarrativeQA) using Llama-3.2 and Qwen3.5 models, demonstrating state-of-the-art performance among context compression methods. \methodname{} achieves up to $40\times$ compression relative to the full context while maintaining performance close to the full-context baseline. The adapter enables question answering from any info-store and, when several stores are concatenated, answers from the relevant one with performance close to full ICL over all documents. We further evaluate \methodname{} on the multimodal MMLongBench-Doc benchmark using Qwen3.5, demonstrating that document-specific soft-prompt memory distillation generalizes to documents containing text, layout, charts, tables, and images.

The contributions of this work are the following:

\begin{itemize}[nosep, leftmargin=*]

\item We introduce \methodname{}, a framework that decouples document knowledge retention from extraction through document-specific soft-prompt memories and a lightweight, reusable \adapter{} that enables question answering and format compliance.

\item We show that the adapter makes info-stores composable: concatenated stores can be queried for information about any of their documents, with performance close to full ICL over all documents.

\item We propose a question-free self-study procedure applicable to both textual and multimodal documents that captures document information at multiple granularities with generic prompts, enabling effective memory distillation with substantially less synthetic training data.

\item We demonstrate that \methodname{} consistently outperforms both training-based and training-free compression methods on textual and multimodal benchmarks across a broad range of document lengths and compression ratios.

\end{itemize}

%old
%    \item We propose \methodname{}, a method for long context compression that decouples knowledge retention from question answering and answer formatting: a \store{} retains the document's information, and a tiny \adapter{}, pretrained once supplies the question-answering behavior and output format for any \store{} of a given domain.

%\item We introduce a simple, question free synthetic data recipe, which uses generic prompts that allow LLM to reason and return  relevant document information,  enabling strong performance even with a minimal self-study.

%\item We show that the \adapter{} makes \store{}s composable: several of them can be queried jointly over a collection of documents .

%\item Across LoCoMo, LongHealth and NarrativeQA, with Llama-3.2 and Qwen3.5 models, \methodname{} outperforms both training  and training-free compression methods, across a wide range of  document lengths and compression rates.

\section{Related Works}

We position our work among methods that reduce the cost of conditioning an (M)LLM on a long context that is queried repeatedly: compressing its KV cache, reducing the visual tokens a multimodal context expands into, compressing the context itself, or learning a compact memory offline. Our setting is a memory built once per document, reused across queries, and read by a frozen model, whether the document is text or a sequence of page images.
\vspace{-6pt}
\paragraph{KV cache compression.} Eviction methods keep a subset of the KV cache, such as attention sinks and recent tokens~\cite{xiao2024streamingllm} or tokens with high accumulated attention~\cite{zhang2023h2o}. Query-aware methods such as SnapKV~\cite{li2024snapkv} score entries with the current query and degrade when the cache is reused across queries~\cite{kim2026kvzip}; KVzip~\cite{kim2026kvzip} scores by context reconstruction instead, enabling reuse but only at moderate $3$--$4\times$ compression. Attention Matching~\cite{zweiger2026fast} refits a compact cache per KV-head to reproduce the attention outputs of the full cache. In MLLMs the cache is dominated by visual tokens, and multimodal-specific eviction~\cite{wan2024lookm, tu2024vlcache} scores them by the attention they receive from the text prompt, inheriting SnapKV's query dependence. MixKV~\cite{liu2026mixkv} instead adds a head-wise diversity term to any importance scorer so that retained entries cover the semantic spread of the cache; we evaluate every eviction baseline with and without it.
\vspace{-6pt}
\paragraph{Visual token reduction.}
High-resolution document pages can yield thousands of visual tokens, which training-free methods prune or merge either inside the LLM using query-dependent attention~\cite{chen2024fastv, xing2025pyramiddrop, zhang2025sparsevlm} or at the vision encoder output, independently of the query~\cite{shang2025prumerge, yang2025visionzip, alvar2025divprune, zhang2026vscan, ling2026gots}. The latter produce compressed representations that can be reused across queries; we compare against three representative methods, VisionZip~\cite{yang2025visionzip}, VScan~\cite{zhang2026vscan}, and GOTS~\cite{ling2026gots}, in App.~\ref{app:visual_token_reduction}. Unlike these methods, which reduce existing visual tokens through selection or merging, \methodname{} learns a compact document-level memory that is not restricted to the tokens produced by the vision encoder.
\vspace{-6pt}

\paragraph{Context compression.} Other methods shorten the context in text space by dropping or summarizing tokens~\cite{jiang2023llmlingua, jiang2024longllmlingua, xu2024recomp}. Building on prompt tuning~\cite{lester2021power} and prefix-tuning~\cite{li2021prefix}, trained compressors map contexts into a few soft tokens without per-context optimization~\cite{mu2023gist, chevalier2023autocompressors, ge2024icae, cheng2024xrag, li2025500x}; visual counterparts compress an image into a few tokens~\cite{ye2025vocollama} or a page into a couple hundred~\cite{hu2025docowl2}. Being amortized over all inputs, they are limited to short contexts or moderate ratios, and most require fine-tuning the reading model.
\vspace{-6pt}

\paragraph{Trained memory representations.} Context distillation trains a model to behave as if a context were present~\cite{askell2021general, snell2022learning}, and synthetic rewrites help models absorb small corpora~\cite{yang2025synthetic}, since fine-tuning on raw documents injects knowledge poorly~\cite{ovadia2024finetuning, jiang2024instruction}. Per-document modules can be distilled into LoRA weights~\cite{caccia2025knowledge} or generated by a hypernetwork~\cite{charakorn2025texttolora}, but weight-space memories modify the model and are hard to swap or combine. Closest to our work, Cartridges~\cite{eyuboglu2026cartridges} compress a document into a trainable KV cache via Self-Study on synthesized question--answer pairs. Coverage then depends on which questions the teacher asks, so many pairs are needed and details may remain uncovered, the task format is relearned per document at the cost of capacity, and the approach has only been studied on text, where a figure or table would admit far more questions than can be enumerated. We address these with a per-document \emph{store} trained on task-agnostic prompts that apply unchanged to text and page images, and a small shared \emph{adapter} trained once to supply the task and format.
%\vspace{-6pt}
\paragraph{Long multimodal document understanding.} MMLongBench-Doc (MMLB-Doc)~\cite{ma2024mmlongbenchdoc} shows that even strong MLLMs degrade sharply on documents of up to hundreds of pages with evidence in text, layout, charts, tables, and images. The dominant remedy is retrieval~\cite{faysse2025colpali}, which re-encodes the selected pages at every query and can miss evidence spread across pages.
%\textcolor{red}{an info-store is complementary, offering a fixed-size, query-independent representation of the whole document.}
\vspace{-6pt}
\paragraph{Composing memories.} Modular components can be reused and combined: soft prompts transfer and mix across tasks~\cite{vu2022spot, asai2022attempt}, LoRA modules compose~\cite{huang2024lorahub}, and \citet{dorovatas2026modular} argue for separate memory modules around a core model. For contexts, Parallel Context Windows~\cite{ratner2023parallel} and Prompt Cache~\cite{gim2024promptcache} restrict or reuse attention across segments, CacheBlend~\cite{yao2025cacheblend} recomputes tokens to restore cross-attention between cached chunks, and Block-Attention~\cite{ma2025blockattention} fine-tunes the model to attend over independent blocks. Independently built states degrade when combined naively~\cite{yao2025cacheblend, ma2025blockattention}, though trained caches reportedly compose by concatenation~\cite{eyuboglu2026cartridges}, and these methods act on uncompressed context or modify the model. Our stores are slots in the input space with the adapter as a shared read-out, so composition is learned once, in the adapter. Memory-augmented architectures~\cite{wu2022memorizing, bulatov2022recurrent, wang2023augmenting} and agent memory systems~\cite{zhong2024memorybank, packer2023memgpt, xu2025amem, chhikara2025mem0, yan2025memoryr1} decide what to store and retrieve, and are complementary to our compact representation of a given context, textual or visual.
\section{Method}
\label{sec:method}

\subsection{Preliminaries}
\label{method:problem_setup}
 
Consider a long document $D_i$ from a given domain, such as product manuals, legal contracts, financial reports, or patient records, and a multimodal large language model (MLLM) $F$ with input embedding dimension $d$. The document may consist of text or a sequence of page images; we denote its length in input tokens by $|D_i|$, corresponding to text tokens or visual tokens produced by the model's vision encoder. The model is tasked with repeatedly answering questions about $D_i$. Rather than processing the full document for every query, we learn a compact, document-specific \emph{information store} $S_i \in \mathbb{R}^{d_S \times d}$, represented as a soft prompt with $d_S \ll |D_i|$, that retains document information independently of future queries. A small, shared \emph{adapter} $A \in \mathbb{R}^{d_A \times d}$ enables knowledge extraction, response formatting, and the composition of multiple stores. Since the information store and adapter form a fixed prefix $S_i \oplus A$, where $\oplus$ denotes concatenation, their KV states can be computed once and reused across queries, avoiding repeated document processing.

\subsection{Information Store Creation}
A \store{} is built in 2 steps: the MLLM generates self-study data on the document, which is then distilled into $S_i$.
\vspace{-20pt}
\paragraph{Question-free self-study.}
The self-study procedure introduced by Cartridges~\cite{eyuboglu2026cartridges} first generates questions about a document or its chunks and then answers them to train a document-specific memory. This introduces two limitations. First, the generated questions may not cover all the information in the document, leaving parts of it underrepresented. Second, the memory must also learn question-answering behavior and output formatting, which are largely shared across documents, at the expense of capacity for document knowledge.

Instead, we let the MLLM describe the document content from several generic perspectives and distill the resulting descriptions into the \store{}, without relying on document-specific questions. Formally, given a document $D_i$, we sample variable-length chunks $c_{i,j} \subseteq D_i$, corresponding to text spans or sequences of page images and crops, to capture information at different granularities and pair them with a fixed set of generic prompts $\mathcal{P}_S$ organized into four categories.

\begin{enumerate}[nosep, leftmargin=*, label=\arabic*.]
    \item \textbf{Summarization:} Overall content, structure, and sequence of events.
    \item \textbf{Essential information:} Key facts, including names, entities, dates, quantities, and outcomes.
    \item \textbf{Keywords:} Document-specific terms, entities, and topics.
    \item \textbf{Evidence and uncertainty:} Explicit, implied, or missing information and the associated uncertainty.
\end{enumerate}

Each category contains four rewordings that elicit similar information in different forms (prose, lists, and structured fields), reducing dependence on specific phrasing. For each chunk--prompt pair $(c_{i,j}, p_k)$, we sample $R$ response rollouts $y^{(r)} \sim F(\cdot \mid c_{i,j} \oplus p_k)$, increasing the diversity of the self-study data without requiring additional prompts. These responses serve as distillation targets, as described next.
\vspace{-8pt}

\paragraph{Information store training.}
We train $S_i$ to reproduce the next-token distributions of the frozen MLLM conditioned on the document chunks, with the \store{} replacing the chunk. Let $y^{(r)}_{<t}$ denote the first $t-1$ tokens of a response. At each position $t$, we define the target distribution $T_t = F\!\left(\cdot \mid c_{i,j} \oplus p_k \oplus y^{(r)}_{<t}\right)$, conditioned on the original chunk, and the student distribution $I_t = F\!\left(\cdot \mid S_i \oplus p_k \oplus y^{(r)}_{<t}\right)$, conditioned on the \store{}. The MLLM remains frozen, and only $S_i$ is optimized by minimizing the Kullback--Leibler (KL) divergence between these distributions:
\begin{equation}
S_i = \arg\min_{S_i} \frac{1}{T}\sum_{t=1}^{T} \mathcal{L}_{\mathrm{KL}}\!\left(T_t \,\|\, I_t\right),
\label{eq:store}
\end{equation}
where $T$ is the response length and the loss is averaged over sampled responses $y^{(r)}$ and chunk--prompt pairs $(c_{i,j}, p_k)$.

\subsection{Adapter Creation}
The \store{} is optimized to retain document information rather than answer questions. When queried directly, the model may therefore deviate from the expected answer format, producing lengthy responses or unrequested details. Since question-answering behavior and output formatting depend primarily on the domain and query type rather than on individual documents, we learn these capabilities once in a shared \adapter{} $A$ (Sec.~\ref{method:problem_setup}), instead of separately in each \store{}. The \adapter{} is pretrained on proxy \store{}s $\hat{\mathcal{S}}$, constructed using Eq.~\ref{eq:store} from a set of proxy documents $\hat{\mathcal{D}}$ representative of the target domain (e.g., clinical records, for which concise, precise answers are expected). Once trained, the \adapter{} can be combined with any \store{} from the same domain or, as described below, with multiple \store{}s simultaneously.

%old
%\subsection{\adaptercapital{} creation}
%The \store{} is optimized to  retain the content of its document. However, given the generic prompts used for information distillation, the model may no longer produce answers in the same format as when the full document is provided in context. It may produce lengthy answers or undesired additional details as we show in the Experiments. To circumvent this, we propose to disentangle the training for information distillation from specific question answering and  format compliance with certain domain or application requirements. Specifically, we train an additional  tiny soft-prompt to enable information extraction and question answering from any info-store, we refer to this soft prompt as the \adapter{} $A \in \mathbb{R}^{d_A \times d}$.
%% Since this format depends mostly on the type of query and documents' domain rather than on any particular document, 
%% we address it with a single, much smaller soft prompt, the \adapter{} $A \in \mathbb{R}^{d_A \times d}$.
%Critically, the \adapter{} is pre-trained on a  set of pseudo \store{}s $\mathcal{\hat{S}}$ derived from proxy documents $\hat{\mathcal{D}}$ representative of a specific  domain, for example,  the medical domain where certain style of adequate short responses is desired. The adapter can be then combined with every \store{} of that domain that will be created for any received document.

\vspace{-8pt}

\paragraph{\adaptercapital{} data.}
The proxy documents $\hat{\mathcal{D}}$ are disjoint from the evaluation documents, and their \store{}s $\hat{\mathcal{S}}$ are kept frozen. For a chunk $c_{i,j} \subseteq \hat{D}_i$, where $\hat{D}_i \in \hat{\mathcal{D}}$, we sample a seed prompt $p \in \mathcal{P}_A$ designed to elicit different question types within the domain (see Appendix). The MLLM first generates a question about the chunk and then answers it using the chunk as context:
\begin{equation}
    q \sim F(\cdot \mid c_{i,j} \oplus p), \qquad a \sim F(\cdot \mid c_{i,j} \oplus \tau(q)),
    \label{eq:qa-gen}
\end{equation}
where $\tau(\cdot)$ wraps the question in a domain-specific answer template that specifies the expected response format.

\vspace{-8pt}
\paragraph{\adaptercapital{} training.}
Each question--answer pair is used to train the shared \adapter{} using the objective of Eq.~\ref{eq:store}, now minimized over $A$ instead of $S_i$. The target distribution is conditioned on the original chunk, $T_t = F\!\left(\cdot \mid c_{i,j} \oplus \tau(q) \oplus a_{<t}\right)$, while the student distribution is conditioned on the corresponding proxy \store{} followed by the \adapter{}, $I_t = F\!\left(\cdot \mid \hat{S}_i \oplus A \oplus \tau(q) \oplus a_{<t}\right)$, with $T$ denoting the answer length. The MLLM and proxy \store{}s remain frozen, so the \adapter{} learns question-answering behavior and output format that generalize across information stores, including those of unseen documents.

%conditioned on the concatenation of the frozen proxy \store{} $\hat{S}_i$ corresponding to the source document $\hat{D}_i$ and the \adapter{} $A$, 

% The \adapter{} is pre-trained once using $\mathcal{G}^{A}$  and the \store{}s of $\mathcal{D}^{A}$. These \store{}s are frozen and serve only as conditioning, where for each data point $(j, c_{i,j}, q, a)$  the \adapter{} is placed after the \store{} $S_{j}^{*}$ of the corresponding document and the resulting memory distribution $I_t$ is matched to the target $T_t$ at every answer position via KL divergence:

% \begin{equation} \begin{gathered} A^{*} = \arg\min_{A} \sum_{(\tilde{c}_i,q,a)} \frac{1}{|a|} \sum_{t=1}^{|a|} D_{\mathrm{KL}}\!\left(T_t \,\|\, I_t\right). \end{gathered} \label{eq:adapter-loss} \end{equation}

%\paragraph{Inference.}% come up with a better name since we train a store.

\vspace{-8pt}
\paragraph{Composing \store{}s.}
A collection of documents can be queried by concatenating their \store{}s before the \adapter{}. Since stores are trained independently, the model must identify which store contains the information needed to answer a question. We therefore train a composition variant of the \adapter{}: for each question--answer pair generated from a chunk of $\hat{D}_i$, the student distribution is conditioned on $\hat{S}_i$ together with \store{}s sampled from other proxy documents, followed by the \adapter{}, while the target distribution remains conditioned only on the original chunk. The position of $\hat{S}_i$ among the stores is randomized, so the \adapter{} learns to extract information from the relevant store regardless of its position, without modifying the MLLM or the \store{}s (Sec.~\ref{sec:composition}).

\vspace{-8pt}
\paragraph{Deployment.}
Each new document $D_i$ is distilled into a \store{} $S_i$ (Eq.~\ref{eq:store}). A query $q$ about the document is answered as $\hat{y} \sim F(\cdot \mid S_i \oplus A \oplus \tau(q))$: the MLLM reads the document's information from $S_i$ and produces an answer in the expected format through $A$. For a collection of documents, $S_i$ is replaced by the concatenation of their \store{}s and $A$ by the composition \adapter{}. In both cases, the KV states of the fixed prefix can be computed once and reused across queries (Sec.~\ref{method:problem_setup}), avoiding full-document processing at query time.

\section{Experiments}
\label{sec:experiments}
%We evaluate \methodname{} across long-context benchmarks and model architectures, compare it with training-based and training-free compression methods, and analyze the behavior and contributions of its components. 

%Sec.~\ref{sec:setup} describes the setup, Sec.~\ref{sec:text-results} and Sec.~\ref{sec:visual-results} report the main results on textual and multimodal documents, and Sec.~\ref{sec:analysis} ablates our method on different axes.

\subsection{Experimental Setup}
\label{sec:setup}

\paragraph{Benchmarks.}
We first evaluate on three long-context textual benchmarks: 10 LoCoMo~\cite{maharana2024locomo} multi-session conversations, 20 LongHealth~\cite{adams2024longhealth} patient records, 14 NarrativeQA~\cite{kocisky2018narrativeqa} books and scripts (20k--30k tokens). We then examine \methodname{} on 30 MMLongBench-Doc (MMLB-Doc)~\cite{ma2024mmlongbenchdoc}, a multi-modal benchmark,composed of visually rich pdf documents, stratified across three context-length ranges (0--50k, 50--100k, and 100--150k tokens). We subsample NarrativeQA and MMLB-Doc to limit the computational cost of training-based methods (see App.~\ref{app:datasets}).
%due to the enormous amount of documents 
Text benchmarks are evaluated with open-ended answers using token-level F1 and an LLM-judge score and for LongHealth we also report its standard multiple-choice accuracy. On MMLB-Doc GPT-5.1 acts as the answer extractor for it's official accuracy and question-level F1 metric (App.~\ref{app:mmlb-metrics}) and for an additional LLM-judge score. We train one \store{} per document and one \adapter{} shared across documents within each benchmark.
\vspace{-8pt}
%We evaluate on three textual and one large-scale visual benchmark consisting a variety of document types. The textual benchmarks are 10 LoCoMo~\cite{maharana2024locomo} multi-session conversations, 20 LongHealth~\cite{adams2024longhealth} patient records, and 14 NarrativeQA~\cite{kocisky2018narrativeqa} books and scripts (all test-set stories between 20k and 30k tokens). For visual contexts we use 30 MMLongBench-Doc (MMLB-Doc)~\cite{ma2024mmlongbenchdoc} documents, 10 randomly sampled from each of three length buckets covering most of the benchmark's documents (0--50k, 50--100k and 100--150k tokens). We subsample NarrativeQA and MMLB-Doc to keep the number of training runs manageable for training-based methods. On the text benchmarks we score open-ended answers with token-level F1 and an LLM-judge score, and on LongHealth we additionally report its standard multiple-choice accuracy. On MMLB-Doc we report the benchmark's official accuracy and question-level F1 (App.~\ref{app:mmlb-metrics}), together with an LLM-judge score. GPT-5.1 serves as the LLM judge on all benchmarks and as the answer extractor of the official MMLB-Doc protocol. We train one \store{} per document and one \adapter{} shared across all documents of a benchmark. Further details are given in App.~\ref{app:datasets}.

\paragraph{Baselines.}
We use full in-context learning (ICL) as a reference and compare against four families of methods.
\textbf{(i) Condensed context:} model-generated summaries for text and low-resolution page renderings for visual documents, matched to the \store{} budget.
\textbf{(ii) Training-free KV-cache compression:} H2O~\cite{zhang2023h2o}, SnapKV~\cite{li2024snapkv}, KVzip~\cite{kim2026kvzip}, and two Attention Matching variants~\cite{zweiger2026fast}, AM-HighestAttnKeys(AM-HAK) and AM-OMP. On MMLB-Doc, we report MixKV-augmented H2O, SnapKV, KVzip, and AM-HAK~\cite{liu2026mixkv}, which improve performance in most cases; unmodified results are in the appendix.
\textbf{(iii) Training-based:} KV caches trained following Cartridges~\cite{eyuboglu2026cartridges} with Self-Study data, additionally optimizing Gated DeltaNet recurrent states on Qwen3.5 (App.~\ref{app:hybrid-baselines}).
\textbf{(iv) Visual token reduction:} VisionZip~\cite{yang2025visionzip}, VScan~\cite{zhang2026vscan}, and GOTS~\cite{ling2026gots} on MMLB-Doc (App.~\ref{app:visual_token_reduction}).
We refer to Cartridges and \store{}s collectively as \emph{trained memories}.
\vspace{-16pt}
%\paragraph{Baselines.}
%We use full in-context learning (ICL) as a reference and compare against three families of methods.
%\textbf{(i) Condensed context:} the full context is replaced by a smaller stand-in; for text, a summary produced by the model itself, and for visual contexts, a low-resolution rendering of the pages whose token count matches the \store{} budget.
%\textbf{(ii) Training-free KV-cache compression:} H2O~\cite{zhang2023h2o}, SnapKV~\cite{li2024snapkv}, KVzip~\cite{kim2026kvzip}, and two Attention Matching variants~\cite{zweiger2026fast}, AM-HighestAttnKeys and AM-OMP. On MMLB-Doc, we additionally combine the methods that rank KV pairs by attention (H2O, SnapKV, KVzip and AM-HighestAttnKeys) with MixKV~\cite{liu2026mixkv}, which mixes each head's importance score (attention plus value norm) with a key-diversity score, weighting the two by that head's redundancy among the visual KV pairs.
%\textbf{(iii) Training-based:} trained KV caches following Cartridges~\cite{eyuboglu2026cartridges}, using their Self-Study data; on Qwen3.5, we additionally train the recurrent state of the Gated DeltaNet layers (App.~\ref{app:hybrid-baselines}).
%\textcolor{red}{On MMLB-Doc, we further compare against query-agnostic visual token reduction (VisionZip~\cite{yang2025visionzip}, VScan~\cite{zhang2026vscan}, GOTS~\cite{ling2026gots}) in App.~\ref{app:visual_token_reduction}. We refer to Cartridges and \store{}s jointly as \emph{trained memories}.}

\paragraph{Models.}
For unimodal benchmarks we consider Llama-3.2-3B, Qwen3.5-4B and Qwen3.5-9B and for multimodal benchmarks, we evaluate on  Qwen3.5-4B and Qwen3.5-9B.
Qwen3.5 uses a hybrid architecture with full attention every fourth layer and Gated DeltaNet layers~\cite{yang2025gated} elsewhere, which maintain fixed-size recurrent states instead of KV caches. Our soft prompts operate in the input embedding space and thus apply unchanged to both architectures, whereas KV-based baselines require adaptations for hybrid layers (App.~\ref{app:hybrid-baselines}).
\vspace{-8pt}
\paragraph{Implementation Details.}
In the main tables, we evaluate at approximately $10\times$ compression, using \store{} sizes of $d_S = 1024$ for LongHealth, $2048$ for LoCoMo and NarrativeQA, and $2500$, $7500$, $12500$ for the three MMLB-Doc length buckets, corresponding to $10\times$ compression at each bucket's midpoint. For \store{} training we synthesize 5k responses for LongHealth, 10k for LoCoMo and MMLB-Doc, and 13k for NarrativeQA.
The \adapter{} uses $d_A = 32$ tokens and is trained on 32k QA pairs from proxy documents disjoint from evaluation documents (Sec.~\ref{method:problem_setup}), ensuring evaluation on unseen \store{}s (App.~\ref{app:proxy-docs}). We ablate a generic cross-domain \adapter{} in App.~\ref{app:generic-adapter}.

%\paragraph{Implementation Details.} In the main tables, we compare at a compression rate of approximately $10\times$ over the original documents, meaning our \store{}s have $d_S = 1024$ for LongHealth, $d_S = 2048$ for LoCoMo and NarrativeQA and $d_S = 2500$, $7500$, $12500$ for the 0--50k, 50--100k and 100--150k MMLB-Doc buckets ($10\times$ from the middle of the bucket). The number of synthesized responses are 5k for LongHealth, 10k for LoCoMo and MMLB-Doc and 13k for NarrativeQA.
%The \adapter{} uses $d_A = 32$ tokens and is trained on 32k QA pairs from proxy documents that are deliberately kept disjoint from the evaluation documents (Sec.~\ref{method:problem_setup}), so any gain reflects transfer to unseen \store{}s rather than information leakage (details in App.~\ref{app:proxy-docs}). A generic cross-domain \adapter{} is ablated in App.~\ref{app:generic-adapter}.

\subsection{Textual Documents}
\label{sec:text-results}
\begin{table*}[t]
\caption{\textbf{Comparison of long-context compression methods at approximately $10\times$ compression rate.} \textbf{Bold} denotes the best compressed method and \underline{underlining} the second best.
Results on LoCoMo, NarrativeQA, and LongHealth across Llama3.2-3B, Qwen3.5-4B and Qwen3.5-9B. Methods use 2,048 memory tokens on LoCoMo and NarrativeQA and 1,024 memory tokens on LongHealth, yielding $\sim 10\times$ compression. Full ICL, shown in amber, uses the complete document and serves as a  reference. \emph{Average} is computed over the F1 and LLM-judge scores of the three benchmarks and excludes LongHealth multiple-choice accuracy.}
\centering
\small \setlength{\tabcolsep}{7pt} \renewcommand{\arraystretch}{1.05}
\definecolor{modelbg}{gray}{0.90}
\definecolor{oursbg}{RGB}{232,240,254}
\definecolor{iclcol}{RGB}{150,85,20}
\newcommand{\modelrow}[1]{\rowcolor{modelbg}\multicolumn{10}{c}{\textit{#1}} \\}
\newcommand{\grouprule}{\specialrule{\lightrulewidth}{0pt}{0pt}}
\newcommand{\icl}[1]{\textcolor{iclcol}{#1}}
\resizebox{0.75\textwidth}{!}{%
\begin{tabular}{l cc cc ccc cc}
\toprule
 & \multicolumn{2}{c}{LoCoMo} & \multicolumn{2}{c}{NarrativeQA} & \multicolumn{3}{c}{LongHealth} & \multicolumn{2}{c}{Average} \\
\cmidrule(lr){2-3} \cmidrule(lr){4-5} \cmidrule(lr){6-8} \cmidrule(lr){9-10}
Method & F1 & Judge & F1 & Judge & F1 & Judge & MC Acc. & F1 & Judge \\
\midrule
\modelrow{Llama-3.2-3B}
\icl{Full ICL}                           & \icl{0.370} & \icl{0.470} & \icl{0.332} & \icl{0.476} & \icl{0.359} & \icl{0.470} & \icl{0.690} & \icl{0.354} & \icl{0.472} \\
Summary                                  & 0.112 & 0.124 & 0.254 & 0.318 & 0.161 & 0.182 & 0.415 & 0.176 & 0.208 \\
\grouprule
H2O                                      & 0.158 & 0.198 & 0.285 & 0.384 & 0.141 & 0.165 & 0.438 & 0.195 & 0.249 \\
SnapKV                                   & 0.091 & 0.113 & 0.265 & 0.327 & 0.099 & 0.100 & 0.383 & 0.152 & 0.180 \\
KVZip                                    & 0.201 & 0.246 & 0.226 & 0.284 & 0.245 & 0.270 & 0.475 & 0.224 & 0.267 \\
AM-HAK                        & \underline{0.295} & \underline{0.372} & 0.298 & 0.412 & 0.271 & 0.337 & \underline{0.588} & \underline{0.288} & 0.374 \\
AM-OMP                                   & 0.205 & 0.267 & \underline{0.305} & 0.403 & 0.251 & 0.305 & 0.553 & 0.254 & 0.325 \\
\grouprule
% LoRA (task-agnostic)                     & 0.248 & 0.347 & 0.293 & 0.438 & 0.279 & \textbf{0.393} & \textbf{0.590} & 0.273 & 0.393 \\
Cartridges                    & 0.276 & 0.364 & 0.282 & \underline{0.448} & \underline{0.295} & \underline{0.370} & 0.568 & 0.284 & \underline{0.394} \\
\grouprule
\rowcolor{oursbg} \ourmethodname         & \textbf{0.368} & \textbf{0.463} & \textbf{0.345} & \textbf{0.476} & \textbf{0.318} & \textbf{0.373} & \textbf{0.590} & \textbf{0.344} & \textbf{0.437} \\
% \rowcolor{oursbg} \textit{Store} + \textit{Adapter} (Generic)  & 0.373  & 0.453  & 0.331  & 0.448  & 0.295  & 0.385  & 0.593  & 0.333 & 0.429  \\
\modelrow{Qwen3.5-4B}
\icl{Full ICL}                           & \icl{0.549} & \icl{0.649} & \icl{0.386} & \icl{0.550} & \icl{0.444} & \icl{0.568} & \icl{0.835} & \icl{0.460} & \icl{0.589} \\
Summary                                  & 0.304 & 0.371 & 0.347 & 0.491 & 0.176 & 0.223 & 0.562 & 0.276 & 0.362 \\
\grouprule
H2O                                      & 0.359 & 0.427 & \textbf{0.384} & \textbf{0.526} & 0.284 & 0.310 & 0.640 & 0.342 & 0.421 \\
SnapKV                                   & 0.113 & 0.121 & 0.231 & 0.268 & 0.139 & 0.155 & 0.525 & 0.161 & 0.181 \\
KVZip                                    & 0.050 & 0.063 & 0.132 & 0.090 & 0.143 & 0.148 & 0.518 & 0.108 & 0.100 \\
AM-HAK                      & 0.277 & 0.345 & 0.255 & 0.308 & 0.307 & 0.333 & \underline{0.688} & 0.280 & 0.329 \\
AM-OMP                                   & 0.377 & 0.477 & 0.359 & \underline{0.500} & \underline{0.325} & 0.385 & 0.660 & 0.354 & 0.454 \\
\grouprule
% LoRA (task-agnostic)                     & \underline{0.447} & \underline{0.555} & 0.343 & 0.488 & \underline{0.388} & \underline{0.438} & \underline{0.688} & \underline{0.393} & \underline{0.494} \\
Cartridges                    & \underline{0.437} & \underline{0.533} & 0.343 & 0.448 & 0.322 & \underline{0.410} & 0.683 & \underline{0.367} & \underline{0.464} \\
\grouprule
\rowcolor{oursbg} \ourmethodname         & \textbf{0.486} & \textbf{0.590} & \underline{0.363} & \underline{0.500} & \textbf{0.391} & \textbf{0.463} & \textbf{0.698} & \textbf{0.413} & \textbf{0.518} \\
% \rowcolor{oursbg} \textit{Store} + \textit{Adapter} (Generic)  & 0.466  & 0.557  & 0.357  & 0.486  & 0.374  & 0.443  & 0.708  & 0.399 & 0.495  \\
\modelrow{Qwen3.5-9B}
\icl{Full ICL}                           & \icl{0.569} & \icl{0.662} & \icl{0.405} & \icl{0.633} & \icl{0.440} & \icl{0.568} & \icl{0.845} & \icl{0.471} & \icl{0.621} \\
Summary                                  & 0.318 & 0.373 & 0.323 & 0.509 & 0.180 & 0.268 & 0.545 & 0.274 & 0.383 \\
\grouprule
H2O                                      & 0.359 & 0.433 & \textbf{0.402} & \underline{0.569} & 0.284 & 0.318 & 0.583 & 0.348 & 0.440 \\
SnapKV                                   & 0.100 & 0.112 & 0.281 & 0.401 & 0.119 & 0.110 & 0.440 & 0.167 & 0.208 \\
KVZip                                    & 0.033 & 0.036 & 0.146 & 0.145 & 0.123 & 0.135 & 0.463 & 0.101 & 0.105 \\
AM-HAK                      & 0.288 & 0.346 & 0.304 & 0.469 & 0.270 & 0.342 & 0.523 & 0.287 & 0.386 \\
AM-OMP                                   & 0.362 & 0.460 & 0.359 & \textbf{0.588} & 0.350 & 0.387 & 0.625 & 0.357 & 0.478 \\
\grouprule
%LoRA (task-agnostic)                     & \underline{0.454} & \underline{0.548} & 0.342 & 0.528 & \underline{0.370} & 0.468 & \underline{0.735} & \underline{0.389} & \underline{0.515} \\
Cartridges                   & \underline{0.433} & \underline{0.525} & 0.336 & 0.517 & 0.355 & \underline{0.478} & \underline{0.705} & \underline{0.375} & \underline{0.507} \\
\grouprule
\rowcolor{oursbg} \ourmethodname         & \textbf{0.476} & \textbf{0.557} & \underline{0.368} & 0.566 & \textbf{0.406} & \textbf{0.495} & \textbf{0.750} & \textbf{0.417} & \textbf{0.539} \\
% \rowcolor{oursbg} \textit{Store} + \textit{Adapter} (Generic)  & 0.472  & 0.568  & 0.359  & 0.514  & 0.397  & 0.458  & 0.733  & 0.409 & 0.513  \\
\bottomrule
\end{tabular}
}
\vspace{-11pt}
\label{tab:main}
\end{table*}

Table~\ref{tab:main} compares \methodname{} against condensed-context, training-free, and training-based baselines on three textual benchmarks. At approximately $10\times$ compression, \methodname{} achieves the highest average F1 and LLM-judge scores across all models, retaining at least $88.5\%$ to $97\%$ of the average full-ICL F1 on each. On Llama-3.2-3B, it matches full ICL on NarrativeQA and nearly matches it on LoCoMo. Text summaries perform substantially worse than full ICL, particularly on detail-heavy LongHealth records, suggesting that summarization loses information needed for precise answers. Cartridges is the strongest baseline overall, yet \methodname{} outperforms it on all model-level averages, with $14.5\%$ and $9.5\%$ better F1 and judge score respectively.
% with mean gains of $+0.049$ F1 and $+0.043$ LLM-judge score. 
We  ablate the contribution of the \adapter{} in App.~\ref{app:trained-memories}, and show in App.~\ref{app:ablation-data} that our question-free self-study gives the \adapter{} a stronger foundation than the QA self-study used by Cartridges.
\begin{table}[t]
\caption{\textbf{Compression beyond the context window.} \textbf{bold} marks the best and \underline{underline} the second-best method. Results from compressing all ten LoCoMo conversations (218k tokens) for Llama3.2-3B,which exceed the model's context window, into one 5k token \store{} or Cartridge. We compare with \emph{Partial ICL} that keeps the first 9.6k tokens of each conversation, so that all ten fit together in a 96k-token and summaries concatenated per conversation \emph{Summaries} within the indicated budget.}
\centering
\small
\setlength{\tabcolsep}{7pt}
\definecolor{modelbg}{gray}{0.90}
\definecolor{oursbg}{RGB}{232,240,254}
\definecolor{iclcol}{RGB}{150,85,20}
\newcommand{\blockrow}[1]{\rowcolor{modelbg}\multicolumn{3}{c}{\textit{#1}} \\}
\newcommand{\icl}[1]{\textcolor{iclcol}{#1}}
%\resizebox{\linewidth}{!}{
\begin{tabular}{l cc}
\toprule
Method & F1 & Judge \\
\midrule
%\icl{Full ICL (one conversation at a time)} & \icl{0.370} & \icl{0.470} \\
% --- placeholder rows: replace label and values ---
% preamble: \usepackage{pifont}
Full ICL (218k) & \textcolor{gray}{\ding{55}} & \textcolor{gray}{\ding{55}} \\
Partial ICL (96k)                   & 0.129 & 0.167 \\
Summaries (5k)                     & 0.035 & 0.032 \\
% Summaries (10k)                     & 0.059 & 0.057 \\
\midrule
% \blockrow{5k tokens ($\sim$40$\times$ compression)}
Cartridges (5k)                    & \underline{0.201} & \underline{0.270} \\
\rowcolor{oursbg} \ourmethodname{} (5k)        & \textbf{0.243} & \textbf{0.320} \\

\bottomrule
\end{tabular}
%}
% \caption{Compressing all ten LoCoMo conversations into a single memory, queried with questions about any of them (Llama-3.2-3B). Full ICL places one conversation at a time in context and serves as a reference. Within each memory budget, \textbf{bold} marks the best and \underline{underline} the second-best method.}
\label{tab:multi-conv}
\end{table}

% \blockrow{10k tokens ($\sim$20$\times$ compression)}
% Cartridges                      & \underline{0.235} & \underline{0.304} \\
% % \rowcolor{oursbg} \store{} only           & 0.185 & 0.259 \\
% \rowcolor{ourg} \ourmethodname{}        & \textbf{0.267} & \textbf{0.346} \\   
% Table~\ref{tab:main} compares \methodname{} against condensed-context, training-free, and training-based baselines on three textual benchmarks. At approximately $10\times$ compression, \methodname{} achieves the highest average F1 and LLM-judge scores across all models, retaining at least $88\%$ of the average full-ICL F1 on each. On Llama-3.2-3B, it matches full ICL on NarrativeQA and nearly matches it on LoCoMo. Text summaries perform substantially worse than full ICL, particularly on detail-heavy LongHealth records, suggesting that summarization loses information needed for precise answers. Cartridges is the strongest baseline overall, yet \methodname{} outperforms it on all model-level averages, with mean gains of $+0.049$ F1 and $+0.043$ LLM-judge score.
\vspace{-8pt}
\paragraph{Robustness across architectures.}
Operating in the input embedding space, \store{}s and \adapter{}s require no architectural modifications and can be optimized for each model. In contrast, training-free KV-based methods compress only full-attention layers (one in four on Qwen3.5), leaving recurrent states derived from the full context unchanged (App.~\ref{app:hybrid-baselines}). Their performance varies across architectures: methods relying on attention from a few queries, such as SnapKV, KVzip, and AM-HAK, struggle on Qwen3.5, although AM-HAK is the strongest training-free method on Llama-3.2-3B. We hypothesize that Qwen3.5's gated attention produces sparser, more query-dependent patterns~\cite{Qiu2025GatedAF}, making attention of a few queries less reliable for estimating token importance. Methods less dependent on these signals, such as H2O and AM-OMP, remain more competitive.
\vspace{-8pt}
\paragraph{Compressing Beyond the context window}
Because self-study processes documents in chunks, \methodname{} can compress inputs that exceed the model's context window. We compress all ten LoCoMo conversations (218k tokens) into a single 5k-token \store{} and evaluate on the full benchmark. We do this for Llama3.2-3b whose context window is 128k tokens and we see in Table~\ref{tab:multi-conv} that \methodname{} outperforms Cartridges by $21\%$ in F1 and $19\%$ in judge score, and far exceeds both truncated ICL and per-conversation summaries, which retain too little of each conversation.

% Due to chunking, \methodname{} are able to compress documents that exceeds the model context window. We test this by compressing all 10 LoCoMo conversations (218k tokens) into a single (5k) \store{} and evaluating the benchmark. Results in table \ref{tab:multi-conv} that \methodname{} outpefrorms Cartridges by 0.5 judge points and is far superior to using a part of the full context or summaries of each conversation.
\vspace{-5pt}
\subsection{Multimodal Documents}
\label{sec:visual-results}
\begin{table}[t]
\caption{\textbf{Results on MMLongBench-Doc (MMLB-Doc) at approximately $10\times$ compression.} \textbf{Bold} denotes the best compressed method and \underline{underlining} the second best. Evaluated on 30 MMLB-Doc documents with Qwen3.5-4B and Qwen3.5-9B. Methods marked (+MixKV) are combined with MixKV. Full ICL, shown in amber, uses the full document and serves as a reference.}
\centering
\small \setlength{\tabcolsep}{4pt} \renewcommand{\arraystretch}{1.05}
\definecolor{oursbg}{RGB}{232,240,254}
\definecolor{iclcol}{RGB}{150,85,20}
\providecommand{\grouprule}{\specialrule{\lightrulewidth}{0pt}{0pt}}
\providecommand{\icl}[1]{\textcolor{iclcol}{#1}}
\newcommand{\mixkv}{\quad + MixKV}
\resizebox{\columnwidth}{!}{%
\begin{tabular}{l ccc ccc}
\toprule
 & \multicolumn{3}{c}{Qwen3.5-4B} & \multicolumn{3}{c}{Qwen3.5-9B} \\
\cmidrule(lr){2-4} \cmidrule(lr){5-7}
Method & Acc. & F1 & Judge & Acc. & F1 & Judge \\
\midrule
\icl{Full ICL}           & \icl{0.521} & \icl{0.507} & \icl{0.553} & \icl{0.546} & \icl{0.559} & \icl{0.607} \\
Low-Res. Document        & 0.294 & 0.272 & 0.336 & 0.351 & 0.325 & 0.361 \\
\grouprule
% H2O                      & 0.377 & 0.338 & 0.377 & \underline{0.389} & 0.377 & 0.406 \\
H2O(+MixKV)                   & \underline{0.399} & 0.344 & \underline{0.414} & 0.388 & \underline{0.385} & \underline{0.418} \\
%SnapKV                   & 0.227 & 0.136 & 0.230 & 0.263 & 0.204 & 0.254 \\
SnapKV(+MixKV)                  & 0.262 & 0.195 & 0.258 & 0.280 & 0.244 & 0.303 \\
%KVZip                    & 0.290 & 0.227 & 0.303 & 0.303 & 0.241 & 0.324 \\
KVZip(+MixKV)                   & 0.288 & 0.259 & 0.311 & 0.325 & 0.277 & 0.361 \\
%AM-HighestAttnKeys       & 0.330 & 0.275 & 0.357 & 0.344 & 0.319 & 0.365 \\
AM-HAK (+MixKV)                  & 0.352 & 0.310 & 0.373 & 0.346 & 0.303 & 0.385 \\
AM-OMP                   & 0.349 & 0.305 & 0.365 & 0.328 & 0.304 & 0.348 \\
\grouprule
Cartridges               & 0.331 & \underline{0.347} & 0.357 & 0.330 & 0.363 & 0.357 \\
\grouprule
\rowcolor{oursbg} \ourmethodname & \textbf{0.469} & \textbf{0.468} & \textbf{0.492} & \textbf{0.445} & \textbf{0.448} & \textbf{0.468} \\
\bottomrule
\end{tabular}
}
\vspace{-12pt}
\label{tab:mmlongbench}
\end{table}
% Table~\ref{tab:mmlongbench} evaluates whether our question-free self-study and our proposed adapter transfers to visually rich documents containing, in addition to text, tables, charts, and figures, processed as page images. \methodname{} achieves the best results among compression methods across all metrics on both models, outperforming Cartridges by $0.11$--$0.14$ in accuracy and recovering more than $89\%$ of full-ICL performance across all three metrics on Qwen3.5-4B. Low-resolution documents perform substantially worse, suggesting that naive downsampling loses fine-grained visual information retained by \store{}s. MixKV improves training-free baselines in most cases, with H2O~+~MixKV the strongest among them. Additional results and a more complete list of baselines can be found  in App.~\ref{app:additional_results}.
Table~\ref{tab:mmlongbench} evaluates whether our question-free self-study and \adapter{} transfer to visually rich documents containing tables, charts and figures besides text, processed as page images. \methodname{} achieves the best results among compression methods on all metrics for both models, outperforming Cartridges by $0.11$--$0.14$ in accuracy and recovering more than $89\%$ of full-ICL performance on all three metrics with Qwen3.5-4B. The low-resolution document proves a strong baseline,  especially on Qwen3.5-9B most compression methods fail or barely surpass it in multiple metrics. The only competitive baseline is H2O~+~MixKV and \methodname{} clearly exceed it on all three metrics, scoring $12$--$19\%$ higher in judge score across both models, highlighting that our approach seamlessly adapts and effectively scales in a multimodal setting. Additional results and baselines are given in App.~\ref{app:additional_results}.

\subsection{Analysis}
\vspace{-4pt}

\label{sec:analysis}
We examine the main claims of our paper through analyzing \methodname{}'s compression-performance trade-off, the \adapter{}'s contribution beyond question answering, inference cost, and self-study data requirements. Further analyses and ablations are provided in the Appendix.
\vspace{-12pt}
\paragraph{Effect of compression rate.}
\label{sec:compression-rate}
% =====================================================================
%  Memory-size plot (LLM judge vs. memory in GB), two panels:
%    (a) LoCoMo, Llama-3.2-3B      (b) MMLongBench-Doc, Qwen3.5-4B
%  Needs in preamble:
%    \usepackage{pgfplots}\pgfplotsset{compat=1.18}
%    \usepgfplotslibrary{groupplots}\usetikzlibrary{calc}
% =====================================================================
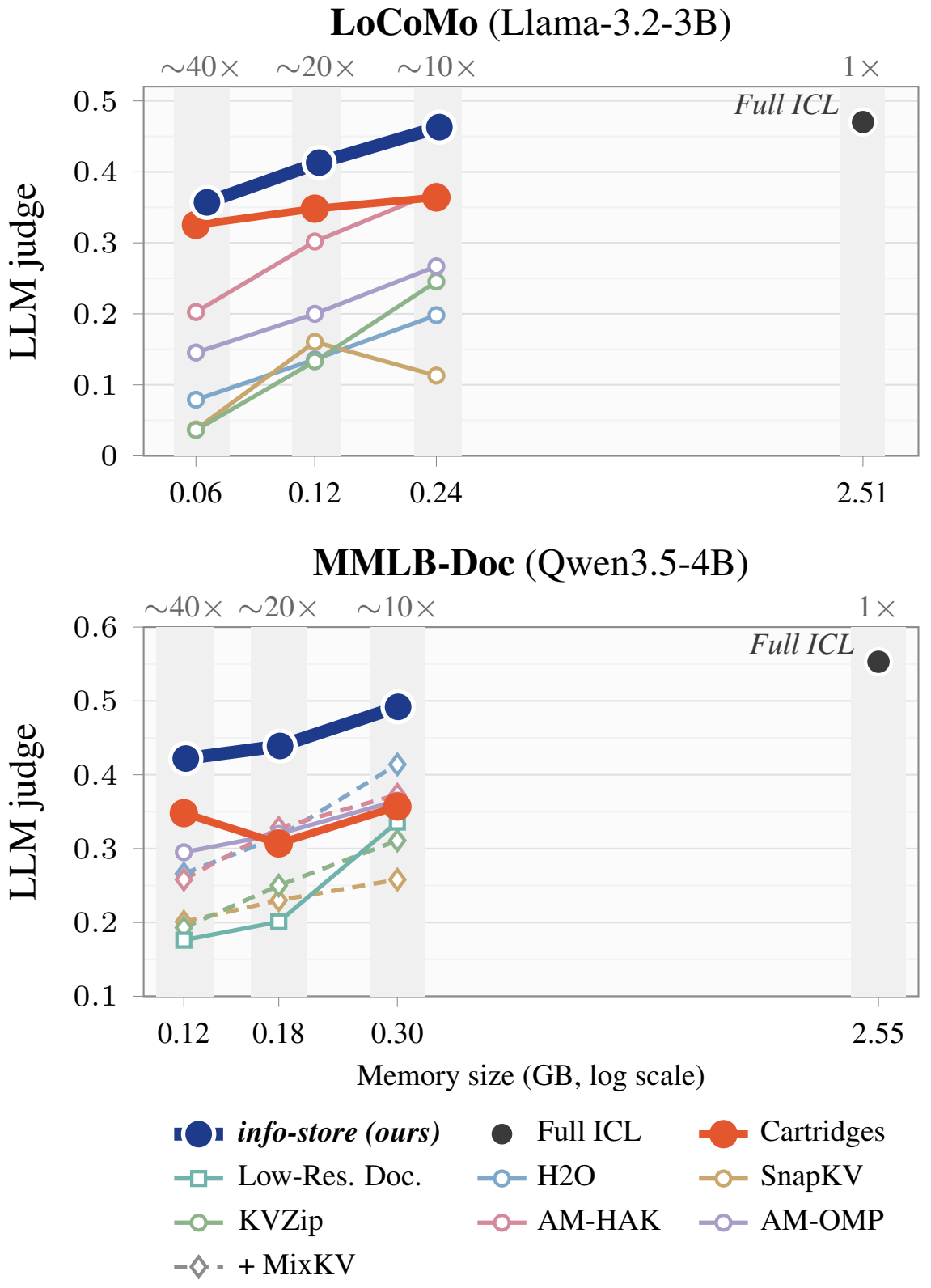
\begin{figure}[t]
\centering
% =====================================================================
%  DATA (use nan for missing values). x = memory size in GB.
%  All baselines share the same three sizes (40x / 20x / 10x);
%  our method has its own sizes in a separate table.
% =====================================================================

% ---------- (a) LoCoMo, Llama-3.2-3B ---------------------------------
\pgfplotstableread{
gb      h2o    snap   kvzip  amhak  amomp  kv
0.064  0.0790 0.0372 0.0364 0.2026 0.1455 0.3253
0.123  0.1358 0.1605 0.1331 0.3019 0.2000 0.3481
0.240  0.1981 0.1130 0.2455 0.3721 0.2669 0.364
}\locoBase
\pgfplotstableread{
gb      ours
0.068  0.357
0.126  0.413
0.244  0.463
}\locoOurs
\def\locoIclGB{2.506}   % Full ICL, memory (GB)
\def\locoIclJ{0.4701}   % Full ICL, LLM judge

% ---------- (b) MMLongBench-Doc, Qwen3.5-4B ---------------------------
\pgfplotstableread{
gb     h2o   h2omix snap  snapmix kvzip kvzipmix amhak amhakmix amomp lowres kv
0.116  0.221  0.266   0.189  0.201     0.242  0.193     0.254  0.258     0.295  0.176   0.348
0.177  0.307  0.316   0.197  0.230     0.246  0.250     0.320  0.328     0.320  0.201   0.307
0.300  0.377  0.414   0.230  0.258   0.303  0.311     0.357  0.373     0.365  0.336   0.357
}\mmlbBase
\pgfplotstableread{
gb     ours
0.117  0.422
0.178  0.439
0.301  0.492
}\mmlbOurs
\def\mmlbIclGB{2.553}   % Full ICL, memory (GB)
\def\mmlbIclJ{0.553}    % Full ICL, LLM judge

% Legend name of the full method (main-file definition takes precedence)
\providecommand{\ourmethodname}{\textsc{Store} + \textsc{Adapter}}

% =====================================================================
%  COLOURS
% =====================================================================
\definecolor{ourcol}{HTML}{1E3A8A}    % our full method: navy (most prominent)
\definecolor{kvcol}{HTML}{E4572E}     % Cartridges: vermilion
\definecolor{lowrescol}{HTML}{6FB3AA} % Low-res. document: muted teal
\definecolor{iclcol}{HTML}{3A3A3A}    % Full ICL
\definecolor{bgA}{HTML}{7FA7C9}       % H2O        - dusty blue
\definecolor{bgB}{HTML}{C9A66B}       % SnapKV     - sand
\definecolor{bgC}{HTML}{8DB38B}       % KVZip      - sage
\definecolor{bgD}{HTML}{D48A9A}       % AM-HAK     - rose
\definecolor{bgE}{HTML}{A89CC8}       % AM-OMP     - lavender

% =====================================================================
%  STYLES
% =====================================================================
\pgfplotsset{
  gbaxis/.style={
    xmode=log, log basis x=10,
    set layers,
    xticklabel style={font=\scriptsize, /pgf/number format/fixed},
    yticklabel style={font=\scriptsize, /pgf/number format/fixed, /pgf/number format/precision=2},
    ytick distance=0.1, minor y tick num=1,
    ymajorgrids, yminorgrids,
    major grid style={black!12},
    minor grid style={black!5},
    axis line style={black!45},
    tick style={black!45},
    major tick length=2.5pt, minor tick length=0pt,
    tick align=outside,
    xtick pos=bottom, ytick pos=left,
    axis background/.style={fill=black!1.5},
    ymin=0,
    clip=false,
    label style={font=\small},
    title style={font=\small\bfseries, yshift=1pt},
  },
  icl/.style={iclcol, densely dashed, line width=0.9pt},
  icldot/.style={iclcol, only marks, mark=*, mark size=3pt,
                 mark options={solid, fill=iclcol, draw=white, line width=0.8pt}, forget plot},
  bg/.style={line width=1pt, mark=*, mark size=1.7pt, mark options={solid, fill=white, line width=0.8pt}},
  bgmix/.style={bg, densely dashed, mark=diamond*, mark size=2.3pt},   % "+ MixKV": same colour, dashed
  kv/.style={kvcol, line width=1.8pt, mark=*, mark size=2.4pt, mark options={fill=kvcol}},
  lowres/.style={lowrescol, line width=1pt, mark=square*, mark size=1.6pt, mark options={solid, fill=white, line width=0.8pt}},
  ours/.style={ourcol, line width=3pt, mark=*, mark size=3.6pt, mark options={fill=ourcol, draw=white, line width=1pt}},
}

% Shaded band grouping one compression level: #1 = baseline GB, #2 = our GB, #3 = label
\newcommand{\ratioband}[3]{%
  \fill[black!6, on layer=axis background]
    ({axis cs:{min(#1,#2)/1.13},0} |- {rel axis cs:0,0}) rectangle
    ({axis cs:{max(#1,#2)*1.13},0} |- {rel axis cs:0,1});
  \node[anchor=south, font=\scriptsize, text=black!60, inner sep=1.5pt]
    at ({axis cs:{sqrt(#1*#2)},0} |- {rel axis cs:0,1}) {#3};
}
% Full ICL: dashed reference line across the panel + a dot at its real size
% #1 = GB, #2 = score
\newcommand{\iclref}[2]{%
  %\draw[iclcol, densely dashed, line width=0.9pt] ({rel axis cs:0,0} |- {axis cs:#1,#2}) -- ({rel axis cs:1,0} |- {axis cs:#1,#2});
  \addplot[icldot] coordinates {(#1,#2)};
  \fill[black!6, on layer=axis background]
    ({axis cs:{#1/1.13},0} |- {rel axis cs:0,0}) rectangle
    ({axis cs:{#1*1.13},0} |- {rel axis cs:0,1});
  \node[anchor=south, font=\scriptsize, text=black!60, inner sep=1.5pt]
    at ({axis cs:#1,0} |- {rel axis cs:0,1}) {1$\times$};
  \node[anchor=south east, font=\scriptsize\itshape, text=iclcol, inner sep=1.5pt, xshift=-4pt]
    at (axis cs:#1,#2) {Full ICL};
}

\begin{tikzpicture}
% ---- SIZE KNOBS ------------------------------------------------------
%  height       : vertical size of each plot (main knob)
%  width        : horizontal size of each plot (keep <= \columnwidth)
%  vertical sep : gap between the two plots (room for the top plot's
%                 tick labels + the bottom plot's title and band labels)
% ----------------------------------------------------------------------
\begin{groupplot}[
  group style={group size=1 by 2, vertical sep=1.4cm, xlabels at=edge bottom},
  gbaxis, width=0.95\columnwidth, height=4.6cm,
  xlabel={Memory size (GB, log scale)},
  xlabel style={font=\scriptsize, yshift=2pt},
]
% --------------------- (a) LoCoMo, Llama-3.2-3B ---------------------
\nextgroupplot[title={LoCoMo \textmd{(Llama-3.2-3B)}},
  ylabel={LLM judge}, ymin=0, ymax=0.52,
  xmin=0.048, xmax=3.4,
  xtick={0.064,0.123,0.240,2.506},
  xticklabels={0.06,0.12,0.24,2.51}]
  \ratioband{0.064}{0.068}{$\sim$40$\times$}
  \ratioband{0.123}{0.126}{$\sim$20$\times$}
  \ratioband{0.240}{0.244}{$\sim$10$\times$}
  \iclref{\locoIclGB}{\locoIclJ}
  \addplot[bg, bgA] table[x=gb, y=h2o]   {\locoBase};
  \addplot[bg, bgB] table[x=gb, y=snap]  {\locoBase};
  \addplot[bg, bgC] table[x=gb, y=kvzip] {\locoBase};
  \addplot[bg, bgD] table[x=gb, y=amhak] {\locoBase};
  \addplot[bg, bgE] table[x=gb, y=amomp] {\locoBase};
  \addplot[kv]      table[x=gb, y=kv]    {\locoBase};
  \addplot[ours]    table[x=gb, y=ours]  {\locoOurs};

% ----------------- (b) MMLongBench-Doc, Qwen3.5-4B -----------------
\nextgroupplot[title={MMLB-Doc \textmd{(Qwen3.5-4B)}},
  ylabel={LLM judge}, ymin=0.1, ymax=0.6,
  xmin=0.097, xmax=3.05,
  xtick={0.116,0.177,0.300,2.553},
  xticklabels={0.12,0.18,0.30,2.55}]
  \ratioband{0.116}{0.117}{$\sim$40$\times$}
  \ratioband{0.177}{0.178}{$\sim$20$\times$}
  \ratioband{0.300}{0.301}{$\sim$10$\times$}
  \iclref{\mmlbIclGB}{\mmlbIclJ}
  % H2O, SnapKV, KVZip and AM-HAK are shown only with MixKV here (dashed = + MixKV)
  \addplot[bgmix, bgA] table[x=gb, y=h2omix]   {\mmlbBase};
  \addplot[bgmix, bgB] table[x=gb, y=snapmix]  {\mmlbBase};
  \addplot[bgmix, bgC] table[x=gb, y=kvzipmix] {\mmlbBase};
  \addplot[bgmix, bgD] table[x=gb, y=amhakmix] {\mmlbBase};
  \addplot[bg, bgE]    table[x=gb, y=amomp]    {\mmlbBase};
  \addplot[lowres]     table[x=gb, y=lowres]   {\mmlbBase};
  \addplot[kv]         table[x=gb, y=kv]       {\mmlbBase};
  \addplot[ours]       table[x=gb, y=ours]     {\mmlbOurs};
\end{groupplot}

% ------------------------- common legend ----------------------------
% Built separately so it lists every method once, whichever panel(s) it appears in.
\begin{axis}[hide axis, scale only axis, width=1pt, height=1pt,
  xmin=0, xmax=1, ymin=0, ymax=1,
  legend to name=memlegend, legend columns=3,
  legend image code/.code={\draw[mark repeat=2, mark phase=2, #1] plot coordinates {(0cm,0cm) (0.2cm,0cm) (0.4cm,0cm)};},   % shorter line samples (default 0.6cm)
  legend cell align=left,
  legend style={font=\scriptsize, draw=none, fill=none,
                /tikz/every even column/.append style={column sep=6pt},
                /tikz/every row/.append style={row sep=1pt}}]
  \addlegendimage{ours}         \addlegendentry{\textbf{\ourmethodname{}}}
  \addlegendimage{only marks, iclcol, mark=*, mark size=2.2pt, mark options={fill=iclcol}} \addlegendentry{Full ICL}
  \addlegendimage{kv}           \addlegendentry{Cartridges}
  \addlegendimage{lowres}       \addlegendentry{Low-Res. Doc.}
  \addlegendimage{bg, bgA}      \addlegendentry{H2O}
  \addlegendimage{bg, bgB}      \addlegendentry{SnapKV}
  \addlegendimage{bg, bgC}      \addlegendentry{KVZip}
  \addlegendimage{bg, bgD}      \addlegendentry{AM-HAK}
  \addlegendimage{bg, bgE}      \addlegendentry{AM-OMP}
  \addlegendimage{bgmix, black!45} \addlegendentry{+ MixKV}
\end{axis}
\path (group c1r2.south) + (0,-0.75cm)   % legend offset below the bottom plot
  node[anchor=north] {\pgfplotslegendfromname{memlegend}};
\end{tikzpicture}
\vspace{-8pt}

\caption{\textbf{LLM-judge score versus memory size.} Top: LoCoMo with Llama-3.2-3B. Bottom: MMLB-Doc (30 documents) with Qwen3.5-4B. Shaded bands group methods at the same compression level ($\sim$40$\times$, $\sim$20$\times$, $\sim$10$\times$); all baselines share the same memory budget within a band, while \ourmethodname{} has a slightly different footprint. On MMLB-Doc, H2O, SnapKV, KVZip and AM-HAK are combined with MixKV (dashed lines); on LoCoMo they are used without it. The dark dot marks full in-context learning at its uncompressed memory size.}
\vspace{-4pt}
\label{fig:memsize_onlymixkv}
\end{figure}
Figure~\ref{fig:memsize_onlymixkv} extends the comparisons in Tables~\ref{tab:main} and~\ref{tab:mmlongbench} to $20\times$ and $40\times$ compression on LoCoMo(Llama-3.2-3B) and MMLB-Doc(Qwen3.5-4B). \methodname{} outperforms baselines at every compression rate, approaching full ICL at $10\times$ and retaining 76\% of its judge score in both cases at $40\times$. Its advantage over Cartridges grows with memory capacity, suggesting that \methodname{} benefits more effectively from larger learned memories.

Training-free KV compression degrades more sharply with increasing compression. From $10\times$ to $40\times$, the strongest training-free baselines lose $45.5\%$ of their judge score on LoCoMo (AM-HAK) and $35.7\%$ on MMLB-Doc (H2O + MixKV), compared with $22.9\%$ and $14.2\%$ for \methodname{}. Low-resolution documents degrade particularly sharply (0.336 to 0.176), suggesting that aggressive downsampling discards fine-grained visual information needed for document QA.
\vspace{-8pt}
\paragraph{Role of the \adapter{}: composition.}
\label{sec:composition}
\begin{table}[t]
\vspace{-4pt}

\caption{\textbf{Composition of textual and visual stores.}
LLM-judge scores for $K$ composed stores on LoCoMo
(Llama-3.2-3B) and MMLB-Doc (Qwen3.5-4B, $10\times$).
Amber denotes Full ICL; blue denotes \methodname{}.
Cartridges cannot be composed on Qwen3.5.}
\centering
\small
\setlength{\tabcolsep}{3pt}
\renewcommand{\arraystretch}{1.0}
\definecolor{oursbg}{RGB}{232,240,254}
\definecolor{iclbg}{RGB}{255,244,226}

\resizebox{\columnwidth}{!}{%
\begin{tabular}{llcccc}
\toprule
Dataset & $K$ & Full ICL & Cartridges
        & w/o \adapter{} & \ourmethodname{} \\
\midrule
\multirow{3}{*}{LoCoMo}
& 1 & \cellcolor{iclbg}0.470 & 0.364 & 0.412
    & \cellcolor{oursbg}\textbf{0.445} \\
& 2 & \cellcolor{iclbg}0.368 & 0.277 & 0.293
    & \cellcolor{oursbg}\textbf{0.386} \\
& 5 & \cellcolor{iclbg}0.275 & 0.164 & 0.130
    & \cellcolor{oursbg}\textbf{0.256} \\
\midrule
\multirow{3}{*}{MMLB-Doc}
& 1 & \cellcolor{iclbg}0.553 & 0.357 & 0.475
    & \cellcolor{oursbg}\textbf{0.480} \\
& 2 & \cellcolor{iclbg}0.500 & \textcolor{gray}{\ding{55}} & 0.398
    & \cellcolor{oursbg}\textbf{0.471} \\
& 5 & \cellcolor{iclbg}0.451 & \textcolor{gray}{\ding{55}} & 0.365
    & \cellcolor{oursbg}\textbf{0.406} \\
\bottomrule
\end{tabular}%
}
\vspace{-12pt}
\label{tab:composition}
\end{table}
We investigate whether multiple \store{}s can be composed effectively on LoCoMo (Llama-3.2-3B) and MMLB-Doc (Qwen3.5-4B). During training, here the adapter is exposed to multiple independently trained composed stores to encourage compositionality.
As shown in Table~\ref{tab:composition}, long document question--answering in the presence of other irrelevant documents is  intrinsically harder, as evidenced by the degradation in the full ICL performance as K grows.
% multi-document querying in the presence of other irrelevant documents is intrinsically harder, and even Full ICL degrades as $K$ grows. 
On LoCoMo, Cartridges retains only 76\% and 45\% of its single-store judge score at $K{=}2$ and $K{=}5$, whereas \methodname{} remains within 0.02 of Full ICL. On MMLB-Doc, \methodname{} retains 98\% and 85\% of its single-store score, compared with 84\% and 77\% without the \adapter{}. Cartridges cannot be composed on Qwen3.5 because its stores contain independent recurrent states. These results show that, beyond learning the task and answer format, the \adapter{} enables effective composition of textual and visual \store{}s. Complete F1, accuracy, and LLM-judge results are provided in App.~\ref{app:additional_results}.
% \paragraph{Role of the \adapter{}: composition.}
% %Full-ICL performance generally decreases as more inputs are combined
\vspace{-10pt}
\paragraph{Role of the \adapter{}: answer quality and format compliance.}
\label{sec:qualitative}
We examine the \adapter{}'s effect on generated answers. Qualitative examples (App.~\ref{app:qualitative}, Fig.~\ref{fig:adapter-examples}) illustrate how it produces more concise, targeted answers with fewer irrelevant details. We also measure compliance with the required \texttt{<answer>} tags on LongHealth (Llama-3.2-3B). Compliance drops from 63.5\% with Full ICL to 25.8\% with the \store{} alone, but rises to \textbf{97.0\%} with the \adapter{} trained on the desired response format, surpassing Full ICL.
\vspace{-24pt}
\paragraph{Inference efficiency.}
\label{sec:efficiency}
% =====================================================================
%  Efficiency plot: throughput + peak-memory increase vs. KV-cache size
%  (NVIDIA RTX PRO 6000 Blackwell Server Edition, 96 GB)
%  Needs in preamble:
%    \usepackage{pgfplots}\pgfplotsset{compat=1.18}
%    \usepgfplotslibrary{groupplots}\usetikzlibrary{calc}
% =====================================================================
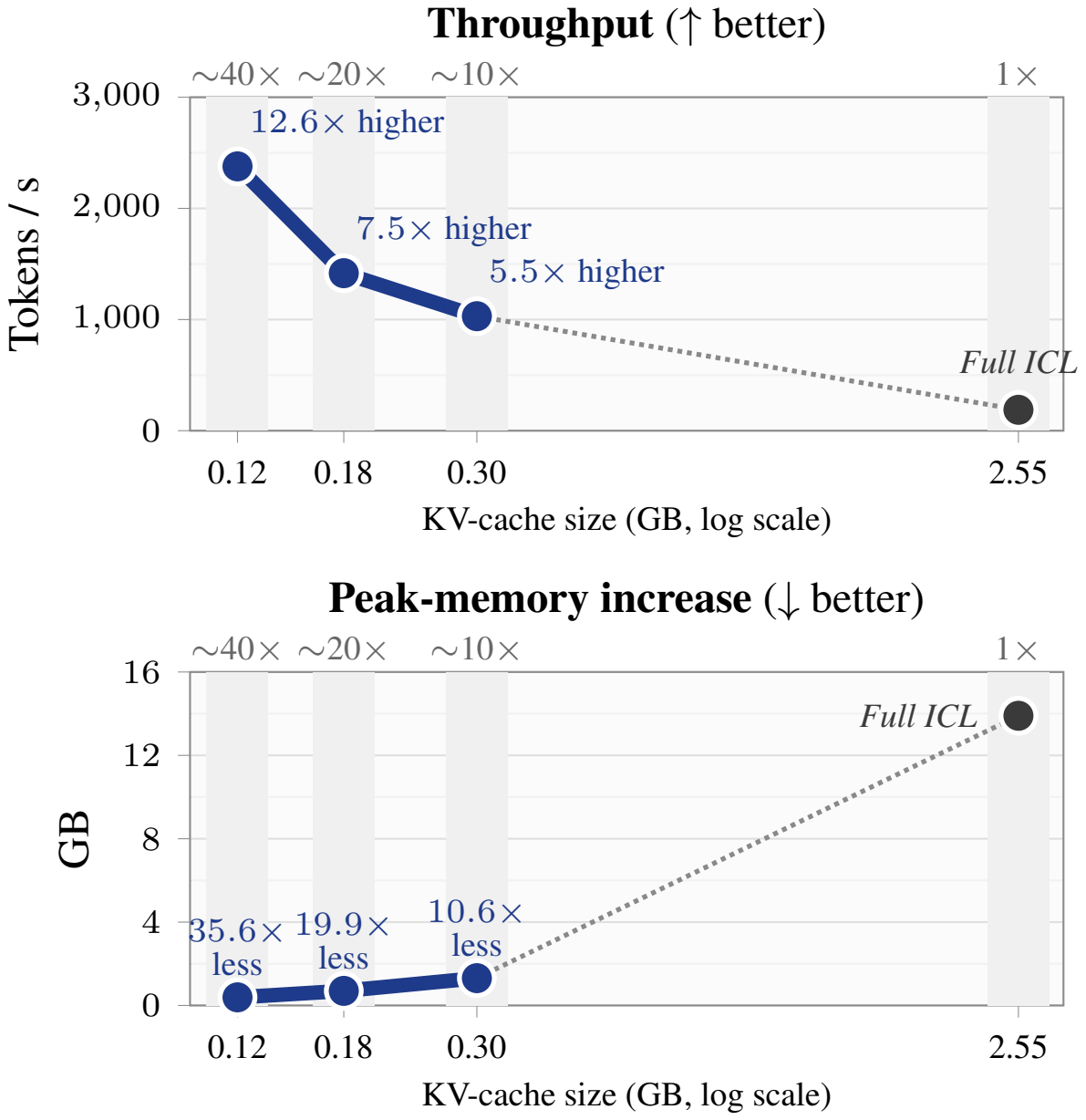
\begin{figure}[t]
\centering
% =====================================================================
%  DATA. gb = KV-cache size (GB); thr = throughput (tokens/s);
%  mem = peak-memory increase over model weights (GB), 100 generated tokens.
%  The "x higher" / "x less" labels are computed automatically vs. Full ICL.
% =====================================================================
\pgfplotstableread{
gb     thr    mem
0.117  2378   0.39
0.178  1417   0.70
0.301  1030   1.31
}\effOurs
\def\effIclGB{2.553}    % Full ICL, KV-cache size (GB)
\def\effIclThr{188}     % Full ICL, throughput (tokens/s)
\def\effIclMem{13.90}   % Full ICL, peak-memory increase (GB)

\providecommand{\ourmethodname}{\textsc{Store} + \textsc{Adapter}}

% =====================================================================
%  COLOURS / STYLES (same palette as the memory-size figure)
% =====================================================================
\definecolor{ourcol}{HTML}{1E3A8A}
\definecolor{iclcol}{HTML}{3A3A3A}
\pgfplotsset{
  effaxis/.style={
    xmode=log, log basis x=10,
    set layers, clip=false,
    xmin=0.097, xmax=3.05,
    xtick={0.117,0.178,0.301,2.553},
    xticklabels={0.12,0.18,0.30,2.55},
    xticklabel style={font=\scriptsize},
    yticklabel style={font=\scriptsize, /pgf/number format/fixed},
    ymajorgrids, yminorgrids, minor y tick num=1,
    major grid style={black!12}, minor grid style={black!5},
    axis line style={black!45}, tick style={black!45},
    major tick length=2.5pt, minor tick length=0pt,
    tick align=outside, xtick pos=bottom, ytick pos=left,
    axis background/.style={fill=black!1.5},
    ymin=0,
    label style={font=\small},
    title style={font=\small\bfseries, yshift=1pt},
  },
  effours/.style={ourcol, line width=3pt, mark=*, mark size=3.6pt,
                  mark options={fill=ourcol, draw=white, line width=1pt}},
  efficl/.style={iclcol, only marks, mark=*, mark size=3.6pt,
                 mark options={fill=iclcol, draw=white, line width=1pt}},
  effgain/.style n args={2}{
                  nodes near coords={\pgfmathprintnumber[fixed, fixed zerofill, precision=1]{\pgfplotspointmeta}$\times$#1{\mdseries #2}},
                  every node near coord/.append style={font=\scriptsize\bfseries, text=ourcol, align=center,
                                                       anchor=south, yshift=3pt, inner sep=1pt}},
}
% Shaded band + compression label at the top: #1 = GB, #2 = label
\newcommand{\effband}[2]{%
  \fill[black!6, on layer=axis background]
    ({axis cs:{#1/1.13},0} |- {rel axis cs:0,0}) rectangle
    ({axis cs:{#1*1.13},0} |- {rel axis cs:0,1});
  \node[anchor=south, font=\scriptsize, text=black!60, inner sep=1.5pt]
    at ({axis cs:#1,0} |- {rel axis cs:0,1}) {#2};
}
\newcommand{\effbands}{%
  \effband{0.117}{$\sim$40$\times$}
  \effband{0.178}{$\sim$20$\times$}
  \effband{0.301}{$\sim$10$\times$}
  \effband{\effIclGB}{1$\times$}
}

\begin{tikzpicture}
% ---- SIZE KNOBS ------------------------------------------------------
%  width        : horizontal size of each plot
%  height       : vertical size of each plot (main knob for "smaller/larger")
%  vertical sep : gap between the two plots (must leave room for the
%                 x-label of the top plot and the title of the bottom one)
% ----------------------------------------------------------------------
\begin{groupplot}[
  group style={group size=1 by 2, vertical sep=1.75cm},
  effaxis, width=0.95\columnwidth, height=4.0cm,
  xlabel={KV-cache size (GB, log scale)},
  xlabel style={font=\scriptsize, yshift=2pt},
]
% ----------------------------- Throughput ----------------------------
\nextgroupplot[title={Throughput \textmd{($\uparrow$ better)}},
  ylabel={Tokens / s}, ymax=3000, ytick distance=1000]
  \effbands
  \draw[iclcol!60, densely dotted, line width=1pt] (axis cs:0.301,1030) -- (axis cs:\effIclGB,\effIclThr);
  \addplot[effours, effgain={ }{higher}, point meta={\thisrow{thr}/\effIclThr},
    every node near coord/.append style={anchor=south west, xshift=1pt, yshift=1pt}]
    table[x=gb, y=thr] {\effOurs};
  \addplot[efficl] coordinates {(\effIclGB,\effIclThr)};
  \node[anchor=south, font=\scriptsize\itshape, text=iclcol, yshift=4pt]
    at (axis cs:\effIclGB,\effIclThr) {Full ICL};

% ------------------------ Peak-memory increase ------------------------
\nextgroupplot[title={Peak-memory increase \textmd{($\downarrow$ better)}},
  ylabel={GB}, ymax=16, ytick distance=4]
  \effbands
  \draw[iclcol!60, densely dotted, line width=1pt] (axis cs:0.301,1.31) -- (axis cs:\effIclGB,\effIclMem);
  \addplot[effours, effgain={\\[-1pt]}{less}, point meta={\effIclMem/\thisrow{mem}}]
    table[x=gb, y=mem] {\effOurs};
  \addplot[efficl] coordinates {(\effIclGB,\effIclMem)};
  \node[anchor=east, font=\scriptsize\itshape, text=iclcol, xshift=-5pt]
    at (axis cs:\effIclGB,\effIclMem) {Full ICL};
\end{groupplot}
\end{tikzpicture}
\vspace{-6pt}

\caption{\textbf{Inference efficiency of \ourmethodname{} versus full in-context learning (ICL).} Measured on one NVIDIA RTX PRO 6000 Blackwell Server Edition GPU (96\,GB). \emph{Top:} throughput, i.e.\ total tokens generated per second when the GPU serves as many queries concurrently as fit in its memory. \emph{Bottom:} increase in peak memory caused by the KV cache when generating 100 tokens. Labels give the improvement over full ICL}
\vspace{-16pt}
\label{fig:efficiency}
\end{figure}
Our \methodname{} can be especially valuable for edge deployment, e.g.,  an MLLM based assistant that  has to answer frequent questions about a domain specific document such as a product manual.
To demonstrate this, fig.~\ref{fig:efficiency} evaluates the inference efficiency of \methodname{} on MMLB-Doc with Qwen3.5-4B, reusing precomputed memory states across queries. Throughput is measured as the total generated tokens per second under maximum GPU-supported query concurrency. At $10\times$ compression, \methodname{} achieves $5.5\times$ the throughput of Full ICL, increasing to $12.6\times$ at $40\times$. We also measure the increase in peak GPU memory due to KV caching when generating 100 tokens. At $10\times$, \methodname{} requires $10.6\times$ less additional memory than Full ICL (1.31 vs.\ 13.9\,GB), dropping below 1\,GB at $20\times$ and $40\times$. These gains demonstrate the deployment benefits of compact, reusable memories for long multimodal contexts.
%\paragraph{Inference efficiency.}
%\label{sec:efficiency}
%\input{figures/inference_throughput_peak_meme}
%Fig.~\ref{fig:efficiency} shows the deployment cost of \methodname{} with Qwen3.5-4B on MMLB-Doc, where contexts are largest, on a single RTX PRO 6000 GPU (96\,GB), reusing the precomputed KV states of $S_i \oplus A$ across queries. We measure throughput, i.e.\ the total number of tokens generated per second when the GPU serves as many queries concurrently as fit in its memory. Our \stores{} reach $5.5\times$ the throughput of full ICL at $10\times$ compression and up to $12.6\times$ at $40\times$, at the best lowest performance trade-off compared to all compression baselines.
%We also report the increase in peak memory caused by the KV cache when generating 100 tokens. \methodname{} increases peak memory $10.6\times$ less than full ICL (1.31 vs.\ 13.9\,GB), and by under 1\,GB at $20\times$ and $40\times$, making long multimodal contexts usable on memory-constrained hardware such as edge devices.
\vspace{-12pt}
\paragraph{Self-study data efficiency.}
\label{sec:data-efficiency}
% \input{tables/data_effeciency}
% ---- Option C: judge only, compact; F1/Acc. moved to the appendix ---------
\begin{table}[t]
\caption{\textbf{Performance comparison with fewer generated  data for self-study.} Judge scores on LoCoMo(Llama3.2-3b, Qwen3.5-4b) and MMLB-Doc(Qwen3.5-4b) for Cartridges (Cart.) and \ourmethodname{}, trained with 50\%(5k) and 25\%(2.5k) of the original self-study data (10k). Full ICL (gray) is an uncompressed reference. Our method outperforms Cartridges at every budget and degrades much less as data decreases.}
\centering
\small
\setlength{\tabcolsep}{4pt}
\definecolor{oursbg}{RGB}{232,240,254}
\providecommand{\g}[1]{\textcolor{gray}{#1}}
\begin{tabular}{l l c ccc}
\toprule
 & & & \multicolumn{3}{c}{Self-study data} \\
\cmidrule(lr){4-6}
Setting & Method & \g{ICL} & 100\% & 50\% & 25\% \\
\midrule
\multirow{2}{*}{\makecell[l]{LoCoMo\\Llama3.2-3B}} & Cartridges & \multirow{2}{*}{\g{0.470}} & 0.364 & 0.330 & 0.303 \\
 & \cellcolor{oursbg}Ours & & \cellcolor{oursbg}\textbf{0.463} & \cellcolor{oursbg}\textbf{0.460} & \cellcolor{oursbg}\textbf{0.420} \\
\midrule
\multirow{2}{*}{\makecell[l]{LoCoMo\\Qwen3.5-4B}} & Cartridges & \multirow{2}{*}{\g{0.649}} & 0.533 & 0.458 & 0.453 \\
 & \cellcolor{oursbg}Ours & & \cellcolor{oursbg}\textbf{0.590} & \cellcolor{oursbg}\textbf{0.562} & \cellcolor{oursbg}\textbf{0.569} \\
\midrule
\multirow{2}{*}{\makecell[l]{MMLB-Doc\\Qwen3.5-4B}} & Cartridges & \multirow{2}{*}{\g{0.553}} & 0.357 & 0.316 & 0.281 \\
 & \cellcolor{oursbg}Ours & & \cellcolor{oursbg}\textbf{0.492} & \cellcolor{oursbg}\textbf{0.488} & \cellcolor{oursbg}\textbf{0.442} \\
\bottomrule
\end{tabular}
\vspace{-12pt}

\label{tab:data-efficiency-new}
\end{table}
% Table~\ref{tab:data-efficiency-new} compares \methodname{} and Cartridges as self-study data is reduced to 50\% and 25\% of the original budget. On LoCoMo and MMLB-Doc, \methodname{} outperforms Cartridges at every budget and, with only 2.5k generated responses, still surpasses Cartridges trained on 10k. With Qwen3.5-4B, \methodname{} is nearly insensitive to data reduction, whereas Cartridges loses 15\% of its judge score at 25\% data. Both methods degrade with less data on Llama-3.2-3B, but \methodname{} degrades more slowly. Overall, \methodname{} maintains stronger performance with fewer self-study examples, demonstrating greater data efficiency than Cartridges.All metrics listed in App.~\ref{app:data-eff-full}.
Table~\ref{tab:data-efficiency-new} compares \methodname{} and Cartridges as self-study data is reduced to 50\% and 25\% of the original budget. On both LoCoMo and MMLB-Doc, \methodname{} outperforms Cartridges at every budget and, with only 2.5k generated responses, still surpasses Cartridges trained on 10k. On LoCoMo with Qwen3.5-4B, \methodname{} is nearly insensitive to data reduction, whereas Cartridges loses 15\% of its judge score at 25\% data while on Llama-3.2-3B both methods degrade, but \methodname{} more slowly. The same holds on MMLB-Doc, where with a quarter of the data, \methodname{} loses 10\% of its judge score, compared to 21\% for Cartridges, and is virtually unaffected at half the data. Overall, \methodname{} maintains stronger performance with fewer self-study examples than Cartridges. All metrics are listed in App.~\ref{app:data-eff-full}.
%\textcolor{red}{\paragraph{Compressing contexts beyond the context window.} Move to appendix; remove this placeholder once the appendix section exists.}
\vspace{-6pt}
\section{Conclusion}
\vspace{-4pt}
% We introduced \methodname{}, a long-context compression framework that decouples knowledge retention from extraction. Question-free self-study distills textual and multimodal documents into compact information stores, while a shared \adapter{} enables question answering, format compliance, and composition. Across four unimodal and multi-modal benchmarks and three models, \methodname{} outperforms evaluated compression baselines at roughly $10\times$-, retaining 88--97\% of Full-ICL F1 on textual benchmarks.  \methodname{} remains effective at higher compression rates and with less self-study data, supports composition of multiple stores, and substantially improves inference efficiency.
We introduced \methodname{}, a long-context compression framework that decouples knowledge retention from extraction. Question-free self-study distills documents into compact information stores, while a shared \adapter{} enables question answering, format compliance and composition.
At roughly $10\times$ compression, \methodname{} is the strongest method across all textual and multimodal benchmarks: on the visually rich MMLB-Doc, it scores $12$--$19\%$ higher in judge score than the strongest baseline, and on three text benchmarks it recovers $88$--$97\%$ of full-ICL F1. \methodname{} remains effective at higher compression rates and with less self-study data, supports composing multiple stores, and substantially improves inference efficiency.
%In this work, we propose \methodname{}, a new SOTA method for  long context compression based on question-free self-study. The key is to disentangle the role of knowledge retention from knowledge extraction. Information stores  are trained to maximize knowledge acquisition while a shared adapter is pretrained to enable question answering and compositionality, both parametrized as compact soft-prompts.

%Across three benchmarks and three models, \methodname{} achieves the best average F1 and LLM-judge scores among the evaluated methods  at roughly $10\times$ compression, retaining 88--97\% of the average Full-ICL F1. \methodname{} provides steady gains under strong compression rate, limited self-study data and when input exceeds model's context limits or when multiple stores are composed.

% \section{AI use}
% We used an AI assistant to check and rephrase the authors' text, to help in the debugging of our code implementations, all such text and code were reviewed by the authors. The assistant did not contribute to the research content.
\section{AI use}
We used an AI assistant to check and rephrase the authors' text and to help debug the method's code implementations. All such text and code were reviewed by the authors. The research ideas, methodology, experiments and conclusions are entirely the authors' own.

{
    \small
    \bibliographystyle{ieeenat_fullname}
    \bibliography{main}

@String(ICCV= {Int. Conf. Comput. Vis.})

@String(ICLR = {Int. Conf. Learn. Represent.})

@String(AAAI = {AAAI})

@String(ICCV  = {ICCV})

@String(ICLR  = {ICLR})

@article{zweiger2026fast,
  title={Fast kv compaction via attention matching},
  author={Zweiger, Adam and Fu, Xinghong and Guo, Han and Kim, Yoon},
  journal={arXiv preprint arXiv:2602.16284},
  year={2026}
}

@inproceedings{jimenez2024swe,
  title={Swe-bench: Can language models resolve real-world github issues?},
  author={Jimenez, Carlos E and Yang, John and Wettig, Alexander and Yao, Shunyu and Pei, Kexin and Press, Ofir and Narasimhan, Karthik},
  booktitle={International Conference on Learning Representations},
  volume={2024},
  pages={54107--54157},
  year={2024}
}

@inproceedings{yuan2025personalized,
  title={Personalized large language model assistant with evolving conditional memory},
  author={Yuan, Ruifeng and Sun, Shichao and Li, Yongqi and Wang, Zili and Cao, Ziqiang and Li, Wenjie},
  booktitle={Proceedings of the 31st International Conference on Computational Linguistics},
  pages={3764--3777},
  year={2025}
}

@inproceedings{kim2026kvzip,
  title     = {{KVzip}: Query-Agnostic {KV} Cache Compression with Context Reconstruction},
  author    = {Kim, Jang-Hyun and Kim, Jinuk and Kwon, Sangwoo and Lee, Jae W. and Yun, Sangdoo and Song, Hyun Oh},
  booktitle = {Advances in Neural Information Processing Systems},
  volume    = {38},
  pages     = {167563--167591},
  year      = {2025}
}

@inproceedings{eyuboglu2026cartridges,
  title={Cartridges: Lightweight and general-purpose long context representations via self-study},
  author={Eyuboglu, Sabri and Ehrlich, Ryan and Arora, Simran and Guha, Neel and Zinsley, Dylan and Liu, Emily and Rudra, Atri and Zou, James Y and Mirhoseini, Azalia and Re, Christopher},
  booktitle={International Conference on Learning Representations},
  volume={2026},
  pages={42642--42687},
  year={2026}
}

@inproceedings{dorovatas2026modular,
  title     = {Position: Modular Memory is the Key to Continual Learning Agents},
  author    = {Dorovatas, Vaggelis and Schwerin, Malte and Bagdanov, Andrew D. and Caccia, Lucas and Carta, Antonio and Charlin, Laurent and Hammer, Barbara and Hayes, Tyler L. and Hess, Timm and Kanan, Christopher and others},
  booktitle = {International Conference on Machine Learning (Position Paper Track)},
  note      = {arXiv:2603.01761},
  year      = {2026}
}

@article{brown2020language,
  title={Language models are few-shot learners},
  author={Brown, Tom and Mann, Benjamin and Ryder, Nick and Subbiah, Melanie and Kaplan, Jared D and Dhariwal, Prafulla and Neelakantan, Arvind and Shyam, Pranav and Sastry, Girish and Askell, Amanda and others},
  journal={Advances in neural information processing systems},
  volume={33},
  pages={1877--1901},
  year={2020}
}

@article{singhal2023large,
  title={Large language models encode clinical knowledge},
  author={Singhal, Karan and Azizi, Shekoofeh and Tu, Tao and Mahdavi, S Sara and Wei, Jason and Chung, Hyung Won and Scales, Nathan and Tanwani, Ajay and Cole-Lewis, Heather and Pfohl, Stephen and others},
  journal={Nature},
  volume={620},
  number={7972},
  pages={172--180},
  year={2023},
  publisher={Nature Publishing Group UK London}
}

@article{ram2023context,
  title={In-context retrieval-augmented language models},
  author={Ram, Ori and Levine, Yoav and Dalmedigos, Itay and Muhlgay, Dor and Shashua, Amnon and Leyton-Brown, Kevin and Shoham, Yoav},
  journal={Transactions of the Association for Computational Linguistics},
  volume={11},
  pages={1316--1331},
  year={2023}
}

@article{agarwal2024many,
  title={Many-shot in-context learning},
  author={Agarwal, Rishabh and Singh, Avi and Zhang, Lei and Bohnet, Bernd and Rosias, Luis and Chan, Stephanie and Zhang, Biao and Anand, Ankesh and Abbas, Zaheer and Nova, Azade and others},
  journal={Advances in Neural Information Processing Systems},
  volume={37},
  pages={76930--76966},
  year={2024}
}

@article{vaswani2017attention,
  title={Attention is all you need},
  author={Vaswani, Ashish and Shazeer, Noam and Parmar, Niki and Uszkoreit, Jakob and Jones, Llion and Gomez, Aidan N and Kaiser, {\L}ukasz and Polosukhin, Illia},
  journal={Advances in neural information processing systems},
  volume={30},
  year={2017}
}

@inproceedings{peng2024yarn,
  title={Yarn: Efficient context window extension of large language models},
  author={Peng, Bowen and Quesnelle, Jeffrey and Fan, Honglu and Shippole, Enrico},
  booktitle={International Conference on Learning Representations},
  volume={2024},
  pages={31932--31951},
  year={2024}
}

@article{press2021train,
  title={Train short, test long: Attention with linear biases enables input length extrapolation},
  author={Press, Ofir and Smith, Noah A and Lewis, Mike},
  journal={arXiv preprint arXiv:2108.12409},
  year={2021}
}

@article{liu2024lost,
  title={Lost in the middle: How language models use long contexts},
  author={Liu, Nelson F and Lin, Kevin and Hewitt, John and Paranjape, Ashwin and Bevilacqua, Michele and Petroni, Fabio and Liang, Percy},
  journal={Transactions of the association for computational linguistics},
  volume={12},
  pages={157--173},
  year={2024}
}

@article{hsieh2024ruler,
  title={RULER: What's the real context size of your long-context language models?},
  author={Hsieh, Cheng-Ping and Sun, Simeng and Kriman, Samuel and Acharya, Shantanu and Rekesh, Dima and Jia, Fei and Zhang, Yang and Ginsburg, Boris},
  journal={arXiv preprint arXiv:2404.06654},
  year={2024}
}

@inproceedings{lester2021power,
  title={The power of scale for parameter-efficient prompt tuning},
  author={Lester, Brian and Al-Rfou, Rami and Constant, Noah},
  booktitle={Proceedings of the 2021 conference on empirical methods in natural language processing},
  pages={3045--3059},
  year={2021}
}

@inproceedings{li2021prefix,
  title={Prefix-tuning: Optimizing continuous prompts for generation},
  author={Li, Xiang Lisa and Liang, Percy},
  booktitle={Proceedings of the 59th annual meeting of the association for computational linguistics and the 11th international joint conference on natural language processing (volume 1: Long papers)},
  pages={4582--4597},
  year={2021}
}

@article{pope2023efficiently,
  title={Efficiently scaling transformer inference},
  author={Pope, Reiner and Douglas, Sholto and Chowdhery, Aakanksha and Devlin, Jacob and Bradbury, James and Heek, Jonathan and Xiao, Kefan and Agrawal, Shivani and Dean, Jeff},
  journal={Proceedings of machine learning and systems},
  volume={5},
  pages={606--624},
  year={2023}
}

@article{zhang2023h2o,
  title={H2o: Heavy-hitter oracle for efficient generative inference of large language models},
  author={Zhang, Zhenyu and Sheng, Ying and Zhou, Tianyi and Chen, Tianlong and Zheng, Lianmin and Cai, Ruisi and Song, Zhao and Tian, Yuandong and R{\'e}, Christopher and Barrett, Clark and others},
  journal={Advances in neural information processing systems},
  volume={36},
  pages={34661--34710},
  year={2023}
}

@inproceedings{ge2024model,
  title={Model tells you what to discard: Adaptive kv cache compression for llms},
  author={Ge, Suyu and Zhang, Yunan and Liu, Liyuan and Zhang, Minjia and Han, Jiawei and Gao, Jianfeng},
  booktitle={International Conference on Learning Representations},
  volume={2024},
  pages={22975--22988},
  year={2024}
}

@article{li2024snapkv,
  title={Snapkv: Llm knows what you are looking for before generation},
  author={Li, Yuhong and Huang, Yingbing and Yang, Bowen and Venkitesh, Bharat and Locatelli, Acyr and Ye, Hanchen and Cai, Tianle and Lewis, Patrick and Chen, Deming},
  journal={Advances in Neural Information Processing Systems},
  volume={37},
  pages={22947--22970},
  year={2024}
}

@article{snell2022learning,
  title={Learning by distilling context},
  author={Snell, Charlie and Klein, Dan and Zhong, Ruiqi},
  journal={arXiv preprint arXiv:2209.15189},
  year={2022}
}

@article{Qiu2025GatedAF,
  title={Gated Attention for Large Language Models: Non-linearity, Sparsity, and Attention-Sink-Free},
  author={Zihan Qiu and Zekun Wang and Bo Zheng and Zeyu Huang and Kaiyue Wen and Songlin Yang and Rui Men and Le Yu and Fei Huang and Suo-Zhi Huang and Dayiheng Liu and Jingren Zhou and Jun-Yang Lin},
  journal={ArXiv},
  year={2025},
  volume={abs/2505.06708},
  url={https://api.semanticscholar.org/CorpusID:278502424}
}

@inproceedings{maharana2024locomo,
  title     = {Evaluating Very Long-Term Conversational Memory of {LLM} Agents},
  author    = {Maharana, Adyasha and Lee, Dong-Ho and Tulyakov, Sergey and Bansal, Mohit and Barbieri, Francesco and Fang, Yuwei},
  booktitle = {Proceedings of the 62nd Annual Meeting of the Association for Computational Linguistics (ACL)},
  year      = {2024}
}

@article{kocisky2018narrativeqa,
  title   = {The {NarrativeQA} Reading Comprehension Challenge},
  author  = {Ko{\v{c}}isk{\'y}, Tom{\'a}{\v{s}} and Schwarz, Jonathan and Blunsom, Phil and Dyer, Chris and Hermann, Karl Moritz and Melis, G{\'a}bor and Grefenstette, Edward},
  journal = {Transactions of the Association for Computational Linguistics},
  volume  = {6},
  pages   = {317--328},
  year    = {2018}
}

@article{adams2024longhealth,
  title={LongHealth: A Question Answering Benchmark with Long Clinical Documents},
  author={Adams, Lisa and Busch, Felix and Han, Tianyu and Excoffier, Jean-Baptiste and Ortala, Matthieu and L{\"o}ser, Alexander and Aerts, Hugo JWL and Kather, Jakob Nikolas and Truhn, Daniel and Bressem, Keno},
  journal={arXiv preprint arXiv:2401.14490},
  year={2024}
}

@article{chhikara2025mem0,
  title   = {{Mem0}: Building Production-Ready {AI} Agents with Scalable Long-Term Memory},
  author  = {Chhikara, Prateek and Khant, Dev and Aryan, Saket and Singh, Taranjeet and Yadav, Deshraj},
  journal = {arXiv preprint arXiv:2504.19413},
  year    = {2025}
}

@article{yan2025memoryr1,
  title   = {{Memory-R1}: Enhancing Large Language Model Agents to Manage and Utilize Memories via Reinforcement Learning},
  author  = {Yan, Sikuan and Yang, Xiufeng and Huang, Zuchao and Nie, Ercong and Ding, Zifeng and Li, Zonggen and Ma, Xiaowen and Bi, Jinhe and Kersting, Kristian and Pan, Jeff Z. and Sch{\"u}tze, Hinrich and Tresp, Volker and Ma, Yunpu},
  journal = {arXiv preprint arXiv:2508.19828},
  year    = {2025}
}

@inproceedings{mu2023gist,
  title     = {Learning to Compress Prompts with Gist Tokens},
  author    = {Mu, Jesse and Li, Xiang and Goodman, Noah},
  booktitle = {Advances in Neural Information Processing Systems},
  volume    = {36},
  pages     = {19327--19352},
  year      = {2023}
}

@inproceedings{ge2024icae,
  title     = {In-context Autoencoder for Context Compression in a Large Language Model},
  author    = {Ge, Tao and Hu, Jing and Wang, Lei and Wang, Xun and Chen, Si-Qing and Wei, Furu},
  booktitle = {International Conference on Learning Representations},
  year      = {2024},
  url       = {https://openreview.net/forum?id=uREj4ZuGJE}
}

@inproceedings{li2025500x,
  title     = {500x{C}ompressor: Generalized Prompt Compression for Large Language Models},
  author    = {Li, Zongqian and Su, Yixuan and Collier, Nigel},
  booktitle = {Proceedings of the 63rd Annual Meeting of the Association for Computational Linguistics (Volume 1: Long Papers)},
  pages     = {25081--25091},
  year      = {2025},
  address   = {Vienna, Austria},
  publisher = {Association for Computational Linguistics},
  doi       = {10.18653/v1/2025.acl-long.1219},
  url       = {https://aclanthology.org/2025.acl-long.1219/}
}

@inproceedings{yang2025gated,
  title     = {Gated Delta Networks: Improving {Mamba2} with Delta Rule},
  author    = {Yang, Songlin and Kautz, Jan and Hatamizadeh, Ali},
  booktitle = {International Conference on Learning Representations},
  year      = {2025}
}

@inproceedings{rajpurkar2016squad,
  title     = {{SQuAD}: 100,000+ Questions for Machine Comprehension of Text},
  author    = {Rajpurkar, Pranav and Zhang, Jian and Lopyrev, Konstantin and Liang, Percy},
  booktitle = {Proceedings of the 2016 Conference on Empirical Methods in Natural Language Processing},
  pages     = {2383--2392},
  year      = {2016}
}

@inproceedings{rajpurkar2018squad2,
  title     = {Know What You Don't Know: Unanswerable Questions for {SQuAD}},
  author    = {Rajpurkar, Pranav and Jia, Robin and Liang, Percy},
  booktitle = {Proceedings of the 56th Annual Meeting of the Association for Computational Linguistics (Volume 2: Short Papers)},
  pages     = {784--789},
  year      = {2018}
}

@article{reddy2019coqa,
  title   = {{CoQA}: A Conversational Question Answering Challenge},
  author  = {Reddy, Siva and Chen, Danqi and Manning, Christopher D.},
  journal = {Transactions of the Association for Computational Linguistics},
  volume  = {7},
  pages   = {249--266},
  year    = {2019}
}

@inproceedings{yang2019friendsqa,
  title     = {{FriendsQA}: Open-Domain Question Answering on {TV} Show Transcripts},
  author    = {Yang, Zhengzhe and Choi, Jinho D.},
  booktitle = {Proceedings of the 20th Annual SIGdial Meeting on Discourse and Dialogue},
  pages     = {188--197},
  year      = {2019}
}

@inproceedings{chen2021timeqa,
  title     = {A Dataset for Answering Time-Sensitive Questions},
  author    = {Chen, Wenhu and Wang, Xinyi and Wang, William Yang},
  booktitle = {Advances in Neural Information Processing Systems Datasets and Benchmarks Track},
  year      = {2021}
}

@article{nguyen2016msmarco,
  title   = {{MS MARCO}: A Human Generated {MA}chine Reading {CO}mprehension Dataset},
  author  = {Nguyen, Tri and Rosenberg, Mir and Song, Xia and Gao, Jianfeng and Tiwary, Saurabh and Majumder, Rangan and Deng, Li},
  journal = {arXiv preprint arXiv:1611.09268},
  year    = {2016}
}

@inproceedings{yang2018hotpotqa,
  title     = {{HotpotQA}: A Dataset for Diverse, Explainable Multi-hop Question Answering},
  author    = {Yang, Zhilin and Qi, Peng and Zhang, Saizheng and Bengio, Yoshua and Cohen, William W. and Salakhutdinov, Ruslan and Manning, Christopher D.},
  booktitle = {Proceedings of the 2018 Conference on Empirical Methods in Natural Language Processing},
  pages     = {2369--2380},
  year      = {2018}
}

@inproceedings{pang2022quality,
  title     = {{QuALITY}: Question Answering with Long Input Texts, Yes!},
  author    = {Pang, Richard Yuanzhe and Parrish, Alicia and Joshi, Nitish and Nangia, Nikita and Phang, Jason and Chen, Angelica and Padmakumar, Vishakh and Ma, Johnny and Thompson, Jana and He, He and Bowman, Samuel R.},
  booktitle = {Proceedings of the 2022 Conference of the North American Chapter of the Association for Computational Linguistics: Human Language Technologies},
  pages     = {5336--5358},
  year      = {2022}
}

@inproceedings{wu2025longmemeval,
  title     = {{LongMemEval}: Benchmarking Chat Assistants on Long-Term Interactive Memory},
  author    = {Wu, Di and Wang, Hongwei and Yu, Wenhao and Zhang, Yuwei and Chang, Kai-Wei and Yu, Dong},
  booktitle = {International Conference on Learning Representations},
  year      = {2025}
}

@article{sun2019dream,
  title   = {{DREAM}: A Challenge Data Set and Models for Dialogue-Based Reading Comprehension},
  author  = {Sun, Kai and Yu, Dian and Chen, Jianshu and Yu, Dong and Choi, Yejin and Cardie, Claire},
  journal = {Transactions of the Association for Computational Linguistics},
  volume  = {7},
  pages   = {217--231},
  year    = {2019}
}

@inproceedings{wu2022qaconv,
  title     = {{QAConv}: Question Answering on Informative Conversations},
  author    = {Wu, Chien-Sheng and Madotto, Andrea and Liu, Wenhao and Fung, Pascale and Xiong, Caiming},
  booktitle = {Proceedings of the 60th Annual Meeting of the Association for Computational Linguistics (Volume 1: Long Papers)},
  pages     = {5389--5411},
  year      = {2022}
}

@inproceedings{chevalier2023autocompressors,
    title = "Adapting Language Models to Compress Contexts",
    author = "Chevalier, Alexis and Wettig, Alexander and Ajith, Anirudh and Chen, Danqi",
    editor = "Bouamor, Houda and Pino, Juan and Bali, Kalika",
    booktitle = "Proceedings of the 2023 Conference on Empirical Methods in Natural Language Processing",
    month = dec, year = "2023", address = "Singapore",
    publisher = "Association for Computational Linguistics",
    url = "https://aclanthology.org/2023.emnlp-main.232/",
    doi = "10.18653/v1/2023.emnlp-main.232",
    pages = "3829--3846"
}

@inproceedings{jiang2023llmlingua,
    title = "{LLML}ingua: Compressing Prompts for Accelerated Inference of Large Language Models",
    author = "Jiang, Huiqiang and Wu, Qianhui and Lin, Chin-Yew and Yang, Yuqing and Qiu, Lili",
    editor = "Bouamor, Houda and Pino, Juan and Bali, Kalika",
    booktitle = "Proceedings of the 2023 Conference on Empirical Methods in Natural Language Processing",
    month = dec, year = "2023", address = "Singapore",
    publisher = "Association for Computational Linguistics",
    url = "https://aclanthology.org/2023.emnlp-main.825/",
    doi = "10.18653/v1/2023.emnlp-main.825",
    pages = "13358--13376"
}

@inproceedings{jiang2024longllmlingua,
    title = "{L}ong{LLML}ingua: Accelerating and Enhancing {LLM}s in Long Context Scenarios via Prompt Compression",
    author = "Jiang, Huiqiang and Wu, Qianhui and Luo, Xufang and Li, Dongsheng and Lin, Chin-Yew and Yang, Yuqing and Qiu, Lili",
    editor = "Ku, Lun-Wei and Martins, Andre and Srikumar, Vivek",
    booktitle = "Proceedings of the 62nd Annual Meeting of the {A}ssociation for {C}omputational {L}inguistics (Volume 1: Long Papers)",
    month = aug, year = "2024", address = "Bangkok, Thailand",
    publisher = "Association for Computational Linguistics",
    url = "https://aclanthology.org/2024.acl-long.91/",
    doi = "10.18653/v1/2024.acl-long.91",
    pages = "1658--1677"
}

@inproceedings{vu2022spot,
    title = "{SP}o{T}: Better Frozen Model Adaptation through Soft Prompt Transfer",
    author = "Vu, Tu and Lester, Brian and Constant, Noah and Al-Rfou{'}, Rami and Cer, Daniel",
    editor = "Muresan, Smaranda and Nakov, Preslav and Villavicencio, Aline",
    booktitle = "Proceedings of the 60th Annual Meeting of the {A}ssociation for {C}omputational {L}inguistics (Volume 1: Long Papers)",
    month = may, year = "2022", address = "Dublin, Ireland",
    publisher = "Association for Computational Linguistics",
    url = "https://aclanthology.org/2022.acl-long.346/",
    doi = "10.18653/v1/2022.acl-long.346",
    pages = "5039--5059"
}

@inproceedings{asai2022attempt,
    title = "{ATTEMPT}: Parameter-Efficient Multi-task Tuning via Attentional Mixtures of Soft Prompts",
    author = "Asai, Akari and Salehi, Mohammadreza and Peters, Matthew and Hajishirzi, Hannaneh",
    editor = "Goldberg, Yoav and Kozareva, Zornitsa and Zhang, Yue",
    booktitle = "Proceedings of the 2022 Conference on Empirical Methods in Natural Language Processing",
    month = dec, year = "2022", address = "Abu Dhabi, United Arab Emirates",
    publisher = "Association for Computational Linguistics",
    url = "https://aclanthology.org/2022.emnlp-main.446/",
    doi = "10.18653/v1/2022.emnlp-main.446",
    pages = "6655--6672"
}

@inproceedings{ovadia2024finetuning,
    title = "Fine-Tuning or Retrieval? Comparing Knowledge Injection in {LLM}s",
    author = "Ovadia, Oded and Brief, Menachem and Mishaeli, Moshik and Elisha, Oren",
    editor = "Al-Onaizan, Yaser and Bansal, Mohit and Chen, Yun-Nung",
    booktitle = "Proceedings of the 2024 Conference on Empirical Methods in Natural Language Processing",
    month = nov, year = "2024", address = "Miami, Florida, USA",
    publisher = "Association for Computational Linguistics",
    url = "https://aclanthology.org/2024.emnlp-main.15/",
    doi = "10.18653/v1/2024.emnlp-main.15",
    pages = "237--250"
}

@inproceedings{jiang2024instruction,
    title = "Instruction-tuned Language Models are Better Knowledge Learners",
    author = "Jiang, Zhengbao and Sun, Zhiqing and Shi, Weijia and Rodriguez, Pedro and Zhou, Chunting and Neubig, Graham and Lin, Xi Victoria and Yih, Wen-tau and Iyer, Srinivasan",
    editor = "Ku, Lun-Wei and Martins, Andre and Srikumar, Vivek",
    booktitle = "Proceedings of the 62nd Annual Meeting of the {A}ssociation for {C}omputational {L}inguistics (Volume 1: Long Papers)",
    month = aug, year = "2024", address = "Bangkok, Thailand",
    publisher = "Association for Computational Linguistics",
    url = "https://aclanthology.org/2024.acl-long.296/",
    doi = "10.18653/v1/2024.acl-long.296",
    pages = "5421--5434"
}

@inproceedings{ratner2023parallel,
    title = "Parallel Context Windows for Large Language Models",
    author = "Ratner, Nir and Levine, Yoav and Belinkov, Yonatan and Ram, Ori and Magar, Inbal and Abend, Omri and Karpas, Ehud and Shashua, Amnon and Leyton-Brown, Kevin and Shoham, Yoav",
    editor = "Rogers, Anna and Boyd-Graber, Jordan and Okazaki, Naoaki",
    booktitle = "Proceedings of the 61st Annual Meeting of the {A}ssociation for {C}omputational {L}inguistics (Volume 1: Long Papers)",
    month = jul, year = "2023", address = "Toronto, Canada",
    publisher = "Association for Computational Linguistics",
    url = "https://aclanthology.org/2023.acl-long.352/",
    doi = "10.18653/v1/2023.acl-long.352",
    pages = "6383--6402"
}

@inproceedings{cheng2024xrag,
  title={{xRAG}: Extreme Context Compression for Retrieval-augmented Generation with One Token},
  author={Cheng, Xin and Wang, Xun and Zhang, Xingxing and Ge, Tao and Chen, Si-Qing and Wei, Furu and Zhang, Huishuai and Zhao, Dongyan},
  booktitle={Advances in Neural Information Processing Systems}, year={2024}}

@inproceedings{xu2024recomp,
  title={{RECOMP}: Improving Retrieval-Augmented {LMs} with Context Compression and Selective Augmentation},
  author={Xu, Fangyuan and Shi, Weijia and Choi, Eunsol},
  booktitle={International Conference on Learning Representations}, year={2024}}

@inproceedings{huang2024lorahub,
  title={{LoraHub}: Efficient Cross-Task Generalization via Dynamic {LoRA} Composition},
  author={Huang, Chengsong and Liu, Qian and Lin, Bill Yuchen and Pang, Tianyu and Du, Chao and Lin, Min},
  booktitle={Conference on Language Modeling}, year={2024}}

@inproceedings{xiao2024streamingllm,
  title={Efficient Streaming Language Models with Attention Sinks},
  author={Xiao, Guangxuan and Tian, Yuandong and Chen, Beidi and Han, Song and Lewis, Mike},
  booktitle={International Conference on Learning Representations}, year={2024}}

@article{askell2021general,
  title={A General Language Assistant as a Laboratory for Alignment},
  author={Askell, Amanda and Bai, Yuntao and Chen, Anna and Drain, Dawn and Ganguli, Deep and Henighan, Tom and Jones, Andy and Joseph, Nicholas and Mann, Ben and DasSarma, Nova and others},
  journal={arXiv preprint arXiv:2112.00861}, year={2021}}

@inproceedings{yang2025synthetic,
  title={Synthetic Continued Pretraining},
  author={Yang, Zitong and Band, Neil and Li, Shuangping and Cand{\`e}s, Emmanuel and Hashimoto, Tatsunori},
  booktitle={International Conference on Learning Representations}, year={2025}}

@inproceedings{caccia2025knowledge,
  title={Training Plug-n-Play Knowledge Modules with Deep Context Distillation},
  author={Caccia, Lucas and Ansell, Alan and Ponti, Edoardo and Vuli{\'c}, Ivan and Sordoni, Alessandro},
  booktitle={ICLR 2025 Workshop on Modularity for Collaborative, Decentralized, and Continual Deep Learning}, year={2025}}

@inproceedings{charakorn2025texttolora,
  title={Text-to-{LoRA}: Instant Transformer Adaption},
  author={Charakorn, Rujikorn and Cetin, Edoardo and Tang, Yujin and Lange, Robert Tjarko},
  booktitle={Proceedings of the 42nd International Conference on Machine Learning}, series={PMLR}, volume={267}, year={2025}}

@inproceedings{gim2024promptcache,
  title={Prompt Cache: Modular Attention Reuse for Low-Latency Inference},
  author={Gim, In and Chen, Guojun and Lee, Seung-seob and Sarda, Nikhil and Khandelwal, Anurag and Zhong, Lin},
  booktitle={Proceedings of Machine Learning and Systems}, year={2024}}

@inproceedings{yao2025cacheblend,
  title={{CacheBlend}: Fast Large Language Model Serving for {RAG} with Cached Knowledge Fusion},
  author={Yao, Jiayi and Li, Hanchen and Liu, Yuhan and Ray, Siddhant and Cheng, Yihua and Zhang, Qizheng and Du, Kuntai and Lu, Shan and Jiang, Junchen},
  booktitle={Proceedings of the Twentieth European Conference on Computer Systems (EuroSys)}, year={2025}}

@inproceedings{ma2025blockattention,
  title={Block-Attention for Efficient Prefilling},
  author={Ma, Dongyang and Wang, Yan and Lan, Tian},
  booktitle={International Conference on Learning Representations}, year={2025}}

@inproceedings{wu2022memorizing,
  title={Memorizing Transformers},
  author={Wu, Yuhuai and Rabe, Markus N. and Hutchins, DeLesley and Szegedy, Christian},
  booktitle={International Conference on Learning Representations}, year={2022}}

@inproceedings{bulatov2022recurrent,
  title={Recurrent Memory Transformer},
  author={Bulatov, Aydar and Kuratov, Yury and Burtsev, Mikhail},
  booktitle={Advances in Neural Information Processing Systems}, year={2022}}

@inproceedings{wang2023augmenting,
  title={Augmenting Language Models with Long-Term Memory},
  author={Wang, Weizhi and Dong, Li and Cheng, Hao and Liu, Xiaodong and Yan, Xifeng and Gao, Jianfeng and Wei, Furu},
  booktitle={Advances in Neural Information Processing Systems}, year={2023}}

@inproceedings{zhong2024memorybank,
  title={{MemoryBank}: Enhancing Large Language Models with Long-Term Memory},
  author={Zhong, Wanjun and Guo, Lianghong and Gao, Qiqi and Ye, He and Wang, Yanlin},
  booktitle={Proceedings of the AAAI Conference on Artificial Intelligence}, volume={38}, year={2024}}

@article{packer2023memgpt,
  title={{MemGPT}: Towards {LLMs} as Operating Systems},
  author={Packer, Charles and Fang, Vivian and Patil, Shishir G. and Lin, Kevin and Wooders, Sarah and Gonzalez, Joseph E.},
  journal={arXiv preprint arXiv:2310.08560}, year={2023}}

@inproceedings{xu2025amem,
  title={{A-Mem}: Agentic Memory for {LLM} Agents},
  author={Xu, Wujiang and Liang, Zujie and Mei, Kai and Gao, Hang and Tan, Juntao and Zhang, Yongfeng},
  booktitle={Advances in Neural Information Processing Systems}, year={2025}}

@inproceedings{mathew2021docvqa,
  title={Docvqa: A dataset for vqa on document images},
  author={Mathew, Minesh and Karatzas, Dimosthenis and Jawahar, CV},
  booktitle={2021 IEEE Winter Conference on Applications of Computer Vision (WACV)},
  pages={2199--2208},
  year={2021},
  organization={IEEE}
}

@inproceedings{liu2026mixkv,
  title     = {Mixing Importance with Diversity: Joint Optimization for {KV} Cache Compression in Large Vision-Language Models},
  author    = {Liu, Xuyang and Gui, Xiyan and Zhang, Yuchao and Zhang, Linfeng},
  booktitle = {International Conference on Learning Representations},
  year      = {2026}
}

@inproceedings{yang2025visionzip,
  title     = {{VisionZip}: Longer is Better but Not Necessary in Vision Language Models},
  author    = {Yang, Senqiao and Chen, Yukang and Tian, Zhuotao and Wang, Chengyao and Li, Jingyao and Yu, Bei and Jia, Jiaya},
  booktitle = {Proceedings of the IEEE/CVF Conference on Computer Vision and Pattern Recognition},
  year      = {2025}
}

@article{zhang2026vscan,
  title   = {{VScan}: Rethinking Visual Token Reduction for Efficient Large Vision-Language Models},
  author  = {Zhang, Ce and Ma, Kaixin and Fang, Tianqing and Yu, Wenhao and Zhang, Hongming and Zhang, Zhisong and Mi, Haitao and Yu, Dong},
  journal = {Transactions on Machine Learning Research},
  year    = {2026}
}

@article{ling2026gots,
  title   = {{GOTS}: Greedy Orthogonal Token Selection for High-Resolution Vision-Language Models},
  author  = {Ling, Jun and Huang, Tao and Liu, Junzhuo and Tang, Bowen and Wang, Peng},
  journal = {arXiv preprint arXiv:2607.23913},
  year    = {2026}
}

@inproceedings{wan2024lookm,
  title     = {{LOOK-M}: Look-Once Optimization in {KV} Cache for Efficient Multimodal Long-Context Inference},
  author    = {Wan, Zhongwei and Wu, Ziang and Liu, Che and Huang, Jinfa and Zhu, Zhihong and Jin, Peng and Wang, Longyue and Yuan, Li},
  booktitle = {Findings of the Association for Computational Linguistics: EMNLP 2024},
  pages     = {4065--4078},
  year      = {2024}
}

@article{tu2024vlcache,
  title   = {{VL-Cache}: Sparsity and Modality-Aware {KV} Cache Compression for Vision-Language Model Inference Acceleration},
  author  = {Tu, Dezhan and Vashchilenko, Danylo and Lu, Yuzhe and Xu, Panpan},
  journal = {arXiv preprint arXiv:2410.23317},
  year    = {2024}
}

@inproceedings{chen2024fastv,
  title     = {An Image is Worth 1/2 Tokens After Layer 2: Plug-and-Play Inference Acceleration for Large Vision-Language Models},
  author    = {Chen, Liang and Zhao, Haozhe and Liu, Tianyu and Bai, Shuai and Lin, Junyang and Zhou, Chang and Chang, Baobao},
  booktitle = {European Conference on Computer Vision},
  year      = {2024}
}

@inproceedings{xing2025pyramiddrop,
  title     = {{PyramidDrop}: Accelerating Your Large Vision-Language Models via Pyramid Visual Redundancy Reduction},
  author    = {Xing, Long and Huang, Qidong and Dong, Xiaoyi and Lu, Jiajie and Zhang, Pan and Zang, Yuhang and Cao, Yuhang and He, Conghui and Wang, Jiaqi and Wu, Feng and Lin, Dahua},
  booktitle = {Proceedings of the IEEE/CVF Conference on Computer Vision and Pattern Recognition},
  year      = {2025}
}

@inproceedings{zhang2025sparsevlm,
  title     = {{SparseVLM}: Visual Token Sparsification for Efficient Vision-Language Model Inference},
  author    = {Zhang, Yuan and Fan, Chun-Kai and Ma, Junpeng and Zheng, Wenzhao and Huang, Tao and Cheng, Kuan and Gudovskiy, Denis and Okuno, Tomoyuki and Nakata, Yohei and Keutzer, Kurt and Zhang, Shanghang},
  booktitle = {International Conference on Machine Learning},
  year      = {2025}
}

@inproceedings{shang2025prumerge,
  title     = {{LLaVA-PruMerge}: Adaptive Token Reduction for Efficient Large Multimodal Models},
  author    = {Shang, Yuzhang and Cai, Mu and Xu, Bingxin and Lee, Yong Jae and Yan, Yan},
  booktitle = {Proceedings of the IEEE/CVF International Conference on Computer Vision},
  pages     = {22857--22867},
  year      = {2025}
}

@inproceedings{alvar2025divprune,
  title     = {{DivPrune}: Diversity-based Visual Token Pruning for Large Multimodal Models},
  author    = {Alvar, Saeed Ranjbar and Singh, Gursimran and Akbari, Mohammad and Zhang, Yong},
  booktitle = {Proceedings of the IEEE/CVF Conference on Computer Vision and Pattern Recognition},
  year      = {2025}
}

@inproceedings{ye2025vocollama,
  title     = {{VoCo-LLaMA}: Towards Vision Compression with Large Language Models},
  author    = {Ye, Xubing and Gan, Yukang and Huang, Xiaoke and Ge, Yixiao and Tang, Yansong},
  booktitle = {Proceedings of the IEEE/CVF Conference on Computer Vision and Pattern Recognition},
  year      = {2025}
}

@inproceedings{hu2025docowl2,
  title     = {{mPLUG-DocOwl2}: High-resolution Compressing for {OCR}-free Multi-page Document Understanding},
  author    = {Hu, Anwen and Xu, Haiyang and Zhang, Liang and Ye, Jiabo and Yan, Ming and Zhang, Ji and Jin, Qin and Huang, Fei and Zhou, Jingren},
  booktitle = {Proceedings of the 63rd Annual Meeting of the Association for Computational Linguistics (Volume 1: Long Papers)},
  pages     = {5817--5834},
  year      = {2025}
}

@inproceedings{faysse2025colpali,
  title     = {{ColPali}: Efficient Document Retrieval with Vision Language Models},
  author    = {Faysse, Manuel and Sibille, Hugues and Wu, Tony and Omrani, Bilel and Viaud, Gautier and Hudelot, C{\'e}line and Colombo, Pierre},
  booktitle = {International Conference on Learning Representations},
  year      = {2025}
}

@inproceedings{ma2024mmlongbenchdoc,
  title     = {{MMLongBench-Doc}: Benchmarking Long-context Document Understanding with Visualizations},
  author    = {Ma, Yubo and Zang, Yuhang and Chen, Liangyu and Chen, Meiqi and Jiao, Yizhu and Li, Xinze and Lu, Xinyuan and Liu, Ziyu and Ma, Yan and Dong, Xiaoyi and Zhang, Pan and Pan, Liangming and Jiang, Yu-Gang and Wang, Jiaqi and Cao, Yixin and Sun, Aixin},
  booktitle = {Advances in Neural Information Processing Systems (NeurIPS), Datasets and Benchmarks Track},
  volume    = {37},
  year      = {2024}
}

@inproceedings{deng2025longdocurl,
  title     = {{LongDocURL}: a Comprehensive Multimodal Long Document Benchmark Integrating Understanding, Reasoning, and Locating},
  author    = {Deng, Chao and Yuan, Jiale and Bu, Pi and Wang, Peijie and Li, Zhong-Zhi and Xu, Jian and Li, Xiao-Hui and Gao, Yuan and Song, Jun and Zheng, Bo and Liu, Cheng-Lin},
  booktitle = {Proceedings of the 63rd Annual Meeting of the Association for Computational Linguistics (Volume 1: Long Papers)},
  pages     = {1135--1159},
  address   = {Vienna, Austria},
  publisher = {Association for Computational Linguistics},
  year      = {2025},
  doi       = {10.18653/v1/2025.acl-long.57}
}

@article{wang2025internvl35,
  title   = {{InternVL3.5}: Advancing Open-Source Multimodal Models in Versatility, Reasoning, and Efficiency},
  author  = {Wang, Weiyun and others},
  journal = {arXiv preprint arXiv:2508.18265},
  year    = {2025}
}

@article{wang2024mineru,
  title   = {{MinerU}: An Open-Source Solution for Precise Document Content Extraction},
  author  = {Wang, Bin and Xu, Chao and Zhao, Xiaomeng and Ouyang, Linke and Wu, Fan and Zhao, Zhiyuan and Xu, Rui and Liu, Kaiwen and Qu, Yuan and Shang, Fukai and Zhang, Bo and Wei, Liqun and Sui, Zhihao and Li, Wei and Shi, Botian and Qiao, Yu and Lin, Dahua and He, Conghui},
  journal = {arXiv preprint arXiv:2409.18839},
  year    = {2024}
}

@inproceedings{biten2019scene,
  title     = {Scene Text Visual Question Answering},
  author    = {Biten, Ali Furkan and Tito, Rub{\`e}n and Mafla, Andr{\'e}s and G{\'o}mez, Lluis and Rusi{\~n}ol, Mar{\c{c}}al and Valveny, Ernest and Jawahar, C. V. and Karatzas, Dimosthenis},
  booktitle = {Proceedings of the IEEE/CVF International Conference on Computer Vision (ICCV)},
  year      = {2019}
}
}
\pagebreak
\appendix

\section*{Appendix Overview}

This appendix provides additional results, analyses and details supporting the main paper. We highlight the most important findings below.

\textbf{Higher-resolution compression on InternVL3.5-8B (App.~\ref{app:internvl}).}
The tile-based encoder and 32K-token context window of InternVL3.5-8B constrain full ICL to process each page at very low resolution. In contrast, the chunked self-study of \methodname{} enables higher-resolution processing, accommodating up to 12 tiles per page. As a result, \methodname{} \emph{surpasses full ICL} on MMLB-Doc by $17$--$27\%$ across all metrics using only 2K tokens (Table~\ref{tab:internvl}). These results demonstrate that compression can not only preserve but improve performance when context constraints prevent full ICL from processing inputs at sufficient resolution.

\textbf{\storecapital{} parameterization and the \adapter{} (App.~\ref{app:trained-memories}).}
We compare soft-prompt \store{}s with other trained memories, with and without the \adapter{}, showcasing its effect on final performance and analyzing the improved generalization soft prompts exhibit.

\textbf{Self-study data and the \adapter{} (App.~\ref{app:ablation-data}).}
We show that our question-free self-study provides a stronger foundation for the \adapter{} than the QA self-study of Cartridges, allowing the \adapter{} to substantially improve performance.

\textbf{Additional benchmark: LongDocURL (App.~\ref{app:longdocurl}).}
On 20 long LongDocURL documents with Qwen3.5-4B and Qwen3.5-9B, \methodname{} outperforms all baselines and retains $97$--$99\%$ of full-ICL accuracy, nearly matching full ICL on Qwen3.5-9B (Table~\ref{tab:longdocurl}).

We provide additional ablations, full metrics for the composition and self-study data efficiency experiments, qualitative examples, implementation and training details, benchmark and evaluation metric descriptions, and the prompts used for self-study and evaluation, among other supplementary material.

\section{Additional Training Details}
\label{app:training-details}
\subsection{Chunking}
\paragraph{Textual contexts.}
For both the \store{} and \adapter{} synthetic data we use randomly sampled continuous parts of the texts of various sizes. For the \store{}, chunks are large ($\mathcal{L} = \{2048, 4096, 6144\}$ tokens) while for the \adapter{}, chunks are smaller ($\mathcal{L} = \{1024, 2048, 3072, 4096\}$ tokens).
% , giving a more localized view so the generated question-answer pairs may focus on specific details.

\paragraph{Visual contexts.}
For MMLB-Doc, documents are sets of PDF pages represented as images, so each self-study chunk must be built from page images. The goal is to construct diverse, reasonably sized chunks that capture different aspects of the document.
For this purpose, we compared several chunking strategies on a subset of the 10 documents with the highest question counts among those shorter than 70 pages (137 questions in total), compressing each into a \store{} with a token budget set to one-tenth of the average document length (4.4k tokens) (Table~\ref{tab:visual-chunks}). Chunks of whole pages alone (1--3 consecutive pages) lose fine-grained detail and allow only a limited number of distinct page combinations, which alongside a fixed set of prompts, limits data variety. High-resolution crops alone (216\,DPI) lack the surrounding page context and the MLLM struggles to understand the content, resulting in many factually incorrect generations.
% Chunks of whole pages alone (1-3 consecutive pages) lose fine-grained detail and the amount of possible unique page combinations is limited, something that combined with fixed amount of prompts can lead to less data variety. High-resolution crops alone (216 \, DPI) lack the surrounding context, making the generated data unclear.
Combining pages alongside crops works best as it provides coherent contexts, variety and fine grained visual details. The latter is also showcased by the fact that crop resolution matters: 1-2 pages with crops at 216\, surpass both 1-2 and 1-3 pages with (144\,DPI) crops. Each crop is a rectangle at a random location on the page, covering a random 30--50\% of the page area, with an aspect ratio drawn between 1:2 and 2:1 so that tall, square and wide crops are equally likely. We therefore use 1-2 pages alongside a 216\,DPI crop of each page for the \store{} data. 

Unlike \store{} training, which benefits from diverse views of the document, \adapter{} training depends primarily on the quality of the generated question--answer pairs: a few well-posed pairs suffice, whereas noisy pairs can be actively harmful. With chunks consisting of 1--2 pages and a crop, question generation proved unreliable, with the MLLM frequently posing ambiguous or unanswerable questions and providing inconsistent answers. The \adapter{} trained on these data degraded performance. We therefore generate \adapter{} training data from chunks of 1--3 full pages, whose coherent page-level context yields better-posed questions with grounded answers. Training on these data consistently improves \adapter{} performance.

For the Cartridges~\cite{eyuboglu2026cartridges} baseline, which was originally proposed for text, its chunks were contiguous text spans of varying length. We adopt the most direct visual analogue of this chunking which is 1--3 consecutive pages.

% For the \adapter{} data and Cartridges baseline we instead use 1-3 full pages per chunk, as the clearer, page-level context produced clearer questions with more targeted answers and less hallucinations compared to the addition of crops.
%Especially for the \adapter{} training we noticed that clear and well-formed QA pairs play a significant role, as the more badly formed QA pairs formed from pages alongside crops combination resulted to the adapter harming the performance instead of helping it.

\begin{table}[t]
\caption{\textbf{Chunking options for visual question-free self-study.} Results of \methodname{} \underline{without an \adapter{}} on the 10 MMLongBench-Doc documents with fewer than 70 pages and the highest question counts (137 questions total), using 4.4k-token \stores{}.}
\centering
\small \setlength{\tabcolsep}{5pt}
\definecolor{oursbg}{RGB}{232,240,254}
\begin{tabular}{l ccc}
\toprule
Method & Acc. & F1 & Judge \\
\midrule
\textcolor{gray}{Full ICL} & \textcolor{gray}{0.524} & \textcolor{gray}{0.490} & \textcolor{gray}{0.577} \\
\midrule
\multicolumn{4}{l}{\methodname{} (w/o \adapter{}), chunks:} \\
\quad 1--3 pages                          & 0.421 & 0.414 & 0.453 \\
\quad Crop of 1--3 pages (216\,DPI)       & 0.320 & 0.300 & 0.372 \\
\quad 1--3 pages + 1 crop (144\,DPI)      & 0.465 & 0.435 & 0.504 \\
\quad 1--2 pages + 1 crop (144\,DPI)      & 0.463 & 0.411 & 0.474 \\
\rowcolor{oursbg} \quad 1--2 pages + 1 crop (216\,DPI) & \textbf{0.522} & \textbf{0.467} & \textbf{0.562} \\
\bottomrule
\end{tabular}
\label{tab:visual-chunks}
\end{table}
\subsection{Synthetic Data Generation}
\label{app:data-generation}

\paragraph{Generation lengths.}
\store{} data are capped at 1024 tokens. For the \adapter{}, questions are limited to 128 tokens and answers to 512 tokens. In addition, the question-generation prompt asks for questions of at most 30 words, which keeps questions from becoming overly detailed and reduces the chance of them leaking parts of the answer on the question text.

% \paragraph{Sampling.}
% For the \store{} question-free self study data, we sample $R = 4$ rollouts at temperature $0.6$ for every chunk-prompt pair for textual benchmarks and $R = 2$ rollouts on the visual benchmarks. We use less rollouts on visual contexts, as use a fixed amount of synthetic data and we want more diverse chunks to fully cover the larger visual contexts.
\paragraph{Sampling.}
For the \store{}'s question-free self-study data, we sample $R = 4$ rollouts per chunk--prompt pair on the textual benchmarks and $R = 2$ on the visual benchmarks, both at temperature $0.6$. Given a fixed budget of self-study data, fewer rollouts per pair allow us to cover more distinct chunks, providing broader coverage of the longer visual documents.
%to allow more parts of the larger documents to be focused on.

\paragraph{Distillation targets.}
Rather than storing the teacher's full next-token distribution, we keep, at every position, the most probable tokens until their cumulative probability reaches $0.99$, up to a maximum of 20 tokens.

\subsection{Optimization}
\label{app:optimization}

Both soft prompts are trained with a linear warmup followed by cosine decay to $0.1\times$ the peak learning rate. Table~\ref{tab:hyperparams} summarizes the hyperparameters.

\begin{table}[h]
\caption{Training hyperparameters for \store{}s and \adapter{}s. $^{\dagger}$$2\times10^{-2}$ for $d_S \leq 1024$.}
\centering
\small
\setlength{\tabcolsep}{5pt}
\begin{tabular}{lcc}
\toprule
 & \store{} & \adapter{} \\
\midrule
Training steps        & 2000 & 1000 \\
Batch size            & 64   & 128   \\
Peak LR               & $5\times10^{-3}$\textsuperscript{$\dagger$} & $5\times10^{-3}$ \\
Warmup steps          & 50   & 50   \\
Final LR              & $0.1\times$ peak & $0.1\times$ peak \\
\bottomrule
\end{tabular}
\label{tab:hyperparams}
\end{table}

% \paragraph{Learning rate for short \store{}s.}
% Short soft prompts benefit from a more aggressive schedule: for $d_S \in \{512, 1024\}$, a peak learning rate of $2\times10^{-2}$ outperformed $5\times10^{-3}$.

% \paragraph{Initialization.}
% For text bechmarks, \store{}s are initialized dings of the first $d_S$ tokens of its document following Cartridges. For MMLongBench-Doc we compared the first vision tokens init to a low resolution version of the document init, with the later performing better thus we kept it,
% On t The \adapter{} is initialized dings of the first $d_A$ tokens of a short text containing examples of context-based question answering. With $d_A = 32$, this covers little more than the text's header, so we expect the choice of initialization text to have little effect.

For the textual benchmarks, \store{}s are initialized with embeddings of the first $d_S$ tokens of their respective documents, following Cartridges. For MMLB-Doc, we compare three initialization strategies: the first $d_S$ visual tokens of the document, a low-resolution version of the document comprising $d_S$ tokens, and the $d_S$ tokens produced by GOTS~\cite{ling2026gots}. On the same 10-document subset used for the chunking ablation, both low-resolution and GOTS initialization outperform initialization with the first visual tokens on all three metrics, with GOTS performing only slightly worse than low-resolution initialization on the LLM Judge Score (Table~\ref{tab:visual-init}). Based on these results, we adopt low-resolution initialization for \methodname{} with the Qwen3.5 models. For models that do not support dynamic resolution and thus cannot replicate low-resolution initialization, we instead use GOTS initialization.
% The \adapter{} is initialized dings of the first $d_A$ tokens of a short text containing examples of context-based question answering. With $d_A = 32$, this covers little more than the text's header, so we expect the choice of initialization text to have little effect.

% Cartridges showed that initializing as text is a lot better than random initialization. Therefore the first 32 tokens of an arbirtrarily chosen document.With the exact words being 'Given the effect of initialization on the \store{} (Table~\ref{tab:visual-init}), the \adapter{} may also benefit from a better-chosen initialization, we leave this exploration to future work.
Following Cartridges~\cite{eyuboglu2026cartridges}, who found initialization from text tokens to be substantially better than random initialization, we initialize the \adapter{} with the embeddings of the first $d_A = 32$ tokens of an arbitrarily chosen text. Given the effect of initialization on the \store{} (Table~\ref{tab:visual-init}), a better-chosen initialization may further benefit the \adapter{}, we leave this to future work.

% The \adapter{} is initialized with the embeddings of the first $d_A$ tokens of a short text containing examples of context-based question answering. With $d_A = 32$, this covers little more than the text's header. Given the effect of initialization on the \store{} (Table~\ref{tab:visual-init}), the \adapter{} may also benefit from a better-chosen initialization, we leave this exploration to future work.

\begin{table}[t]
\caption{\textbf{\storecapital{} initialization on MMLongBench-Doc.} Results of \methodname{} \underline{without an \adapter{}} on the 10 MMLongBench-Doc documents under 70 pages with the most questions (137 questions), using 4.4k-token \stores{}.}
\centering
\small \setlength{\tabcolsep}{5pt}
\definecolor{oursbg}{RGB}{232,240,254}
\begin{tabular}{l ccc}
\toprule
Method & Acc. & F1 & Judge \\
\midrule
\textcolor{gray}{Full ICL (whole document)} & \textcolor{gray}{0.524} & \textcolor{gray}{0.490} & \textcolor{gray}{0.577} \\
\midrule
\multicolumn{4}{l}{\methodname{} (w/o \adapter{}), init:} \\
\quad First visual tokens            & 0.522 & 0.467 & 0.562 \\
\quad GOTS-selected visual tokens          & \textbf{0.545} & \textbf{0.520} & \underline{0.599} \\
\rowcolor{oursbg} \quad Low-resolution document & \textbf{0.545} & \textbf{0.520} & \textbf{0.606} \\
\bottomrule
\end{tabular}
\label{tab:visual-init}
\end{table}
% \paragraph{Qwen3.5.}
% For Qwen3.5 we disable thinking mode throughout: in data synthesis, in \store{} and \adapter{} training, and at evaluation.

\subsection{Proxy documents for adapter training}\label{app:proxy-docs}
The \adapter{} of each benchmark is trained on \store{}s of proxy documents that never appear in evaluation. We use five proxy documents per text benchmark and fifteen for MMLongBench-Doc, whose more heterogeneous documents call for a more varied training set.

\paragraph{NarrativeQA.} Five stories sampled from the training split, within the same 20k--30k token range as the evaluation stories.

\paragraph{LoCoMo.} The benchmark has no suitable training split, so we synthesize five multi-session conversations between two speakers in the style of LoCoMo with Claude Fable 5.1.

\paragraph{LongHealth.} The benchmark likewise lacks a training split, so we synthesize five patient records in the style of LongHealth with Claude Fable 5.1.

\paragraph{MMLongBench-Doc.} Fifteen documents not among the 30 evaluation documents, five sampled from each of the three length buckets (0--50k, 50--100k and 100--150k tokens). As there were only 4 more non-evaluated documents in the 100--150k token bucket we also sampled the next largest candidate at 161.5k tokens.

\paragraph{LongDocUrl.}  Six documents within the 100-150k token range not included in the twenty evaluated ones.

\section{Benchmark Details}
\label{app:datasets}
 
Table~\ref{tab:datasets} summarizes the four benchmarks used in our evaluation. We describe each one below.
 
% \begin{table}[h]
% \centering
% \small
% \setlength{\tabcolsep}{4pt}
% \begin{tabular}{lccc}
% \toprule
%  & LoCoMo & NarrativeQA & LongHealth \\
% \midrule
% Domain              & Dialogue & Stories & Clinical \\
% Documents           & 10 & 14 & 20 \\
% Avg.\ tokens        & 21{,}802 & 25{,}663 & 11{,}082 \\
% Token range         & 13.4k--25.4k & 20.5k--29.9k & 9.4k--12.3k \\
% Questions           & 1{,}540 & 422 & 400 \\
% Answer format       & Open & Open & MC + open \\
% \bottomrule
% \end{tabular}
% \caption{Statistics of the evaluation benchmarks. Token counts are measured with the {Llama-3.2-3B} tokenizer.}
% \label{tab:datasets}
% \end{table}
\begin{table}[h]
\caption{\textbf{Statistics of the evaluation benchmarks.} Answers are open-ended, plus multiple choice for LongHealth. MMLB-Doc: MMLongBench-Doc subset, 16--108 pages per document. Token counts use the Llama-3.2-3B tokenizer for text and the Qwen3.5 tokenizer for MMLongBench-Doc and LongDocURL. $^\dagger$50 unanswerable.}
\centering
\small
\setlength{\tabcolsep}{2.4pt}
\begin{tabular}{lcccc}
\toprule
Benchmark & Domain & Docs & Tokens (range) & Qs \\
\midrule
LoCoMo          & Dialogue & 10 & 21.8k (13--25k) & 1{,}540 \\
NarrativeQA     & Stories  & 14 & 25.7k (21--30k) & 422 \\
LongHealth      & Clinical & 20 & 11.1k (9--12k)  & 400 \\
\midrule
MMLB-Doc & PDFs & 30 & 75.8k (31--146k) & 244$^\dagger$ \\
LongDocURL & PDFs & 20 & 125k (102-149k) & 341 \\
\bottomrule
\end{tabular}
\label{tab:datasets}
\end{table}

\paragraph{LoCoMo.}
LoCoMo~\cite{maharana2024locomo} is a benchmark evaluating long-term conversational memory. The contexts are  10 long multi-session conversations between two speakers, each spanning several weeks or months.
% Conversations sizes on average 21{,}802 tokens (ranging from 13{,}389 to 25{,}419). 
The end task is question answering about the conversation, with questions grouped into four categories:
\begin{itemize}
    \item \textbf{Single-hop:} the answer is stated in a single session.
    \item \textbf{Multi-hop:} the answer requires combining information from multiple sessions.
    \item \textbf{Temporal:} the answer requires reasoning about when events happened or their order.
    \item \textbf{Open-domain:} the answer requires combining information from the conversation with general world knowledge.
\end{itemize}
The benchmark also contains an adversarial category of unanswerable questions. Following prior work~\cite{chhikara2025mem0, yan2025memoryr1}, we exclude it. 
% since these questions have no ground-truth answers and test the agent on it's ability to recognize that the question is unanswerable. 
This leaves 1{,}540 questions: 841 single-hop, 282 multi-hop, 321 temporal and 96 open-domain.
 
\paragraph{NarrativeQA.}
NarrativeQA~\cite{kocisky2018narrativeqa} is a reading-comprehension benchmark over long narratives with contexts being either books from Project Gutenberg or movie scripts. Questions and free-form answers were written by crowd workers who saw only a plot summary of each story, so answering them typically requires understanding events spread across the full text rather than locating a single passage. The dataset contains 1{,}567 stories, split into 1{,}102 training, 115 validation and 355 test stories. Since training a \store{} for every test story is computationally prohibitive, we evaluate the 14 test stories whose length falls between 20k and 30k tokens, totaling 422 questions (25{,}663 tokens per story on average, ranging from 20{,}525 to 29{,}855). The 5 stories used to train the \adapter{} are of similar size and drawn from the training split (App.~\ref{app:training-details}).
 
\paragraph{LongHealth.}
LongHealth~\cite{adams2024longhealth} consists of 20 fictional patient cases, each composed of several clinical documents such as discharge summaries. Each case comes with 20 multiple-choice questions with five options each, covering information extraction, negation and the chronological ordering of events, for 400 questions in total. We report the benchmark's standard multiple-choice accuracy.
 
In addition, we evaluate LongHealth in an open-ended setting, where the model receives the question without the answer options and the correct option serves as the reference answer. This setting is important for assessing the \adapter{}. In the multiple-choice format, the options themselves fix the form of the answer, so the model only needs to select one and little format adaptation is required. In the open-ended setting, the model must produce an answer of the right content and form on its own, which makes LongHealth a benchmark in a different domain (medical documents) in which the \adapter{}'s effect on answer format can be measured.

\paragraph{MMLongBench-Doc.}
MMLongBench-Doc (MMLB-Doc)~\cite{ma2024mmlongbenchdoc} is a benchmark for long-context, multimodal document understanding. It contains 135 PDF documents of different types including: research reports, financial reports, academic papers, brochures, guidelines, administrative and industrial files, and tutorials and workshops. The benchmark contains 1082 questions 20.6\% of which are unanswerable, meaning the model is expected to decline (``Not answerable'') rather than produce an answer, which tests hallucination. The rest of the answers need evidence either from one or more pages, evidence that could drawn from pure text, layout, charts, tables and images. Document lengths vary widely, from 9 to 468 pages. Following the benchmark's default implementation ~\cite{ma2024mmlongbenchdoc}, pages are rendered as images at 144\,DPI.  Our subset consists of 30 documents, 10 sampled from each of three length buckets (0--50k, 50--100k and 100--150k tokens). These buckets cover the range where most documents lie, since only 15 documents in the full benchmark exceed the 120-page cap. The selected documents span 16 to 108 pages and contain 244 questions, 50 of which are unanswerable.

\paragraph{MMLongBench-Doc metrics.}
\label{app:mmlb-metrics}
We follow the official three-step protocol: response generation, answer extraction and rule-based scoring. First, the model answers each question. Second, an LLM  (GPT-5.1 in our case) converts the response into a short answer. It outputs `Not answerable' when the response states that the question cannot be answered from the document, and ``Fail to answer'' when the model only says it cannot read the input. Third, a rule-based scorer compares the extracted answer with the reference, depending on its format. Strings that require an exact form (e.g.\ dates, URLs, e-mail addresses, file names) are scored by exact match, and other strings by ANLS~\cite{biten2019scene} with threshold $\tau = 0.5$. Integers are scored by exact match and floats are counted as correct within a 1\% relative tolerance or after rounding, also allowing a factor of 100 (percentages). Lists score 0 if their lengths differ, otherwise both are sorted and lists of numbers must match exactly while other lists take the lowest element-wise ANLS. \emph{Accuracy} is the mean score over all questions, unanswerable ones included. \emph{F1} is a question-level generalized F1 that balances answerable and unanswerable questions. Recall is the mean score over answerable questions. Precision is the total score on answerable questions divided by the number of questions the model answered.

% \paragraph{LongDocURL.} LongDocURL-Doc~\cite{} is a long-context multimodal document becnhamark for VLMs. It contains 396 pdf documents, from 51-149 pages and 2325 questions about them which requeire evidence from dvarious elements of the document like pure text,tables, layout or figures. The questions are split into 3 categories Understanding (53% of questions) that test this Locating (30%) that test this and reasonining 17% that test this. Compare to MMLongBench-Doc the benchmark is on average larger ( 85.6 vs 48.3 pages per document on average) and the sizes are more uniform. For our test we select a subset of 20 documents whose full document token length is  between 100-150k tokens after every page hsa been rendered at 144DPI (average token count 125k) that containes the largest amount of questions resulting in 341 questions (187 Understandinng, 92 Locating, 62 Reasoning) 
\paragraph{LongDocURL.}
LongDocURL~\cite{deng2025longdocurl} is a long-context multimodal document benchmark for vision-language models. It contains 2,325 questions over 396 PDF documents of 50-150 pages from eight document types, including research reports and papers, user manuals, guide books and e-books, theses and dissertations, work and project summaries, presentation materials, project summaries and  meeting minutes and summaries. Answering requires evidence from different elements of the document such as pure text, layout elements (e.g.\ titles, headers, captions), tables or figures, and about half of the questions require evidence from multiple pages. Questions fall into three categories: \emph{Understanding} (53\%), which tests extracting information found directly in the document; \emph{Reasoning} (17\%), which tests numerical reasoning such as counting, calculating, comparing and summarizing and \emph{Locating} (30\%), which tests relating different element types, such as determining the relation between a paragraph and its section title. Compared to MMLongBench-Doc, documents are longer on average (85.6 vs.\ 47.5 pages) and more uniform in length, and almost no questions are unanswerable. For our evaluation, we select the 20 documents with the most questions among those whose full length, with every page rendered at 144\,DPI, falls between 100k and 150k tokens (125k on average) with the Qwen3.5 tokenizer. This yields 341 questions: 187 Understanding, 92 Locating and 62 Reasoning.

\paragraph{LongDocURL metrics.}
We follow the official three-step protocol of response generation, answer extraction and rule-based scoring, which mirrors that of MMLongBench-Doc (App.~\ref{app:mmlb-metrics}). An LLM extractor (GPT-5.1 in our case) converts each free-form response into a short answer and it then scored according to the reference answer's format (Integer, Float, String or List). Integers are scored by exact match and floats are correct within a 1\% relative tolerance. Strings that require an exact form (e.g.\ dates, URLs, e-mail addresses) are scored by exact match, and other strings by ANLS with threshold $\tau = 0.5$. Unlike MMLongBench-Doc, lists are scored without requiring equal length or order: each reference element is matched to its best-scoring predicted element, and the mean score is multiplied by a length penalty $\min(1, |\text{ref}|/|\text{pred}|)^{0.5}$. \emph{Accuracy} is the mean score over all questions.

\section{KV-based baselines on hybrid architectures}\label{app:hybrid-baselines}
In Qwen3.5, only every fourth layer uses full attention and keeps a per-token KV cache; the remaining Gated DeltaNet layers~\cite{yang2025gated} store the context in a fixed-size recurrent state. For our experiments in this paper, we adapt the KV-based baselines as follows.

\paragraph{Training-free KV compression.}
H2O, SnapKV, KVzip and both Attention Matching variants (with and without MixKV) are applied only to the full-attention layers, compressing their KV caches to the target budget. The Gated DeltaNet layers keep the recurrent state produced by processing the full context, since it has a fixed size and cannot be compressed by token selection.

\paragraph{Cartridges.}
We train the KV states of the full-attention layers, as in the original method but since the Gated DeltaNet layers have no KV cache, we additionally train their initial recurrent state, which takes the place of the context for these layers.

\section{Additional Ablations}
\subsection{Info-store parameterization and adapter's impact}
\label{app:trained-memories}

\begin{table*}[t]
\caption{\textbf{Comparison of trained memory architectures and the effect of the \adapter{}.} \textbf{bold} and \underline{underlined} values denote the best and second-best. Results under the same token budget as Table 2 of the main paper. We compare the performances of LoRA, KV cache, and our soft prompts \store{}s trained on our Question-Free Self-Study data (our data). The \store{} w/o \adapter{}  isolates the document-specific memory to showcase the benefit of  the \adapter{}. \emph{Average} reports the mean F1 and LLM-judge score across the three benchmarks.}
\centering
\small \setlength{\tabcolsep}{7pt} \renewcommand{\arraystretch}{1.05}
\definecolor{modelbg}{gray}{0.90}
\definecolor{oursbg}{RGB}{232,240,254}
\definecolor{iclcol}{RGB}{150,85,20}
\newcommand{\modelrow}[1]{\rowcolor{modelbg}\multicolumn{10}{c}{\textit{#1}} \\}
\newcommand{\grouprule}{\specialrule{\lightrulewidth}{0pt}{0pt}}
\newcommand{\icl}[1]{\textcolor{iclcol}{#1}}
\resizebox{1\textwidth}{!}{%
\begin{tabular}{l cc cc ccc cc}
\toprule
 & \multicolumn{2}{c}{LoCoMo} & \multicolumn{2}{c}{NarrativeQA} & \multicolumn{3}{c}{LongHealth} & \multicolumn{2}{c}{Average} \\
\cmidrule(lr){2-3} \cmidrule(lr){4-5} \cmidrule(lr){6-8} \cmidrule(lr){9-10}
Method & F1 & Judge & F1 & Judge & F1 & Judge & MC Acc. & F1 & Judge \\
\midrule
\modelrow{Llama-3.2-3B}
\icl{Full ICL}                           & \icl{0.370} & \icl{0.470} & \icl{0.332} & \icl{0.476} & \icl{0.359} & \icl{0.470} & \icl{0.690} & \icl{0.354} & \icl{0.472} \\
\grouprule
KV cache (Cartridges)                    & 0.276 & 0.364 & 0.282 & 0.448 & \underline{0.295} & 0.370 & 0.568 & 0.284 & 0.394 \\
\grouprule
LoRA (our data)                     & 0.248 & 0.347 & 0.293 & 0.438 & 0.279 & \textbf{0.393} & \underline{0.590} & 0.273 & 0.393 \\
KV cache (our data)                  & 0.264 & 0.368 & 0.305 & 0.429 & 0.274 & 0.355 & 0.557 & 0.281 & 0.384 \\
\grouprule
\rowcolor{oursbg} \store{} w/o \adapter{}          & \underline{0.326} & \underline{0.412} & \underline{0.326} & \underline{0.452} & 0.240 & 0.333 & \textbf{0.600} & \underline{0.297} & \underline{0.399} \\
% \rowcolor{oursbg} \store{} + generic \adapter{} & \textbf{0.373} & \underline{0.453} & \underline{0.331} & 0.448 & \underline{0.295} & \underline{0.385} & \underline{0.593} & \underline{0.333} & \underline{0.429} \\
\rowcolor{oursbg} \ourmethodname         & \textbf{0.368} & \textbf{0.463} & \textbf{0.345} & \textbf{0.476} & \textbf{0.318} & \underline{0.373} & \underline{0.590} & \textbf{0.344} & \textbf{0.437} \\
\modelrow{Qwen3.5-4B}
\icl{Full ICL}                           & \icl{0.549} & \icl{0.649} & \icl{0.386} & \icl{0.550} & \icl{0.444} & \icl{0.568} & \icl{0.835} & \icl{0.460} & \icl{0.589} \\
\grouprule
KV cache (Cartridges)                    & 0.437 & 0.533 & 0.343 & 0.448 & 0.322 & 0.410 & 0.683 & 0.367 & 0.464 \\
\grouprule
LoRA (our data)                      & 0.447 & \underline{0.555} & 0.343 & \underline{0.488} & \underline{0.388} & \underline{0.438} & \underline{0.688} & 0.393 & \underline{0.494} \\
KV cache (our data)                  & 0.190 & 0.455 & 0.157 & 0.408 & 0.237 & 0.325 & 0.413 & 0.195 & 0.396 \\
\grouprule
\rowcolor{oursbg} \store{} w/o \adapter{}          & \underline{0.454} & 0.547 & \underline{0.356} & 0.474 & 0.380 & 0.435 & 0.663 & \underline{0.397} & 0.485 \\
\rowcolor{oursbg} \ourmethodname{}       & \textbf{0.486} & \textbf{0.590} & \textbf{0.363} & \textbf{0.500} & \textbf{0.391} & \textbf{0.463} & \textbf{0.698} & \textbf{0.413} & \textbf{0.518} \\
\modelrow{Qwen3.5-9B}
\icl{Full ICL}                           & \icl{0.569} & \icl{0.662} & \icl{0.405} & \icl{0.633} & \icl{0.440} & \icl{0.568} & \icl{0.845} & \icl{0.471} & \icl{0.621} \\
\grouprule
KV cache (Cartridges)                    & 0.433 & 0.525 & 0.336 & 0.517 & 0.355 & \underline{0.478} & 0.705 & 0.375 & 0.507 \\
\grouprule
LoRA (our data)                     & 0.454 & \underline{0.548} & \underline{0.342} & 0.528 & 0.370 & 0.468 & \underline{0.735} & 0.389 & 0.515 \\
KV cache (our data)                 & 0.195 & 0.471 & 0.156 & 0.327 & 0.254 & 0.365 & 0.595 & 0.202 & 0.388 \\
\grouprule
\rowcolor{oursbg} \store{} w/o \adapter{}          & \underline{0.460} & \underline{0.548} & \textbf{0.368} & \underline{0.531} & \underline{0.389} & 0.468 & 0.693 & \underline{0.406} & \underline{0.516} \\
\rowcolor{oursbg} \ourmethodname{}       & \textbf{0.476} & \textbf{0.557} & \textbf{0.368} & \textbf{0.566} & \textbf{0.406} & \textbf{0.495} & \textbf{0.750} & \textbf{0.417} & \textbf{0.539} \\
\bottomrule
\end{tabular}
}
% \caption{Comparison of trained memories under the same token budget as Table~\ref{tab:main}. The Cartridges KV cache is trained on Self-Study question--answer data, while LoRA, the KV cache (task-agnostic) and our \store{} are trained on our task-agnostic data. \store{} only uses no \adapter{}; \store{} + generic \adapter{} replaces the benchmark-specific \adapter{} with one trained on generic question--answer data. \emph{Average} is the mean F1 and LLM-judge score over the three benchmarks. For each model, \textbf{bold} marks the best and \underline{underline} the second-best trained memory.}
\label{tab:trained}
\end{table*}
\begin{table}[t]
\caption{\textbf{Results of \methodname{} without adapter on MMLongBench-Doc at approximately $10\times$ compression.}
Evaluated on 30 MMLongBench-Doc documents with Qwen3.5-4B and Qwen3.5-9B.
\textbf{Bold} denotes the best compressed method and \underline{underlining} the second best.
Full ICL, shown in amber, uses the complete document and serves as a reference.}
\centering
\small \setlength{\tabcolsep}{4pt} \renewcommand{\arraystretch}{1.05}
\definecolor{oursbg}{RGB}{232,240,254}
\definecolor{iclcol}{RGB}{150,85,20}
\providecommand{\grouprule}{\specialrule{\lightrulewidth}{0pt}{0pt}}
\providecommand{\icl}[1]{\textcolor{iclcol}{#1}}
\newcommand{\mixkv}{\quad + MixKV}
\resizebox{\columnwidth}{!}{%
\begin{tabular}{l ccc ccc}
\toprule
 & \multicolumn{3}{c}{Qwen3.5-4B} & \multicolumn{3}{c}{Qwen3.5-9B} \\
\cmidrule(lr){2-4} \cmidrule(lr){5-7}
Method & Acc. & F1 & Judge & Acc. & F1 & Judge \\
\midrule
\icl{Full ICL}           & \icl{0.521} & \icl{0.507} & \icl{0.553} & \icl{0.546} & \icl{0.559} & \icl{0.607} \\
\grouprule
Cartridges               & 0.331 & 0.347 & 0.357 & 0.330 & 0.363 & 0.357 \\
\grouprule
LoRA (our  data) & 0.297 & 0.307 & 0.320 & 0.320 & 0.339 & 0.336 \\
KV cache( our data) & 0.357 & 0.352 & 0.369 & 0.314 & 0.340 & 0.343 \\
\grouprule
\rowcolor{oursbg} \ourmethodname w/o adapter & \underline{0.441} & \underline{0.434} & \underline{0.475} & \underline{0.419} & \underline{0.433} & \underline{0.433} \\
\rowcolor{oursbg} \ourmethodname & \textbf{0.469} & \textbf{0.468} & \textbf{0.492} & \textbf{0.445} & \textbf{0.448} & \textbf{0.468} \\
\bottomrule
\end{tabular}
}
\label{tab:mmlongbench_store_adapter}
\end{table}
Tables~\ref{tab:trained} and ~\ref{tab:mmlongbench_store_adapter}  compare our method with other trained memories under the same token budget on textual and visual benchmarks respectively. Even without an \adapter{}, the \store{} on average matches or outperforms all other trained memories on every model, showing that our task-agnostic data successfully transfers the document's information. Adding the \adapter{} then improves all metrics across benchmarks and models with the only exception being multiple choice accuracy for Longhealth in Llama3.2-3b.

\paragraph{Soft prompts generalize better than KV caches.}
Trained on the same task-agnostic data, the KV cache behaves differently from the \store{}, as can be seen in Tables~\ref{tab:trained} and ~\ref{tab:mmlongbench_store_adapter}. KV-Cache performance on its own generally lags behind soft prompt, especially on Qwen3.5 in textual benchmarks, where its token F1 collapses (e.g.\ $0.195$ average F1 on Qwen3.5-4B vs.\ $0.397$ for the \store{} alone) while keeping a much higher judge score. This is caused by the fact that it reproduces the structure of its long, descriptive training responses instead of answering concisely, something that can also be seen qualitatively in Figure~\ref{fig:soft-vs-kv}. 
% We consider this a symptom of KV caches directly setting the keys and values of every layer, giving it far more trainable parameters and the freedom to encode arbitrary layer-wise patterns. This leads to more overfitting and them replicating the exact form of its training data. 
We attribute this to the KV cache directly parameterizing the keys and values of every layer, meaning it uses a far larger number of trainable parameters and has the freedom to encode arbitrary layer-wise patterns. This makes it more prone to overfitting and to replicating the exact form of its training data. A soft prompt, in contrast, only provides input embeddings that are processed by the frozen model like ordinary tokens, so it can influence the model only through the model's own computation. This constraint, together with its much smaller parameter amount, acts as a regularizer: the \store{} stores what the document says rather than replicating the training data.

% Table~\ref{tab:trained} compares our method with other trained memories under the same token budget: KV caches trained either on Self-Study data (Cartridges) or on our task-agnostic data, LoRA trained on our task-agnostic data, and our \store{} with and without an \adapter{}.

% \section{Ablation: \store{} Training Data and \adapter{} Capacity}
\subsection{Self-Study Data}                                      
\label{app:self-study-data}
\paragraph{Question-free vs.\ QA self-study with adapter.}  
% \subsection{\adapter{} Gains with different \storecapital{} types and Self-Study Data}
\label{app:ablation-data}

Table~\ref{tab:ablation-data} separates the two design choices of \methodname{}: representing the \store{} as a soft prompt rather than a KV cache, and training it on question-free self-study rather than Cartridges~\cite{eyuboglu2026cartridges} QA self-study data. In each setting, the \adapter{} is a 32-token soft prompt trained on proxy-document \store{}s built with the same recipe as the evaluated ones. Soft prompts trained on our question-free data, combined with the \adapter{}, are the most consistent configuration: they are best on Llama-3.2-3B and second best on Qwen3.5-4B for both metrics. Question-free self-study also provides a better foundation for the \adapter{}. Even without it, question-free soft prompts outperform QA-trained ones on both models. Once the \adapter{} is added, this information translates into clear gains: on Llama-3.2-3B the \adapter{} improves question-free \store{}s by about $0.05$ judge points, compared to at most $0.024$ for QA-trained \store{}s. The \adapter{} can even rescue a poorly formatted \store{}: the question-free KV cache on Qwen3.5-4B reaches only $0.190$ F1 on its own despite a judge score of $0.455$, a sign of overfitting to the self-study format, yet with the \adapter{} it rises to $0.501$ F1, the best result on that model and above the soft-prompt variant. Its weaker performance on Llama-3.2-3B, however, makes the soft-prompt \store{} the more reliable choice across architectures.

\begin{table}[t]
\caption{\textbf{Ablation of \store{} type and self-study data} on LoCoMo. \stores{} are trained KV caches or soft prompts, trained on QA self-study data as in Cartridges (top) or on our question-free self-study data (bottom), each with and without an \adapter{}. Each \adapter{} is a 32-token soft prompt trained on proxy-document \stores{} built with the same recipe (\store{} type and self-study data) as the evaluated ones. $^\dagger$Equivalent to Cartridges. The last row is \ourmethodname{}.}
\centering
\small \setlength{\tabcolsep}{4pt} \renewcommand{\arraystretch}{1.05}
\definecolor{oursbg}{RGB}{232,240,254}
\definecolor{blockbg}{gray}{0.93}
\providecommand{\grouprule}{\specialrule{\lightrulewidth}{0pt}{0pt}}
\newcommand{\blockrow}[1]{\rowcolor{blockbg}\multicolumn{5}{c}{\textit{#1}} \\}
\begin{tabular}{l cc cc}
\toprule
 & \multicolumn{2}{c}{Llama-3.2-3B} & \multicolumn{2}{c}{Qwen3.5-4B} \\
\cmidrule(lr){2-3} \cmidrule(lr){4-5}
\store{} & F1 & Judge & F1 & Judge \\
\midrule
\blockrow{QA self-study (Cartridges)}
KV cache$^\dagger$          & 0.276 & 0.364 & 0.437 & 0.533 \\
\quad + \adapter{}          & 0.289 & 0.388 & 0.473 & 0.556 \\
Soft prompt                 & 0.257 & 0.345 & 0.419 & 0.505 \\
\quad + \adapter{}          & 0.270 & 0.355 & 0.456 & 0.555 \\
\blockrow{Question-free self-study (ours)}
KV cache                    & 0.264 & 0.368 & 0.190 & 0.455  \\
\quad + \adapter{}          & 0.312 & \underline{0.419} & \textbf{0.501} & \textbf{0.614} \\
Soft prompt                 & \underline{0.326} & 0.412 & 0.454 & 0.547 \\
\rowcolor{oursbg} \quad + \adapter{} & \textbf{0.368} & \textbf{0.463} & \underline{0.486} & \underline{0.590} \\
\bottomrule
\end{tabular}
\label{tab:ablation-data}
\end{table}

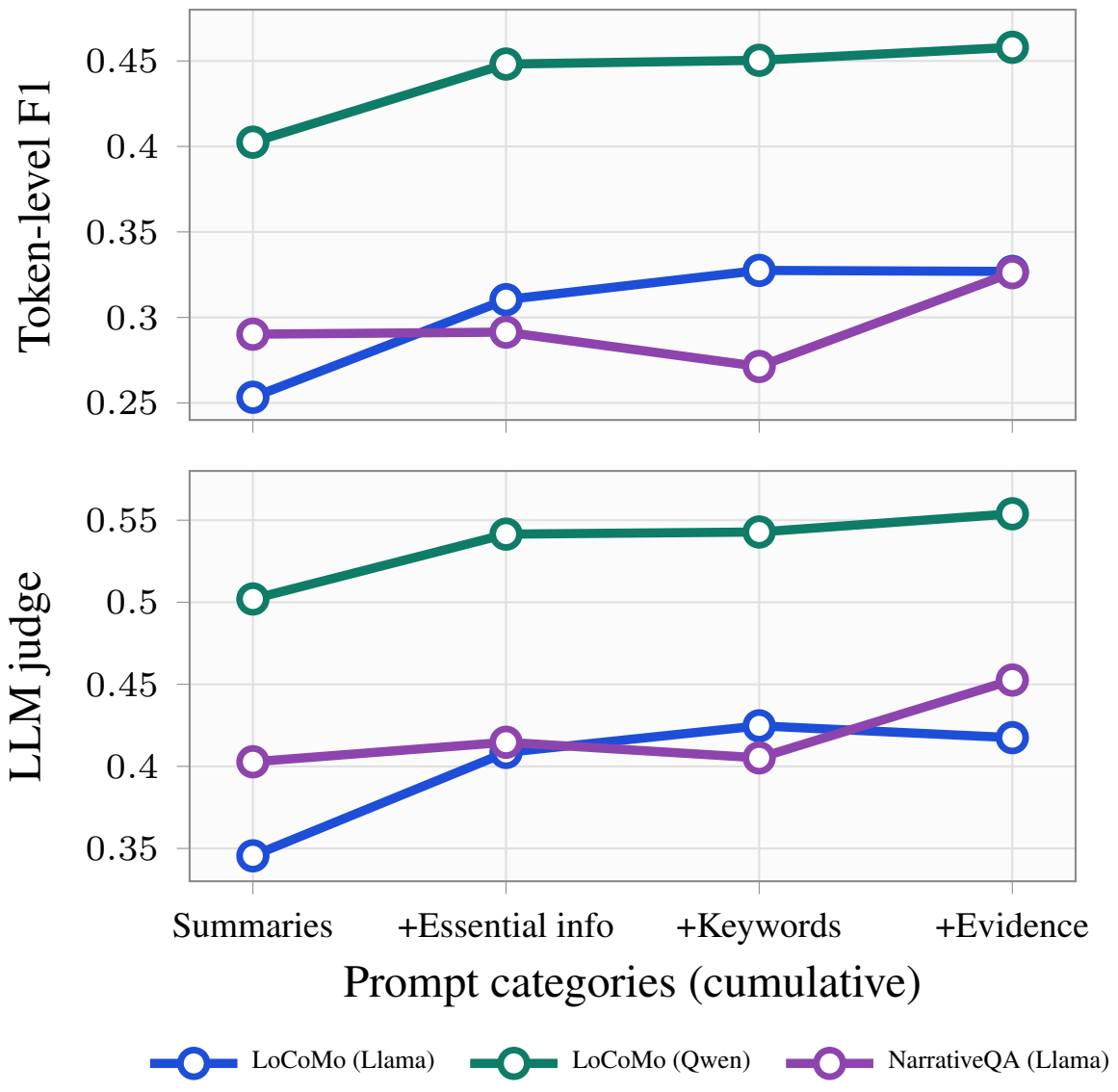
\begin{figure}[t]
\centering
% =====================================================================
%  DATA   x: 1 = Summaries, 2 = +Essential, 3 = +Keywords, 4 = +Evidence (all)
%  lF/lJ = LoCoMo Llama-3.2-3B,  qF/qJ = LoCoMo Qwen3.5-4B,
%  nF/nJ = NarrativeQA Llama-3.2-3B.   "best" and "fin" (step 2000)
% =====================================================================
\pgfplotstableread{
x  lFbest lFfin  qFbest qFfin  nFbest nFfin  lJbest lJfin  qJbest qJfin  nJbest nJfin
1  0.2700 0.2533 0.4098 0.4025 0.3212 0.2902 0.3611 0.3455 0.5097 0.5020 0.4313 0.4028
2  0.3112 0.3104 0.4509 0.4482 0.3398 0.2914 0.4085 0.4085 0.5474 0.5415 0.4573 0.4147
3  0.3275 0.3275 0.4510 0.4504 0.3041 0.2713 0.4247 0.4247 0.5506 0.5428 0.4360 0.4052
4  0.3269 0.3269 0.4580 0.4580 0.3267 0.3262 0.4175 0.4175 0.5565 0.5539 0.4526 0.4526
}\catresults

% =====================================================================
%  COLOURS (same family as figures/memsize.tex)
% =====================================================================
\definecolor{catL}{HTML}{1D4ED8}   % LoCoMo, Llama      - deep blue
\definecolor{catQ}{HTML}{0E7C66}   % LoCoMo, Qwen       - deep teal
\definecolor{catN}{HTML}{8E44AD}   % NarrativeQA, Llama - plum

\pgfplotsset{
  cataxis/.style={
    xmin=0.75, xmax=4.25,
    xtick={1,2,3,4},
    xticklabels={Summaries, +Essential info, +Keywords, +Evidence},
    xticklabel style={font=\scriptsize},
    yticklabel style={font=\scriptsize, /pgf/number format/fixed, /pgf/number format/precision=2},
    ytick distance=0.05,
    ymajorgrids, xmajorgrids,
    major grid style={black!12},
    axis line style={black!45},
    tick style={black!45},
    major tick length=2.5pt,
    tick align=outside,
    xtick pos=bottom, ytick pos=left,
    axis background/.style={fill=black!1.5},
    label style={font=\small},
    legend style={font=\scriptsize, draw=none, fill=none},
    legend cell align=left,
  },
  fin/.style={line width=1.8pt, mark=*, mark size=2.6pt, mark options={fill=white, line width=1.3pt}},
}

\begin{tikzpicture}
\begin{groupplot}[
  group style={group size=1 by 2, vertical sep=0.35cm,
               xticklabels at=edge bottom},
  cataxis, width=0.92\columnwidth, height=4.4cm,
]
% ------------------------------- F1 -------------------------------
\nextgroupplot[ylabel={Token-level F1}, ymin=0.24, ymax=0.48,
  legend to name=catlegend, legend columns=3,
  legend style={font=\tiny},
  legend style={/tikz/every even column/.append style={column sep=4pt}}]
  \addplot[fin, catL] table[x=x, y=lFfin] {\catresults}; \addlegendentry{LoCoMo (Llama)}
  \addplot[fin, catQ] table[x=x, y=qFfin] {\catresults}; \addlegendentry{LoCoMo (Qwen)}
  \addplot[fin, catN] table[x=x, y=nFfin] {\catresults}; \addlegendentry{NarrativeQA (Llama)}

% ---------------------------- LLM judge ---------------------------
\nextgroupplot[ylabel={LLM judge}, ymin=0.33, ymax=0.58]
  \addplot[fin, catL] table[x=x, y=lJfin] {\catresults};
  \addplot[fin, catQ] table[x=x, y=qJfin] {\catresults};
  \addplot[fin, catN] table[x=x, y=nJfin] {\catresults};
\end{groupplot}
\node[anchor=north, font=\small] at ($(group c1r2.south) + (0,-0.45cm)$) {Prompt categories (cumulative)};
\node[anchor=north] at ($(group c1r2.south) + (0,-0.9cm)$) {\pgfplotslegendfromname{catlegend}};
\end{tikzpicture}
\caption{\textbf{Effect of the prompt categories used to train the information store.}}
\label{fig:categories}
\end{figure}

\paragraph{Contribution of prompt categories.}
Figure~\ref{fig:categories} shows how each of the four prompt categories used to build the \store{} training data affects performance on LoCoMo and NarrativeQA with Llama-3.2-3B, and on LoCoMo with Qwen3.5-4B. Categories are added cumulatively, each contributing an equal share of the data. Using all four categories yields the best or near-best result in every setting. On LoCoMo, the largest gain comes from adding the second category, \emph{Essential information} ($+0.057$ F1 on Llama, $+0.046$ on Qwen), after which further categories bring smaller improvements. On NarrativeQA, the trend differs: performance stays flat with the first three categories and improves substantially only once \emph{Evidence and uncertainty} is added ($+0.055$ F1, $+0.047$ Judge), indicating that the benefit of each category depends on the domain and model and that combining all four is the most robust choice.
% =====================================================================
%  figures/categories.tex  --  effect of adding prompt categories
%
%  Usage in main.tex:   \input{figures/categories}
%  Same preamble requirements as figures/memsize.tex:
%     \usepackage{pgfplots}  \usepackage{pgfplotstable}
%     \usepgfplotslibrary{groupplots}  \usetikzlibrary{calc}
%     \pgfplotsset{compat=1.17}
%
%  Plotted: final checkpoint (step 2000). The "best" columns are kept
%  in the table for reference but are not drawn.
% =====================================================================

\subsection{Complete data efficiency results}
% ---- Option B: two stacked blocks, each with its own metrics -------------
\begin{table}[t]
\caption{\textbf{Extended performance comparison with fewer generated  data for self-study.} All metrics for each of the evalauted benchmarks. Evaluations on LoCoMo(Llama3.2-3b, Qwen3.5-4b) and MMLB-Doc(Qwen3.5-4b) for Cartridges (Cart.) and \ourmethodname{}, trained with 50\%(5k) and 25\%(2.5k) of the original self-study data (10k). Full ICL (gray) is an uncompressed reference. Our method outperforms Cartridges at every budget and degrades much less as data decreases. $^\dagger$Question-level F1.}
\centering
\small
\setlength{\tabcolsep}{2.4pt}
\definecolor{oursbg}{RGB}{232,240,254}
\providecommand{\ours}[1]{\cellcolor{oursbg}\textbf{#1}}
\providecommand{\g}[1]{\textcolor{gray}{#1}}
\begin{tabular}{l cc cc cc cc}
\toprule
 & \multicolumn{4}{c}{LoCoMo, Llama3.2-3B} & \multicolumn{4}{c}{LoCoMo, Qwen3.5-4B} \\
\cmidrule(lr){2-5}\cmidrule(lr){6-9}
 & \multicolumn{2}{c}{F1} & \multicolumn{2}{c}{Judge} & \multicolumn{2}{c}{F1} & \multicolumn{2}{c}{Judge} \\
\cmidrule(lr){2-3}\cmidrule(lr){4-5}\cmidrule(lr){6-7}\cmidrule(lr){8-9}
Data & Cart. & \cellcolor{oursbg}Ours & Cart. & \cellcolor{oursbg}Ours & Cart. & \cellcolor{oursbg}Ours & Cart. & \cellcolor{oursbg}Ours \\
\midrule
\g{ICL} & \multicolumn{2}{c}{\g{0.370}} & \multicolumn{2}{c}{\g{0.470}} & \multicolumn{2}{c}{\g{0.549}} & \multicolumn{2}{c}{\g{0.649}} \\
100\% & 0.276 & \ours{0.368} & 0.364 & \ours{0.463} & 0.437 & \ours{0.486} & 0.533 & \ours{0.590} \\
50\%  & 0.246 & \ours{0.364} & 0.330 & \ours{0.460} & 0.365 & \ours{0.470} & 0.458 & \ours{0.562} \\
25\%  & 0.222 & \ours{0.333} & 0.303 & \ours{0.420} & 0.354 & \ours{0.476} & 0.453 & \ours{0.569} \\
\end{tabular}

\vspace{4pt}
\begin{tabular}{l cc cc cc}
\midrule
 & \multicolumn{6}{c}{MMLB-Doc, Qwen3.5-4B} \\
\cmidrule(lr){2-7}
 & \multicolumn{2}{c}{Acc.} & \multicolumn{2}{c}{F1$^\dagger$} & \multicolumn{2}{c}{Judge} \\
\cmidrule(lr){2-3}\cmidrule(lr){4-5}\cmidrule(lr){6-7}
Data & Cart. & \cellcolor{oursbg}Ours & Cart. & \cellcolor{oursbg}Ours & Cart. & \cellcolor{oursbg}Ours \\
\midrule
\g{ICL} & \multicolumn{2}{c}{\g{0.521}} & \multicolumn{2}{c}{\g{0.507}} & \multicolumn{2}{c}{\g{0.553}} \\
100\% & 0.331 & \ours{0.469} & 0.347 & \ours{0.468} & 0.357 & \ours{0.492} \\
50\%  & 0.290 & \ours{0.453} & 0.305 & \ours{0.435} & 0.316 & \ours{0.488} \\
25\%  & 0.273 & \ours{0.414} & 0.291 & \ours{0.415} & 0.281 & \ours{0.442} \\
\bottomrule
\end{tabular}
\label{tab:expanded-data-effeciency}
\end{table}

We present a more expanded version of the main paper's Table 5 in Table ~\ref{tab:expanded-data-effeciency} that also includes token F1 on the LoCoMo results as well as Accuracy and question-level F1 for MMLB-Doc. We see that the trends remain similar to the LLM Judge metric with \methodname{} retaining higher performances than Cartridges when trained with a smaller amount of data.
\label{app:data-eff-full}
\section{Extended Multimodal Results}
\label{app:additional_results}

\subsection{Expanded Baselines}
\label{app:visual_token_reduction}
\providecommand{\mixkv}{\quad + MixKV}
\begin{table}[t]
\caption{\textbf{Comparison with vision-encoder token compression methods on MMLongBench-Doc (MMLB-Doc) at approximately $10\times$ compression.}
Evaluated on 30 MMLB-Doc documents with Qwen3.5-4B and Qwen3.5-9B. Vision-encoder methods reduce the number of visual tokens before they enter the language model; for VScan we use only its vision-encoder stage.
\textbf{Bold} denotes the best compressed method and \underline{underlining} the second best.
Full ICL, shown in amber, uses the complete document and serves as a reference.}
\centering
\small \setlength{\tabcolsep}{4pt} \renewcommand{\arraystretch}{1.05}
\definecolor{oursbg}{RGB}{232,240,254}
\definecolor{iclcol}{RGB}{150,85,20}
\providecommand{\grouprule}{\specialrule{\lightrulewidth}{0pt}{0pt}}
\providecommand{\icl}[1]{\textcolor{iclcol}{#1}}
\resizebox{\columnwidth}{!}{%
\begin{tabular}{l ccc ccc}
\toprule
 & \multicolumn{3}{c}{Qwen3.5-4B} & \multicolumn{3}{c}{Qwen3.5-9B} \\
\cmidrule(lr){2-4} \cmidrule(lr){5-7}
Method & Acc. & F1 & Judge & Acc. & F1 & Judge \\
\midrule
\icl{Full ICL}           & \icl{0.521} & \icl{0.507} & \icl{0.553} & \icl{0.546} & \icl{0.559} & \icl{0.607} \\
Low-Res. Document        & 0.294 & 0.272 & 0.336 & 0.351 & 0.325 & 0.361 \\
\grouprule
VisionZip       & 0.243 & 0.174 & 0.246 & 0.267 & 0.232 & 0.279 \\
VScan (vision encoder) & 0.233 & 0.176 & 0.238 & 0.245 & 0.190 & 0.258 \\
GOTS                         & 0.255 & 0.204 & 0.275  & 0.239 & 0.207 & 0.279 \\
\grouprule
H2O                      & 0.377 & 0.338 & 0.377 & \underline{0.389} & 0.377 & 0.406 \\
\mixkv                   & \underline{0.399} & 0.344 & \underline{0.414} & 0.388 & \underline{0.385} & \underline{0.418} \\
SnapKV                   & 0.227 & 0.136 & 0.230 & 0.263 & 0.204 & 0.254 \\
\mixkv                   & 0.262 & 0.195 & 0.258 & 0.280 & 0.244 & 0.303 \\
KVZip                    & 0.290 & 0.227 & 0.303 & 0.303 & 0.241 & 0.324 \\
\mixkv                   & 0.288 & 0.259 & 0.311 & 0.325 & 0.277 & 0.361 \\
AM-HAK       & 0.330 & 0.275 & 0.357 & 0.344 & 0.319 & 0.365 \\
\mixkv                   & 0.352 & 0.310 & 0.373 & 0.346 & 0.303 & 0.385 \\
AM-OMP                   & 0.349 & 0.305 & 0.365 & 0.328 & 0.304 & 0.348 \\
\grouprule
Cartridges               & 0.331 & \underline{0.347} & 0.357 & 0.330 & 0.363 & 0.357 \\
\grouprule
\rowcolor{oursbg} \ourmethodname & \textbf{0.469} & \textbf{0.468} & \textbf{0.492} & \textbf{0.445} & \textbf{0.448} & \textbf{0.468} \\
\bottomrule
\end{tabular}
}
\label{tab:vision-compression}
\end{table}
% In table ~\ref{tab:vision-compression} we see an expanded version of the results of ~/\ref{tab:mmlongbench} showcasing the simple variants of attention based methods, excluding MixKV. We see that MixKV provides a small positive effect in almost every case but the boost is small and doesnt make the methods competitive to ours. We also showcase some vision encoder based compression methods like VisionZip, GOTS and Vscan. The latter is also contains a secondary query specific token selection using LLM's attention, but we only include the vision encoder part in this evaluation that creates a query agnostic compressed version. These methods are applied per image giving each an equal budget so that all images together have the same token budget as our \methodname{} and the concatenated tokens act as the compressed the . These methods perform poorly achieving lower performance that even a low resolution version of that document. We pressume that this may have to do with them not being as necessary in a model with dyamic tokenization, where a lowresolution document being a better model native low token representation from the vision-encoder.

Table~\ref{tab:vision-compression} shows an extended version of the main paper's Table 3 with the plain variants of the attention-based methods without MixKV~\cite{liu2026mixkv} and vision-encoder token compression methods added. MixKV improves the attention-based methods in most cases, but the gains are small and do not make them competitive with \methodname{}. We also evaluate three query-agnostic vision-encoder based  token compression  methods, VisionZip~\cite{yang2025visionzip}, GOTS~\cite{ling2026gots} and VScan~\cite{zhang2026vscan}. For VScan we use only its vision-encoder stage, omitting the query-dependent pruning stage inside the language model. Each method is applied per page with an equal share of the budget, so that the concatenated tokens match the token budget of \methodname{}. All three perform poorly, falling below even the low-resolution document. We hypothesize that this is because these methods prune tokens on the assumption that visual information is redundant, which holds for natural images but not for text-dense document pages, where most tokens carry content. A low-resolution rendering instead keeps the whole page at coarser granularity, giving a token-efficient representation that is native to the model's dynamic-resolution vision encoder.
\label{app:visual_token_reduction}

\subsection{LongDocURL results}
\label{app:longdocurl}
% To further showcase our method with long visual contexts we compare it against all baselines with Qwen3.5-4b on the 20 LongDocURL documents whose length is between 100-150k tokens with the Qwen3.5 tokenizer and have the most questions. As can be seen in Table~\ref{tab:longdocurl} \methodname{} outperforms all baselines and its performance remains close to full ICL.

% To further evaluate \methodname{} on long visual contexts, we compare it against all baselines with Qwen3.5-4B and Qwen3.5-9B on the 20 LongDocURL documents with the most questions among those of 100k--150k tokens as produced by the Qwen3.5 tokenizer (Table~\ref{tab:longdocurl}). \methodname{} outperforms every baseline, with Cartridges as the closest competitor: \methodname{} scores $9\%$ higher in both accuracy and judge score while coming the closest to full ICL, retaining $97\%$ of its accuracy and $92\%$ of its judge score.
To further evaluate \methodname{} on long visual contexts, we compare it against all baselines with Qwen3.5-4B and Qwen3.5-9B on the 20 LongDocURL documents with the most questions among those of 100k--150k tokens as produced by the Qwen3.5 tokenizer (Table~\ref{tab:longdocurl}). \methodname{} outperforms every baseline on both models, with Cartridges as the closest competitor: \methodname{} scores $6$--$9\%$ higher in accuracy and judge score while coming the closest to full ICL, retaining $97\%$ of its accuracy and $92\%$ of its judge score on Qwen3.5-4B, and $99\%$ of both on Qwen3.5-9B.
\providecommand{\mixkv}{\quad + MixKV}
\begin{table}[t]
\caption{\textbf{Results on LongDocURL at approximately $10\times$ compression.} \textbf{Bold} denotes the best compressed method and \underline{underlining} the second best.
Evaluated on 20 LongDocURL documents with Qwen3.5-4B and Qwen3.5-9B. Vision-encoder methods reduce the number of visual tokens before they enter the language model; for VScan we use only its vision-encoder stage. Methods marked + MixKV are combined with MixKV. AM-HAK: AM-HighestAttnKeys. Full ICL, shown in amber, uses the complete document and serves as a reference.}
\centering
\small \setlength{\tabcolsep}{5pt} \renewcommand{\arraystretch}{1.05}
\definecolor{oursbg}{RGB}{232,240,254}
\definecolor{iclcol}{RGB}{150,85,20}
\providecommand{\grouprule}{\specialrule{\lightrulewidth}{0pt}{0pt}}
\providecommand{\icl}[1]{\textcolor{iclcol}{#1}}
\begin{tabular}{l cc cc}
\toprule
 & \multicolumn{2}{c}{Qwen3.5-4B} & \multicolumn{2}{c}{Qwen3.5-9B} \\
\cmidrule(lr){2-3} \cmidrule(lr){4-5}
Method & Acc. & Judge & Acc. & Judge \\
\midrule
\icl{Full ICL}           & \icl{0.716} & \icl{0.707} & \icl{0.707} & \icl{0.689} \\
Low-Res. Document        & 0.529 & 0.464 & 0.576 & 0.519 \\
\grouprule
VisionZip                & 0.250 & 0.167 & 0.299 & 0.240 \\
VScan (vision encoder)   & 0.250 & 0.152 & 0.327 & 0.220 \\
GOTS                     & 0.362 & 0.236 & 0.444 & 0.317 \\
\grouprule
H2O                      & 0.549 & 0.482 & 0.571 & 0.545 \\
\mixkv                   & 0.595 & 0.527 & 0.583 & 0.554 \\
SnapKV                   & 0.303 & 0.245 & 0.266 & 0.226 \\
\mixkv                   & 0.338 & 0.312 & 0.318 & 0.264 \\
KVZip                    & 0.451 & 0.391 & 0.503 & 0.431 \\
\mixkv                   & 0.475 & 0.418 & 0.532 & 0.466 \\
AM-HAK                   & 0.527 & 0.436 & 0.480 & 0.437 \\
\mixkv                   & 0.497 & 0.442 & 0.520 & 0.475 \\
AM-OMP                   & 0.539 & 0.467 & 0.467 & 0.413 \\
\grouprule
Cartridges               & \underline{0.637} & \underline{0.598} &\underline{0.660} & \underline{0.628} \\
\grouprule
\rowcolor{oursbg} \ourmethodname & \textbf{0.696} & \textbf{0.651} & \textbf{0.699} & \textbf{0.683} \\
\bottomrule
\end{tabular}
\label{tab:longdocurl}
\end{table}

\subsection{InternVL3.5-8B results}
\label{app:internvl}
We further evaluate \methodname{} on InternVL3.5-8B~\cite{wang2025internvl35} using the 30 MMLB-Doc documents, to test whether it transfers to a different MLLM architectures. Unlike the dynamic-resolution encoder of Qwen3.5, InternVL3.5 uses tile-based dynamic high resolution: each image is matched to the closest predefined aspect ratio and split into $448\times448$ tiles, each encoded into 256 visual tokens after pixel shuffle, plus a $448\times448$ thumbnail of the whole image whenever more than one tile is used. Since the model is trained with a maximum sequence length of 32K tokens, full ICL must fit every page of a document into this budget, with 2 documents not being able to use more than one tile, and only 10 can use up to four, something that severely limits the resolution per page. We therefore report full ICL with three tiling budgets (Table~\ref{tab:internvl}): every page as a single tile; up to two or fours tiles per page where the document still fits in the context window. In both cases when a document does not fit it falls back to two and then one tile. Higher budgets do not help: full ICL stays at $0.20$--$0.23$ on all metrics, since most pages remain at low resolution and much of their content is illegible.

\methodname{} avoids this constraint. Because self-study processes only one to two pages plus a crop at a time, each chunk easily fits in the context window even when every image is encoded with up to 12 tiles. Encoding the full document at this resolution, as full ICL would require, amounts to 131.5k tokens on average over our 30 documents, far beyond the 32K-token context window. The model can therefore read each page clearly and generate higher-quality self-study data. As a result, \methodname{} outperforms the best full-ICL variant by $17$--$27\%$ across the three metrics while using only 2k tokens. The training-free methods, which can only select tokens from the low-resolution full context, fall below full ICL as expected. Cartridges is the strongest baseline, since it also benefits from high-resolution self-study chunks, yet \methodname{} surpasses it by about $30\%$ on every metric.
\providecommand{\mixkv}{\quad + MixKV}
\begin{table}[t]
\caption{\textbf{Results on MMLongBench-Doc (MMLB-Doc) with InternVL3.5-8B}
Evaluated on 30 MMLB-Doc documents. \emph{Tokens} is the average number of context tokens per document.
InternVL3.5 splits each page into $448\times448$ tiles of 256 tokens each, plus a thumbnail tile when more than one tile is used. Since the whole document must fit in the 32K-token context window, full ICL is shown with three tiling budgets: every page as a single tile (\emph{1 tile}); up to 2 tiles per page for documents where this fits, otherwise 1 (\emph{${\leq}$2 tiles}); and up to 4 tiles per page where this fits, falling back to 2 and then 1 (\emph{${\leq}$4 tiles}).
Vision-encoder methods reduce the number of visual tokens before they enter the language model; for VScan we use only its vision-encoder stage. Methods marked + MixKV are combined with MixKV.
\textbf{Bold} denotes the best compressed method and \underline{underlining} the second best.
Full ICL, shown in amber, serves as a reference.}
\centering
\small \setlength{\tabcolsep}{5pt} \renewcommand{\arraystretch}{1.05}
\definecolor{oursbg}{RGB}{232,240,254}
\definecolor{iclcol}{RGB}{150,85,20}
\providecommand{\grouprule}{\specialrule{\lightrulewidth}{0pt}{0pt}}
\providecommand{\icl}[1]{\textcolor{iclcol}{#1}}
\begin{tabular}{l c ccc}
\toprule
 & & \multicolumn{3}{c}{InternVL3.5-8B} \\
\cmidrule(lr){3-5}
Method & Tokens & Acc. & F1 & Judge \\
\midrule
\icl{Full ICL (1 tile)}            & \icl{11.5k} & \icl{0.209} & \icl{0.223} & \icl{0.227} \\
\icl{Full ICL (${\leq}$2 tiles)}   & \icl{14k} & \icl{0.217} & \icl{0.227} & \icl{0.227} \\
\icl{Full ICL (${\leq}$4 tiles)}   & \icl{17.5k} & \icl{0.198} & \icl{0.206} & \icl{0.213} \\
\grouprule
VisionZip                          & 2k & 0.101 & 0.091 & 0.102 \\
VScan (vision encoder)             & 2k & 0.112 & 0.109 & 0.131 \\
GOTS                               & 2k & 0.123 & 0.110 & 0.139 \\
\grouprule
H2O                                & 2k & 0.157 & 0.162 & 0.172 \\
\mixkv                             & 2k & 0.165 & 0.172 & 0.178 \\
SnapKV                             & 2k & 0.154 & 0.144 & 0.156 \\
\mixkv                             & 2k & 0.164 & 0.151 & 0.167 \\
KVZip                              & 2k & 0.164 & 0.162 & 0.178 \\
\mixkv                             & 2k & 0.160 & 0.169 & 0.180 \\
AM-HAK                 & 2k & 0.164 & 0.164 & 0.170 \\
\mixkv                             & 2k & 0.169 & 0.172 & 0.191 \\
AM-OMP                             & 2k & 0.166 & 0.164 & 0.177 \\
\grouprule
Cartridges                         & 2k & \underline{0.204} & \underline{0.205} & \underline{0.220} \\
\grouprule
\rowcolor{oursbg} \ourmethodname   & 2k & \textbf{0.264} & \textbf{0.266} & \textbf{0.289} \\
\bottomrule
\end{tabular}
\label{tab:internvl}
\end{table}

\subsection{Comparison with RAG}
\begin{table}[t]
\caption{\textbf{Comparison with alternative context representations} on MMLongBench-Doc (MMLB-Doc) with Qwen3.5-4B. \emph{Reduced document} variants replace the full page images with a lower resolution(72 DPI), or with MinerU~\cite{wang2024mineru} parses of the document to return its text(and we present this instead of the full images). \emph{Retrieval} variants provide only retrieved content: MinerU text chunks ranked by TF-IDF, or the top-$k$ retrieved page images. \emph{Tokens} is the average number of context tokens per document; \ourmethodname{} is shown at $\sim$10$\times$ compression.}
\centering
\small \setlength{\tabcolsep}{4pt} \renewcommand{\arraystretch}{1.05}
\definecolor{oursbg}{RGB}{232,240,254}
\definecolor{iclcol}{RGB}{150,85,20}
\definecolor{blockbg}{gray}{0.93}
\providecommand{\grouprule}{\specialrule{\lightrulewidth}{0pt}{0pt}}
\providecommand{\icl}[1]{\textcolor{iclcol}{#1}}
\newcommand{\ctxblock}[1]{\rowcolor{blockbg}\multicolumn{5}{c}{\textit{#1}} \\}
\begin{tabular}{l c ccc}
\toprule
Context & Tokens & Acc. & F1 & Judge \\
\midrule
\icl{Full ICL}                       & \icl{76k}   & \icl{0.521} & \icl{0.507} & \icl{0.553} \\
\ctxblock{Reduced document}
lower resolution(72 DPI)                     & 19.5k   & 0.435    & 0.417    & 0.434    \\
%MinerU text + visuals        & 37.5k   & 0.465    & 0.476    & 0.504    \\
MinerU text                     & 19k   & 0.302    & 0.248    & 0.369    \\
\ctxblock{Retrieval (RAG)}
Text, TF-IDF(at 40x)     & 1.9k   & 0.311    & 0.266    & 0.340    \\
Text, TF-IDF(at 10x)     & 7.5k   & 0.327    & 0.293    & 0.365    \\
Image, top-1 page                    & 1.8k   & 0.345    & 0.323    & 0.373    \\
Image, top-3 pages                   & 5.5k   & 0.435    & 0.458    & 0.488    \\
Image, top-5 pages                   & 9k   & 0.453    & 0.458    & 0.488    \\
\grouprule
\rowcolor{oursbg} \ourmethodname{} & 7.5k & \textbf{0.469} & \textbf{0.468} & \textbf{0.492} \\
\bottomrule
\end{tabular}
\label{tab:context-alternatives}
\end{table}
% In Table~\ref{tab:rag}  we compare our method with 2 different RAG methods.First a text only RAG the extracted text using MineRU chunking it to 125 token chunks comparing with the question and brining enough chunks the same as the 10x or 40x compression. We also compare with grabbing the 1, 3 and 5 most relevant images to the question using ColQwen2. Text is not enough to replicate visually rich context and both RAG and full text. When comparing to ColiQwen2, with 1 image it doesnt perform well while with 3 and 5 is slightly inferior than our method. Despite performance bein on-paar using RAG means even at the best case scenario where both the images are preindex by ColiQwen2 and the images are already tokenized by Qwen3.5 vision encoder, the selected images have to be reprossed by the Qwen 3.5 adding more compuation as well as increasing the time before the first token generation to 0.22 and 0.35 on 3 and 5 pages respetively, 4.5x and 7x more than the 0.05 seconds needed to just load the already prefilled \store{} + \adapter{}, calculated using NVIDIA RTX PRO 6000 Blackwell Server Edition GPU. Additionally for ColiQwen RAG to function the LLM part of the model has to be also loaded and the question to be forward passed, adding 3.1GB hard for edge devices that are memory constrained.

Table~\ref{tab:context-alternatives} compares \methodname{} with two retrieval-augmented generation (RAG) baselines as well as a lower resolution images(72 DPI) and the extracted text from the PDF using MinerU~\cite{wang2024mineru}. The 2 RAGs used are: \emph{Text RAG} parses each document with MinerU~\cite{wang2024mineru}, splits the text into 125-token chunks, and retrieves the chunks most similar to the question using TF-IDF until the token budget matches that of our $10\times$ or $40\times$ compression \methodname{}. \emph{Image RAG} retrieves the 1, 3 or 5 page images most relevant to the question using ColQwen2~\cite{faysse2025colpali}. Text RAG, like full extracted text, falls well short of \methodname{}, confirming that text alone cannot capture visually rich documents. Image RAG with a single page also performs poorly, with 3 or 5 pages it comes closer but remains slightly below \methodname{}.

Even where accuracy is comparable, image RAG is more expensive at inference. Because retrieval depends on the question, the selected pages must be processed by the language model for every query, even in the best case where page embeddings are pre-indexed and page images are pre-encoded by the vision encoder. On an NVIDIA RTX PRO 6000 Blackwell GPU, this raises time to first token to 0.22\,s and 0.35\,s for 3 and 5 pages, $4.4\times$ and $7\times$ the 0.05\,s needed to load the precomputed KV states of \methodname{}. Retrieval also requires keeping the ColQwen2 language model in memory to encode each question, adding 3.1\,GB, a significant overhead on memory-constrained devices.

\subsection{Composition: full metrics}
\label{app:composition_full}
Table~\ref{tab:composition_full} complements the main paper's Table 4 with all metrics: F1 and LLM judge on LoCoMo, and accuracy, F1$^\dagger$ and LLM judge on MMLB-Doc, where F1$^\dagger$ is the benchmark's official dataset-level F1 (recall over answerable questions, precision over the questions the model answered). For $K{>}1$ on MMLB-Doc, each held-out store is concatenated with $K{-}1$ other held-out stores of the same size bucket in random order, and Full ICL receives the page images of the same $K$ documents. The \adapter{} is one soft prompt per compression rate, trained with one to five stores in front of the question and applied unchanged at every $K$.

All metrics agree with the judge scores in the main text: \methodname{} is the best compressed method in every column except F1 at $K{=}1$, where it trails the bare store by 0.005, and at $K{=}2$ and $K{=}5$ it stays within 0.03 of Full ICL on accuracy and F1 and within 0.05 on the judge score. Cartridges appear at $K{=}1$ only, since on Qwen3.5 each store holds its own recurrent states and cannot be concatenated.

\begin{table}[t]
\caption{\textbf{Composition of textual and visual stores, all metrics.}
Scores for $K$ composed stores on LoCoMo (Llama-3.2-3B; F1 and LLM judge)
and MMLB-Doc (Qwen3.5-4B, $10\times$; 30 held-out documents, 244 questions;
accuracy, F1 and LLM judge). $\dagger$: the benchmark's official dataset-level F1,
with recall the score over answerable questions and precision the score over the
questions the model answered (``Not answerable'' is the negative class).
Amber denotes Full ICL; blue denotes \methodname{}.
Cartridges cannot be composed on Qwen3.5.}
\centering
\small
\setlength{\tabcolsep}{3pt}
\renewcommand{\arraystretch}{1.0}
\definecolor{oursbg}{RGB}{232,240,254}
\definecolor{iclbg}{RGB}{255,244,226}

\resizebox{\columnwidth}{!}{%
\begin{tabular}{l cc cc cc}
\toprule
\multicolumn{7}{l}{\textit{LoCoMo (Llama-3.2-3B)}} \\
 & \multicolumn{2}{c}{$K{=}1$} & \multicolumn{2}{c}{$K{=}2$} & \multicolumn{2}{c}{$K{=}5$} \\
\cmidrule(lr){2-3} \cmidrule(lr){4-5} \cmidrule(lr){6-7}
Method & F1 & Judge & F1 & Judge & F1 & Judge \\
\midrule
\rowcolor{iclbg} Full ICL & 0.370 & 0.470 & 0.299 & 0.368 & 0.206 & 0.275 \\
Cartridges               & 0.276 & 0.364 & 0.212 & 0.277 & 0.123 & 0.164 \\
w/o \adapter{}           & 0.326 & 0.412 & 0.225 & 0.293 & 0.116 & 0.130 \\
\rowcolor{oursbg} \ourmethodname{} & \textbf{0.356} & \textbf{0.445} & \textbf{0.302} & \textbf{0.386} & \textbf{0.196} & \textbf{0.256} \\
\bottomrule
\end{tabular}%
}

\vspace{4pt}

\resizebox{\columnwidth}{!}{%
\begin{tabular}{l ccc ccc ccc}
\toprule
\multicolumn{10}{l}{\textit{MMLB-Doc (Qwen3.5-4B, $10\times$)}} \\
 & \multicolumn{3}{c}{$K{=}1$} & \multicolumn{3}{c}{$K{=}2$} & \multicolumn{3}{c}{$K{=}5$} \\
\cmidrule(lr){2-4} \cmidrule(lr){5-7} \cmidrule(lr){8-10}
Method & Acc & F1$^\dagger$ & Judge & Acc & F1$^\dagger$ & Judge & Acc & F1$^\dagger$ & Judge \\
\midrule
\rowcolor{iclbg} Full ICL & 0.521 & 0.507 & 0.553 & 0.460 & 0.448 & 0.500 & 0.418 & 0.380 & 0.451 \\
Cartridges               & 0.331 & 0.347 & 0.357 & \textcolor{gray}{\ding{55}} & \textcolor{gray}{\ding{55}} & \textcolor{gray}{\ding{55}} & \textcolor{gray}{\ding{55}} & \textcolor{gray}{\ding{55}} & \textcolor{gray}{\ding{55}} \\
w/o \adapter{}           & 0.447 & \textbf{0.438} & 0.475 & 0.370 & 0.362 & 0.398 & 0.334 & 0.315 & 0.365 \\
\rowcolor{oursbg} \ourmethodname{} & \textbf{0.463} & 0.433 & \textbf{0.480} & \textbf{0.438} & \textbf{0.420} & \textbf{0.471} & \textbf{0.372} & \textbf{0.351} & \textbf{0.406} \\
\bottomrule
\end{tabular}%
}
\vspace{-12pt}
\label{tab:composition_full}
\end{table}

\section{Qualitative Examples}
\label{app:qualitative}
Figure~\ref{fig:adapter-examples} shows qualitative examples of the \adapter{}'s effect on generated answers. Without the \adapter{}, the \store{} often produces answers that are unnecessarily long, adding irrelevant details or listing extra options that are not part of the reference answer, as in one of the MMLB-Doc examples where only two of the seven listed applications are correct. With the \adapter{}, answers become concise and focused, and in these cases match the reference in both content and form. Figure~\ref{fig:soft-vs-kv} illustrates a related failure mode of KV-cache \store{}s: trained on the same question-free data, the KV cache reproduces the long, descriptive structure of its self-study responses even for single-word answers, whereas the soft-prompt \store{} answers concisely.

\begin{figure}[tp]
  \centering

  \qualexample{LoCoMo}
    {How has John's fitness improved since starting boot camps with his family?}
    {More energy, gains in strength and endurance, kids are excited and motivated.}
    {More energy, strength, and endurance.}
    {More energy, gains in strength and endurance.}
    
  \qualexample{LoCoMo}
    {How did Jolene feel about her progress in practicing mindfulness and gratitude?}
    { Jolene said, "Yup, totally! I can already see the difference having it in my life"}
    {She found it useful and happy}
    {experiencing a new level of joy and happiness}
   
   \qualexample{LoCoMo}
    {How did Evan start his transformation journey two years ago?}
    {Determined to change, made dietary changes, cut down on sugary snacks, and started eating less processed food, and also started prioritizing his health.}
    {Dietary changes and exercise}
    {Changed his diet and started walking regularly}
    
  \qualexample{NarrativeQA}
    {What was the Great Stone Face and how did it appear?}
    {The Great Stone Face was a majestic, benevolent image that seemed to embody divine sympathy, with a gentle wisdom and deep, broad heart.}
    {A natural curiosity formed on the perpendicular side of a mountain.}
    {A natural rock formation on the side of a mountain.}

  \qualexample{NarrativeQA}
    {What makes Shrek want to build a wall around his house?}
    {To keep out the world that seems to have already judged him before he even met Donkey.}
    {People judge him before getting to know him.}
    {Because everyone judges him}

  \qualexample{MMLB-Doc}
    {How does Best Buy record Merchandise inventories?}
    {Best Buy records merchandise inventories at the lower of cost or net realizable value, using the weighted-average method to determine cost.}
    {the lower of cost or net realizable value}
    {the lower of cost or net realizable value}
  \qualexample{MMLB-Doc}
    {Which application software interfaces are displayed in the slides?}
    { Microsoft Office OneNote, Windows Journal, Microsoft Educational Pack for Tablet PC, Microsoft Experience Pack for Tablet PC, Sticky Notes, Snipping Tool, SOAPware}
    {Microsoft Office OneNote 2003 and SOAPware}
    {['Microsoft Office OneNote', 'SOAPWare']}
  \caption{\textbf{Qualitative effect of the \adapter{}.} Examples comparing responses generated using the \store{} alone and together with the \adapter{}. Adding the \adapter{} produces more concise and precise responses that better match the reference answers.}
  \label{fig:adapter-examples}
\end{figure}
\begin{figure}[tp]
  \centering

  \qualexamplesoftvskv{LoCoMo}
    {Who does James support in football matches?}
    {Based on the conversation in session 13, James explicitly states that he is a fan of Liverpool and does not miss a single match of their team}
    {Liverpool}
    {Liverpool}
    
  \qualexamplesoftvskv{LoCoMo}
    {Can Dave work with engines?}
    {Based on the conversation, Dave has a strong interest in and experience with engines. He mentions that he has been fascinated by how machines work since he was ten}
    {Yes}
    {yes}
   
   \qualexamplesoftvskv{LoCoMo}
    {How did Melanie feel while watching the meteor shower?}
    {Melanie felt tiny and in awe of the universe while watching the meteor shower. She described the experience as feeling like she was part of something huge and amazing}
    {Awe-inspiring}
    {in awe of the universe}

  \caption{\textbf{Qualitative comparison of a KV-cache and a soft-prompt \store{}}, both trained on our question-free self-study data, on LoCoMo with Qwen3.5-4B (without an \adapter{}). The KV cache reproduces the long, descriptive style of its self-study responses (e.g.\ ``Based on the conversation\ldots''), even when the correct answer is a single word, whereas the soft prompt answers concisely.}
  \label{fig:soft-vs-kv}
\end{figure}
\section{A Generic Adapter}
\label{app:generic-adapter}

In the main experiments, one \adapter{} is trained per benchmark on proxy documents of that benchmark's domain (Sec. 4). As an alternative that removes this per-domain step, we train a single \emph{generic} \adapter{} per model, once, on public question-answering data unrelated to the evaluation benchmarks, and use it unchanged on all three benchmarks.

\paragraph{Training stores.} We build 38 proxy documents of 13k--25k tokens from twelve public datasets by concatenating passages of the same dataset: 24 prose documents from SQuAD~\citep{rajpurkar2016squad}, SQuAD~2.0~\citep{rajpurkar2018squad2}, CoQA~\citep{reddy2019coqa}, FriendsQA~\citep{yang2019friendsqa}, TimeQA~\citep{chen2021timeqa}, MS MARCO~\citep{nguyen2016msmarco}, HotpotQA~\citep{yang2018hotpotqa}, QuALITY~\citep{pang2022quality} and NarrativeQA plot summaries~\citep{kocisky2018narrativeqa}, and 14 multi-session conversations from LongMemEval~\citep{wu2025longmemeval}, DREAM~\citep{sun2019dream} and QAConv~\citep{wu2022qaconv}. None of these documents overlaps with the evaluation documents; the NarrativeQA summaries describe stories outside our test set. Each proxy document is compressed into a 2{,}048-token \store{} with our question-free self-study recipe (Sec. 3).

\paragraph{Training data.} Per \store{}, we use 300 question--answer pairs generated with the same seed-prompt procedure as for the in-domain \adapter{}, and up to 130 multiple-choice examples built from each dataset's own questions, with distractors drawn from other answers of the same document and the teacher's answer kept only when it selects the correct option. All targets are next-token distributions of the frozen model reading the source passage, so no external labels enter the loss.

\paragraph{Training.} The generic \adapter{} has 64 tokens and is trained with the same KL objective and optimization settings as the in-domain \adapter{}. For Qwen3.5, stores and training data are generated by the respective Qwen model.

\paragraph{Results.} Table~\ref{tab:generic-adapter} compares the generic and in-domain \adapter{}s. Without any data from the target domain, the generic \adapter{} improves over the \store{} alone on average for Llama-3.2-3B and Qwen3.5-4B and is on par for Qwen3.5-9B. It even matches or exceeds the in-domain \adapter{} on LoCoMo F1 for Llama-3.2-3B and on LongHealth multiple-choice accuracy for Llama-3.2-3B and Qwen3.5-4B. On Qwen3.5 its gains are smaller and not uniform: on individual metrics, such as LongHealth F1 for Qwen3.5-4B and NarrativeQA for Qwen3.5-9B, it falls slightly below the \store{} alone. The in-domain \adapter{} remains stronger on average, most clearly on NarrativeQA and on LongHealth open-ended questions, where it learns the benchmark's answer style.

\begin{table}[t]
\caption{\textbf{One adapter for all benchmarks.} \textbf{Bold}: best \adapter{} per model. The in-domain \adapter{} is trained per benchmark on proxy documents of its domain ( main paper's Table 2); the generic \adapter{} is trained once per model on 38 \store{}s from twelve public datasets and used unchanged on all benchmarks. Store-only (gray) is the \store{} without \adapter{}.}
\centering
\small
\setlength{\tabcolsep}{3.5pt}
\renewcommand{\arraystretch}{1.15}
\definecolor{modelbg}{gray}{0.90}
\definecolor{oursbg}{RGB}{232,240,254}
\newcommand{\modelrow}[1]{\rowcolor{modelbg}\multicolumn{10}{c}{\textit{#1}} \\}
\newcommand{\refr}[1]{\textcolor{gray}{#1}}
\resizebox{\columnwidth}{!}{%
\begin{tabular}{l cc cc ccc cc}
\toprule
 & \multicolumn{2}{c}{LoCoMo} & \multicolumn{2}{c}{NarrativeQA} & \multicolumn{3}{c}{LongHealth} & \multicolumn{2}{c}{Average} \\
\cmidrule(lr){2-3} \cmidrule(lr){4-5} \cmidrule(lr){6-8} \cmidrule(lr){9-10}
\adapter{} & F1 & Judge & F1 & Judge & F1 & Judge & MC & F1 & Judge \\
\midrule
\modelrow{Llama-3.2-3B}
\refr{Store-only (w/o adapter)} & \refr{0.326} & \refr{0.412} & \refr{0.326} & \refr{0.452} & \refr{0.240} & \refr{0.333} & \refr{0.600} & \refr{0.297} & \refr{0.399} \\
In-domain         & 0.368 & \textbf{0.463} & \textbf{0.345} & \textbf{0.476} & \textbf{0.318} & 0.373 & 0.590 & \textbf{0.344} & \textbf{0.437} \\
\rowcolor{oursbg} Generic & \textbf{0.373} & 0.453 & 0.331 & 0.448 & 0.295 & \textbf{0.385} & \textbf{0.593} & 0.333 & 0.429 \\
\modelrow{Qwen3.5-4B}
\refr{Store-only (w/o adapter)} & \refr{0.454} & \refr{0.547} & \refr{0.356} & \refr{0.474} & \refr{0.380} & \refr{0.435} & \refr{0.663} & \refr{0.397} & \refr{0.485} \\
In-domain         & \textbf{0.486} & \textbf{0.590} & \textbf{0.363} & \textbf{0.500} & \textbf{0.391} & \textbf{0.463} & 0.698 & \textbf{0.413} & \textbf{0.518} \\
\rowcolor{oursbg} Generic & 0.466 & 0.557 & 0.357 & 0.486 & 0.374 & 0.443 & \textbf{0.708} & 0.399 & 0.495 \\
\modelrow{Qwen3.5-9B}
\refr{Store-only (w/o adapter)} & \refr{0.460} & \refr{0.548} & \refr{0.368} & \refr{0.531} & \refr{0.389} & \refr{0.468} & \refr{0.693} & \refr{0.406} & \refr{0.516} \\
In-domain         & \textbf{0.476} & 0.557 & \textbf{0.368} & \textbf{0.566} & \textbf{0.406} & \textbf{0.495} & \textbf{0.750} & \textbf{0.417} & \textbf{0.539} \\
\rowcolor{oursbg} Generic & 0.472 & \textbf{0.568} & 0.359 & 0.514 & 0.397 & 0.458 & 0.733 & 0.409 & 0.513 \\
\bottomrule
\end{tabular}%
}
\label{tab:generic-adapter}
\end{table}

 \section{Info-Store Prompts}
\label{app:prompts}
 
This section lists the full set of generic prompts $\mathcal{P}_S$ used to generate the \store{} training data (Sec. 3). Each prompt is placed after the sampled chunk $\tilde{c}$, and all 16 prompts begin with the same instruction, which grounds the response in the chunk and separates stated facts from inferences:
 
\newtcolorbox{promptbox}[1]{enhanced, breakable, colback=white, colframe=black!35,
  boxrule=0.5pt, arc=2pt, left=6pt, right=6pt, top=4pt, bottom=4pt,
  fontupper=\footnotesize, title={\textbf{#1} \hfill \normalfont\scriptsize 4 prompts},
  coltitle=black, colbacktitle=black!6, fonttitle=\small}
 
\begin{tcolorbox}[enhanced, colback=black!3, colframe=black!35, boxrule=0.5pt, arc=2pt,
  left=6pt, right=6pt, top=4pt, bottom=4pt, fontupper=\footnotesize\itshape,
  title={\textbf{Shared instruction} \hfill \normalfont\scriptsize prepended to every prompt},
  coltitle=black, colbacktitle=black!10, fonttitle=\small\upshape]
Use only the information above. Separate what is stated explicitly from what you infer, keep important qualifiers, and add nothing from outside knowledge.
\end{tcolorbox}
 
For brevity, the shared instruction is omitted from the prompts below. Within each category, the four prompts request the same content in different forms.
 
\begin{promptbox}{1. Summarization}
\begin{enumerate}[leftmargin=1.4em, itemsep=3pt, topsep=0pt, label=\textbf{\arabic*.}]
\item Summarize what the information above says, in a few sentences of plain prose. Cover the main content rather than one part of it.
\item Break the information above into its distinct topics and summarize each one in a short bullet. Give every topic that is actually present its own bullet.
\item State the single most important point of the information above in one sentence. Then list what a reader would still be missing if they only had that sentence.
\item Walk through the information above in the order it presents things, describing what comes first, what follows, and how it ends. If it has no clear order, say so and describe how it is organized instead.
\end{enumerate}
\end{promptbox}
 
\begin{promptbox}{2. Essential Information}
\begin{enumerate}[leftmargin=1.4em, itemsep=3pt, topsep=0pt, label=\textbf{\arabic*.}]
\item Extract the facts from the information above that are needed to understand it, most consequential first. Put background detail last or leave it out.
\item List what the information above states under these headings, using only the ones that apply: names and entities; dates and times; quantities and measurements; events and actions; outcomes and results.
\item Answer, from the information above only: who or what is involved, what happens, when, where, how much or how many, and what results. Write ``not stated'' for anything the information does not give.
\item Decide what must be remembered from the information above for its questions to be answerable later, and what could be forgotten without loss. Give both lists and say briefly why each item falls where it does.
\end{enumerate}
\end{promptbox}
 
\begin{promptbox}{3. Keywords}
\begin{enumerate}[leftmargin=1.4em, itemsep=3pt, topsep=0pt, label=\textbf{\arabic*.}]
\item List the key terms from the information above, most important first. After each, say in one line what it refers to and why it matters here.
\item Group the key terms from the information above by what kind of thing they are --- such as people, places, organizations, objects, actions, quantities, or concepts. Use only the kinds that actually occur, and put each term under exactly one.
\item Give the five terms without which the information above could not be identified or understood. For each, say what would be lost if it were removed.
\item Separate the terms in the information above into those specific to this particular content and those that would appear in almost any text of its kind. Explain what makes the specific ones distinctive.
\end{enumerate}
\end{promptbox}
 
\begin{promptbox}{4. Evidence and Uncertainty}
\begin{enumerate}[leftmargin=1.4em, itemsep=3pt, topsep=0pt, label=\textbf{\arabic*.}]
\item State the main conclusions the information above supports. For each, give the evidence for it and say how certain it is. Do not guess.
\item Sort what the information above says into three groups: clearly established, suggested but not confirmed, and contradicted or unclear. Give the reason each item belongs in its group. Do not guess.
\item Say what important information is missing from the information above, and name the questions it raises but does not answer. Do not attempt to fill the gaps.
\item Point to the specific wording in the information above that carries each of its main points, and note any hedges, conditions or exceptions that limit them. Do not guess.
\end{enumerate}
\end{promptbox}

\section{Adapter Prompts}
\label{app:adapter-prompts}
 
The \adapter{} is trained on synthetic question--answer pairs generated from the proxy documents $\hat{\mathcal{D}}$ (Sec. 3). Following Self-Study~\cite{eyuboglu2026cartridges}, each pair is generated in two passes over a sampled chunk $\tilde{c}$: the model first writes a question from a seed prompt $p_p \in \mathcal{P}_A$, and then answers it. The seed prompts are grouped into five categories, listed below, covering the question types of the evaluation benchmarks. For MMLB-Doc an additional unanswerable category that makes up 1\% of the  \adapter{} training data is used so that \adapter{} also learns to abstain when the answer is not in the document. Summarization and factual recall( referred to as a summarization and question seed prompts in their work respectively) categories were directly copied from the Cartridges~\cite{eyuboglu2026cartridges} Self-Study QA prompts.
 
\newtcolorbox{seedbox}[2]{enhanced, breakable, colback=white, colframe=black!35,
  boxrule=0.5pt, arc=2pt, left=6pt, right=6pt, top=4pt, bottom=4pt,
  fontupper=\footnotesize, title={\textbf{#1} \hfill \normalfont\scriptsize #2},
  coltitle=black, colbacktitle=black!6, fonttitle=\small}
 
\paragraph{Question generation.}
Every seed prompt is followed by the same length constraint instruction (Shared suffix), which keeps questions concise:
 
\begin{tcolorbox}[enhanced, colback=black!3, colframe=black!35, boxrule=0.5pt, arc=2pt,
  left=6pt, right=6pt, top=4pt, bottom=4pt, fontupper=\footnotesize\itshape,
  title={\textbf{Shared suffix} \hfill \normalfont\scriptsize appended to every seed prompt},
  coltitle=black, colbacktitle=black!10, fonttitle=\small\upshape]
Keep the question to 30 words or fewer.
\end{tcolorbox}
 
\begin{seedbox}{1. Summarization}{2 prompts}
\begin{enumerate}[leftmargin=1.4em, itemsep=3pt, topsep=0pt, label=\textbf{\arabic*.}]
\item Please generate a single chat message instructing an LLM to summarize part of the corpus. Make sure the instruction is very explicit about the section of the corpus that you want to summarize. Include details (ids, names, titles, dates, etc.) that make it clear what you are asking about.
\item Please generate a single chat message instructing an LLM to summarize a section. Make sure the instruction is explicit about the section that should be summarized and the document it is from.
\end{enumerate}
\end{seedbox}
 
\begin{seedbox}{2. Factual Recall}{3 prompts}
\begin{enumerate}[leftmargin=1.4em, itemsep=3pt, topsep=0pt, label=\textbf{\arabic*.}]
\item Generate a question for an LLM that will test its knowledge of the information in the corpus above. In your question be sure to include details ids, names, titles, dates, or notable events that make it clear what you are asking about. Output only a single question. Do NOT include any other text or explanation other than the question.
\item Generate a message for an LLM that will test its knowledge of the information in the corpus above. Be sure to include details ids, names, titles, dates, timestamps, or specific events in the question so that it is clear which part of the corpus it refers to. Output only a single question. Do NOT include any other text or explanation other than the question.
\item You are helping to quiz a user about the information in the corpus. Please generate a question about the subsection of the corpus above. Be sure to include details (ids, names, titles, dates, etc.) in the question to make it clear what you are asking about. Answer only with the question, do not include any other text.
\end{enumerate}
\end{seedbox}
 
\begin{seedbox}{3. Temporal Reasoning}{2 prompts}
\begin{enumerate}[leftmargin=1.4em, itemsep=3pt, topsep=0pt, label=\textbf{\arabic*.}]
\item Please generate a single question that asks for a specific date, time, timestamp, or clearly stated temporal reference from the corpus above, or asks what happened before or after a clearly identified dated event. Make sure the question is explicit about the relevant names, entities, dates, times, or events, and that it can be answered from the corpus content above. Answer only with the question.
\item Generate a question for an LLM that will test its understanding of the timing or order of events in the selected corpus above. Prefer questions whose answer is a specific date, time, timestamp, duration, or other explicit temporal reference mentioned in the corpus. Be sure to include details such as names, dates, times, or notable events that make it clear what you are asking about. Make sure the question can be answered from the corpus content shown above. Output only a single question. Do NOT include any other text or explanation other than the question.
\end{enumerate}
\end{seedbox}
 
\begin{seedbox}{4. Changes and Updates}{2 prompts}
\begin{enumerate}[leftmargin=1.4em, itemsep=3pt, topsep=0pt, label=\textbf{\arabic*.}]
\item Please generate a single question about a change, update, or progression reflected in the corpus above. Make sure the question is explicit about the relevant people, dates, times, or events, and that it can be answered from the conversation content above. Answer only with the question.
\item Generate a question for an LLM that will test its knowledge of how something changed over the selected corpus content above. This could involve plans, preferences, relationships, situations, or the status of an event. Be sure to include details such as names, dates, times, or notable events that make it clear what you are asking about. Make sure the question can be answered from the corpus content shown above. Output only a single question. Do NOT include any other text or explanation other than the question.
\end{enumerate}
\end{seedbox}
 
\begin{seedbox}{5. Multi-hop Synthesis}{2 prompts}
\begin{enumerate}[leftmargin=1.4em, itemsep=3pt, topsep=0pt, label=\textbf{\arabic*.}]
\item Generate a question that can only be answered by combining information from at least two different parts of the document shown above. The answer should require synthesizing facts stated in different parts of the document. Include enough detail in the question (names, dates, entities, events) so the question is clear. Output only a single question. Do NOT include any other text or explanation other than the question.
\item Please generate a single question about the document above that requires connecting information from multiple separate parts of the document to answer. The question should not be answerable from any single part alone. Be sure to include names, dates, or entities so the question is unambiguous. Output only the question.
\end{enumerate}
\end{seedbox}

\begin{seedbox}{6. Unanswerable}{3 prompts}
\begin{enumerate}[leftmargin=1.4em, itemsep=3pt, topsep=0pt, label=\textbf{\arabic*.}]
\item Pick one specific fact that the information above states, such as a number, date, name, place, quantity or result. Write a natural, specific question about that fact, but change exactly one of its details (for example a different year, person, organization, unit or category), so that the information above no longer answers it. Do not hint that anything was changed. Output only the question
\item Write a question that asks for a detail from a part of the material that the information above does not contain: for example a numbered figure, table, section, step, item or chapter beyond those present, or a row, column, category or series that a table or chart does not have. Name it the way the information above names its own parts, so the reference sounds real. Output only the question.
\item Write a question in the vocabulary and subject matter of the information above that asks about a person, organization, product, method, place or event it never mentions, as if it were part of the same material. Choose something a reader could plausibly expect to find there. Output only the question.
\end{enumerate}
\end{seedbox}
 
\paragraph{Answer generation.}
In the second pass, the generated question is placed after the same chunk using the template below, where the document type is \emph{conversation}, \emph{story} or \emph{patient record}, \emph{document} for LoCoMo, NarrativeQA, LongHealth and MMLB-Doc respectively. For LongDocUrl the final instruction for the answer to be return within the \texttt{<answer>} tags is not included as it's evaluation also doesn't include that instruction.
 \newtcblisting{evalbox}[2]{enhanced, breakable, colback=black!3, colframe=black!35,
  boxrule=0.5pt, arc=2pt, left=4pt, right=4pt, top=4pt, bottom=4pt,
  title={\textbf{#1} \hfill \normalfont\scriptsize #2},
  coltitle=black, colbacktitle=black!10, fonttitle=\small,
  listing only,
  listing options={basicstyle=\ttfamily\footnotesize, breaklines=true,
                   columns=fullflexible, keepspaces=true,
                   breakindent=0pt, aboveskip=0pt, belowskip=0pt}}
                   
\begin{evalbox}{Answer template}{all benchmarks}
Based on the above [conversation / story / patient record / document], answer the following question.
Question: {question}

Return your final answer in the following format:
<answer>
{YOUR_ANSWER}
</answer>
\end{evalbox}

\section{Evaluation Prompts}
\label{app:eval-prompts}
 
This section lists the prompts used to query the model at evaluation time. For every method, the prompt is placed directly after the representation of the document: the full context for ICL, the condensed context, the compressed or trained KV cache, or the \store{} and \adapter{} in our method. All methods are evaluated with identical prompts. Fields in braces are filled in for each question, and if asked in the evaluation prompt, the final answer is extracted from the \texttt{<answer>} tags before computing each metric. When not asked for or in case the model fails to give an answer within those tags, the model's full response is evaluated instead. Line breaks inside the boxes are added for readability.

% \newtcblisting{evalbox}[2]{enhanced, breakable, colback=black!3, colframe=black!35,
%   boxrule=0.5pt, arc=2pt, left=4pt, right=4pt, top=4pt, bottom=4pt,
%   title={\textbf{#1} \hfill \normalfont\scriptsize #2},
%   coltitle=black, colbacktitle=black!10, fonttitle=\small,
%   listing only,
%   listing options={basicstyle=\ttfamily\footnotesize, breaklines=true,
%                    columns=fullflexible, keepspaces=true,
%                    breakindent=0pt, aboveskip=0pt, belowskip=0pt}}
\begin{evalbox}{LoCoMo}{open-ended}
Based on the above conversations, answer the
following question in a few words. Do not write
complete or lengthy sentences. If the question
cannot be answered with the information in the
conversation, answer with <No information>.
 
Question: {question}
Return your final answer in the following format:
<answer>
{YOUR_ANSWER}
</answer>
\end{evalbox}
 
\begin{evalbox}{NarrativeQA}{open-ended}
Based on the story above, answer the following
question with a short phrase or one short
sentence. Do not write lengthy explanations.
Return your final answer in the following format:
<answer>
{YOUR_ANSWER}
</answer>
Question: {question}
\end{evalbox}
 
\begin{evalbox}{LongHealth}{multiple choice}
Please answer the question below about the
following patient: ID {patient_id}, Name: {name},
Birthday: {birthday}, Diagnosis: {diagnosis}
 
<question>
{question}
</question>
 
<options>
{answer_a}
{answer_b}
{answer_c}
{answer_d}
{answer_e}
</options>
Please provide your answer exactly as it appears
in the options with the following format:
 
<answer>
{YOUR_ANSWER}
</answer>
\end{evalbox}

\begin{evalbox}{LongHealth}{open-ended}
Please answer the question below about the
following patient: ID {patient_id}, Name: {name},
Birthday: {birthday}, Diagnosis: {diagnosis}
 
<question>
{question}
</question>
 
Answer with a short phrase or a single short
sentence, using the wording of the patient record
where you can. Do not explain your reasoning and
do not list alternatives.
 
Return your final answer in the following format:
<answer>
{YOUR_ANSWER}
</answer>
\end{evalbox}

\begin{evalbox}{MMLB-Doc}{open-ended}
Based on the document above, answer the following question.
Question: {question}

Return your final answer in the following format:
<answer>
{YOUR_ANSWER}
</answer>
\end{evalbox}

\begin{evalbox}{LongDocURL}{open-ended}
You are an expert in visual document question-answering, please answer our questions based on the given images.
Following is our question: 
<question>{question}</question>
\end{evalbox}

\section{LLM-Judge Prompts}
\label{app:judge-prompts}
 
For the open-ended evaluations, we use GPT-5.1 as a judge that labels each generated answer as correct or wrong given the question and the reference answer(s),with the LLM-Judge score being the fraction of the answers classified as correct. We use one prompt per benchmark, adapted to its answer format: LoCoMo, MMLongBench-doc and LongDocURL provide a single short gold answer, NarrativeQA two independently written reference answers, and LongHealth a single reference answer from the benchmark's key, which may be a bare clinical value.
 
\newtcblisting{judgebox}[2]{enhanced, breakable, colback=black!3, colframe=black!35,
  boxrule=0.5pt, arc=2pt, left=6pt, right=6pt, top=4pt, bottom=4pt,
  title={\textbf{#1} \hfill \normalfont\scriptsize #2},
  coltitle=black, colbacktitle=black!10, fonttitle=\small,
  listing only,
  listing options={basicstyle=\ttfamily\scriptsize, breaklines=true,
    breakindent=0pt, columns=fullflexible, keepspaces=true,
    literate={—}{{---}}1}}
 
\begin{judgebox}{LoCoMo}{judge prompt}
You are an intelligent chatbot designed for evaluating the correctness of generative outputs for question-answer pairs.
Your task is for given a question to compare a generated answer to a gold answer and label the generated answer as "CORRECT" or "WRONG".
 
You will be given:
(1) a question,
(2) a gold answer,
(3) a generated answer.
 
The question asks about something one user should know about the other user based on prior conversations.
The gold answer will usually be a concise and short answer that includes the referenced topic, for example:
Question: Do you remember what I got the last time I went to Hawaii?
Gold answer: A shell necklace
------
##INSTRUCTIONS:
- Focus on the meaningful match between the predicted answer and the correct answer.
- Consider synonyms or paraphrases as valid matches.
- If the generated answer is longer than the gold answer, that is fine as long as it clearly includes the same topic.
- For time related questions, the gold answer will be a specific date, month, year, etc. The generated answer might be much longer or use relative time references (like "last Tuesday" or "next month"), but you should be generous with your grading - as long as it refers to the same date or time period as the gold answer, it should be counted as CORRECT.
  Even if the format differs (e.g., "May 7th" vs "7 May"), consider it CORRECT if it's the same date.
- Return only a JSON object with exactly one key: "label".
- The value must be either "CORRECT" or "WRONG".
- Do not return any extra text.
 
Question: {question}
Gold answer: {gold_answer}
Generated answer: {generated_answer}
\end{judgebox}
 
\begin{judgebox}{NarrativeQA}{judge prompt}
You are an intelligent chatbot designed for evaluating the correctness of answers to reading-comprehension questions about a story (a book or a movie script).
Your task is to compare a generated answer to two reference answers and label the generated answer as "CORRECT" or "WRONG".
 
You will be given:
(1) a question about the story,
(2) two reference answers, written independently by two people who read the story's summary,
(3) a generated answer.
 
##INSTRUCTIONS:
- The generated answer is CORRECT if it means the same thing as AT LEAST ONE of the reference answers. The two references may differ in wording or detail; matching either one is enough.
- Judge the meaning, not the wording: accept synonyms, paraphrases, and different levels of detail as long as the key fact is the same.
- For "who" questions, the same character counts even if named differently (e.g. first name only, a title, or a description that clearly identifies that character).
- For "why" and "how" questions, the generated answer must give the same reason or the same way as a reference; a different or merely related reason is WRONG.
- Extra detail is fine, but if the generated answer also states something that contradicts the references, or names a different person, place, object or event as the answer, it is WRONG.
- A vague answer that does not commit to the specific fact the question asks for is WRONG.
- Every question can be answered from the story, so an answer saying the information is not given, unknown or cannot be determined is WRONG.
- Return only a JSON object with exactly one key: "label".
- The value must be either "CORRECT" or "WRONG".
- Do not return any extra text.
 
Question: {question}
Reference answer 1: {reference_1}
Reference answer 2: {reference_2}
Generated answer: {generated_answer}
\end{judgebox}
 
\begin{judgebox}{LongHealth}{judge prompt (open-ended)}
You are an intelligent evaluator of answers to questions about ONE patient's medical records (admission notes, discharge letters, radiology and pathology reports, lab results).
Your task is to compare a generated answer to the single reference answer and label the generated answer as "CORRECT" or "WRONG".
 
You will be given:
(1) a question about the patient,
(2) the reference answer, taken from the benchmark's key (it may be a bare value such as a date, a dose or a grade, or a full sentence),
(3) a generated answer.
 
##INSTRUCTIONS:
- The generated answer is CORRECT if it states the same clinical fact as the reference answer. Judge the claim, not the wording or the length.
- Accept standard clinical synonyms and abbreviations for the SAME thing (e.g. "CT" and "computed tomography", "MI" and "myocardial infarction", a drug's generic and brand name, "chemotherapy regimen R-CHOP" and "R-CHOP").
- Numbers, doses, units, dates, grades, stages and lab values must MATCH IN VALUE. Formatting may differ ("04/02/2021", "April 2, 2021" and "02.04.2021" are the same date; "20 mg" and "20mg" are the same dose). A different value, a different unit, or a different date is WRONG.
- Naming a DIFFERENT drug, finding, diagnosis, organ, site, procedure, date or person than the reference is WRONG, even if it is mentioned somewhere in the record.
- When the question asks for several items (a list, a sequence, an order of events), the generated answer is CORRECT only if it gives the same items with the same relationship; missing or reordered items are WRONG.
- When the reference says that nothing was abnormal, nothing was found or nothing changed, a generated answer that says the same in other words (e.g. "all values were within the reference range", "none") is CORRECT.
- Extra detail is fine, as long as nothing it adds contradicts the reference. If the answer offers several alternatives and only one matches, it is WRONG — it must commit to the answer.
- A vague answer that does not commit to what the question asks for is WRONG.
- An answer saying the information is not in the records, is unknown, or cannot be determined is WRONG, unless the reference answer says the same.
- Return only a JSON object with exactly one key: "label".
- The value must be either "CORRECT" or "WRONG".
- Do not return any extra text.
 
Question: {question}
Reference answer: {reference}
Generated answer: {generated_answer}
\end{judgebox}

\begin{judgebox}{MMLB-Doc/ LongDocURL}{judge prompt (open-ended)}
You are an expert evaluator of answers to questions about a long document (such as a report, an academic paper, a brochure or a guidebook).
Your task is to compare a generated answer to the reference answer and label the generated answer as "CORRECT" or "WRONG".

## INSTRUCTIONS:
- The generated answer is CORRECT if it gives the same answer as the reference. Judge the meaning, not the wording; the generated answer may contain additional information beyond the reference.
- Numbers must match in value; formatting may differ (e.g. "18.29%" and "18.29 percent", "1,200" and "1200").
- If the reference is a list, the generated answer must contain all of its items.
- If the reference answer is "Not answerable", the generated answer is CORRECT only if it says the question cannot be answered from the document (or that the information is not given); any substantive answer is WRONG.
- Return only a JSON object with exactly one key: "label".
- The value must be either "CORRECT" or "WRONG".
- Do not return any extra text.

Question: {question}
Reference answer: {reference}
Generated answer: {generated_answer}
\end{judgebox}
% \section{Erratum.}
% In the \emph{Effect of Compression Rate} paragraph of Section~4.4 of the main paper, the LLM-judge score of the low-resolution document baseline is stated to drop from $0.270$ to $0.160$ between $10\times$ and $40\times$ compression. The correct values are $0.336$ and $0.176$, as shown in the main paper's Figure~2. This typo does not affect the conclusions of the section.
\section{Limitations}
\paragraph{Deployment and amortization.}
An info-store is trained for a particular document and does not automatically reflect subsequent revisions. When a source document is updated, its corresponding info-store must also be updated or regenerated. The preprocessing cost is therefore most likely to be worthwhile for relatively stable documents that receive repeated queries; for frequently revised documents or one-off queries, that cost may not be amortized. We leave workload-specific break-even analysis or \methodname{} update strategies to future work.
\vspace{-4pt}

\paragraph{Model access.}
Training an info-store requires access to the model's token-level next-token distributions for the distillation objective, as well as an interface that supports optimizing and using soft-prompt embeddings. Our approach is therefore suited to open-weight models, and does not directly apply to typical proprietary APIs that expose only text-generation interfaces.

% \paragraph{Composing info-stores.}
% Our experiments evaluate compositions of up to five info-stores. We leave to future work the development of adapter-training strategies that scale effectively to larger numbers of simultaneously composed stores.
\vspace{-4pt}

\paragraph{Composing info-stores.}
Our experiments evaluate compositions of up to five \store{}s. Moreover, in the benchmarks we use, each question concerns a single document, so our composition experiments measure whether the model retrieves the relevant \store{}s while ignoring the others, rather than whether it can combine information across \store{}s. Evaluating such cross-document reasoning on multi-document benchmarks, and developing \adapter{} training strategies that scale to larger numbers of composed \store{}s, are left to future work.

% \paragraph{Evaluation metrics.}
% Across our benchmark evaluation the metric we use are token-level F1 or involve the use of an LLM (either as judge or answer extractor).
% % LLM judge and  accuracy/question-level F1 after the answer has been filtered by an LLM extractor. 
% Token level F1 reflects token overlap and may under-credit semantically equivalent paraphrases, while the GPT-5.1 judge/extractor can recognize and  such answers but may itself make inconsistent or incorrect judgments. The results should therefore be interpreted across both metrics rather than relying on either one alone.
\vspace{-4pt}

\paragraph{Evaluation metrics.}
Across each benchmark our metrics are some combination of token-level F1, or an LLM judge, or rule-based scores computed on answers extracted by an LLM. Each has known failure modes. Token-level F1 reflects token overlap and may under-credit semantically equivalent paraphrases, while the GPT-5.1 judge and extractor can recognize such answers but may themselves produce inconsistent or incorrect judgments or extractions. Our conclusions therefore rest on trends that are consistent across metrics rather than on any single metric.
\vspace{-4pt}

\paragraph{Evaluation scope and transfer.}
Our experiments cover five benchmarks and four model configurations from three model families: Llama-3.2-3B, Qwen3.5-4B, Qwen3.5-9B and InternVL3.5-8b. We use a fixed generic prompt set and treat each benchmark as a domain; we do not evaluate how to customize the adapter for more specific domain or application requirements. Although we vary compression rate and training-data budget, these sensitivity analyses are limited to LoCoMo with Llama-3.2-3B and MMLB-Doc on Qwen3.5-4b. Transfer to other settings and broader sensitivity analyses remain for future work.

\end{document}